\pdfoutput=1
\PassOptionsToPackage{hyphens}{url}
\documentclass{article}

\usepackage[T1]{fontenc}
\usepackage{microtype}
\usepackage{graphicx}
\usepackage{tikz}
\usetikzlibrary{arrows.meta,positioning}
\usepackage{subcaption}
\usepackage{booktabs}
\usepackage{hyperref}

\usepackage[preprint]{icml2027}
\hypersetup{pdfsubject={}}
\usepackage{etoolbox}
\makeatletter
\renewcommand{\Notice@String}{}
\patchcmd{\printAffiliationsAndNotice}{\ \\}{}{}{\PackageWarning{main}{notice line not patched}}
\makeatother

\usepackage{amsmath}
\usepackage{amssymb}
\usepackage{mathtools}
\usepackage[capitalize,noabbrev]{cleveref}

\makeatletter
\newcommand{\N}[1]{\ifcsname num@#1\endcsname
  \expandafter\expandafter\expandafter\num@show\csname num@#1\endcsname\@nil\else
  \textbf{??#1}\PackageWarning{numbers}{Undefined number '#1'}\fi}
\def\num@show#1#2\@nil{\ifx-#1\ensuremath{-}\else#1\fi#2}
\makeatother
\newcommand{\pct}[1]{\N{#1}\%}
\newcommand{\ci}[1]{[\N{#1.lo},\,\N{#1.hi}]}
\newcommand{\pctci}[1]{\N{#1}\%~\ci{#1}}
\newcommand{\kofn}[1]{\N{#1.k} of \N{#1.n}}
\expandafter\def\csname num@c001.gpt2.padded.same\endcsname{94.8}
\expandafter\def\csname num@c001.gpt2.padded.same.hi\endcsname{95.9}
\expandafter\def\csname num@c001.gpt2.padded.same.lo\endcsname{93.7}
\expandafter\def\csname num@c001.gpt2.precision.padded.same\endcsname{95.9}
\expandafter\def\csname num@c001.gpt2.precision.unpadded.same\endcsname{94.2}
\expandafter\def\csname num@c001.gpt2.unpadded.same\endcsname{94.7}
\expandafter\def\csname num@c001.gpt2.unpadded.same.hi\endcsname{95.9}
\expandafter\def\csname num@c001.gpt2.unpadded.same.lo\endcsname{93.5}
\expandafter\def\csname num@c002.am.sel.disagree.donors\endcsname{2}
\expandafter\def\csname num@c002.am.sel.same.agree.moved.n\endcsname{8}
\expandafter\def\csname num@c002.dm.sel.same.agree.moved\endcsname{3.3}
\expandafter\def\csname num@c002.dm.sel.same.disagree.moved.n\endcsname{25}
\expandafter\def\csname num@c002.gsm.sel.adopt\endcsname{79.0}
\expandafter\def\csname num@c002.gsm.sel.adopt.annot\endcsname{74.2}
\expandafter\def\csname num@c002.gsm.sel.adopt.hi\endcsname{88.3}
\expandafter\def\csname num@c002.gsm.sel.adopt.lo\endcsname{69.0}
\expandafter\def\csname num@c002.gsm.sel.adopt.n\endcsname{295}
\expandafter\def\csname num@c002.gsm.sel.same.kept\endcsname{94.9}
\expandafter\def\csname num@c002.ma.all.adopt\endcsname{80.1}
\expandafter\def\csname num@c002.ma.all.adopt.hi\endcsname{83.8}
\expandafter\def\csname num@c002.ma.all.adopt.lo\endcsname{75.7}
\expandafter\def\csname num@c002.ma.correct\endcsname{461}
\expandafter\def\csname num@c002.ma.donors\endcsname{344}
\expandafter\def\csname num@c002.ma.donors.disagree\endcsname{15}
\expandafter\def\csname num@c002.ma.recipients\endcsname{329}
\expandafter\def\csname num@c002.ma.sel.adopt\endcsname{94.3}
\expandafter\def\csname num@c002.ma.sel.adopt.annot\endcsname{89.4}
\expandafter\def\csname num@c002.ma.sel.adopt.hi\endcsname{96.6}
\expandafter\def\csname num@c002.ma.sel.adopt.lo\endcsname{91.3}
\expandafter\def\csname num@c002.ma.sel.adopt.n\endcsname{1,316}
\expandafter\def\csname num@c002.ma.sel.ctrlidx\endcsname{0.15}
\expandafter\def\csname num@c002.ma.sel.disagree.annot.k\endcsname{0}
\expandafter\def\csname num@c002.ma.sel.disagree.annot.n\endcsname{36}
\expandafter\def\csname num@c002.ma.sel.disagree.lens\endcsname{98.5}
\expandafter\def\csname num@c002.ma.sel.disagree.lens.n\endcsname{66}
\expandafter\def\csname num@c002.ma.sel.edit\endcsname{95.4}
\expandafter\def\csname num@c002.ma.sel.same.kept\endcsname{99.5}
\expandafter\def\csname num@c002.ma.unsel.adopt\endcsname{44.7}
\expandafter\def\csname num@c002.ma.unsel.adopt.hi\endcsname{53.9}
\expandafter\def\csname num@c002.ma.unsel.adopt.lo\endcsname{35.4}
\expandafter\def\csname num@c002.seeds.ma.sel.adopt.annot.max\endcsname{93.1}
\expandafter\def\csname num@c002.seeds.ma.sel.adopt.annot.min\endcsname{88.6}
\expandafter\def\csname num@c002.seeds.ma.sel.adopt.max\endcsname{95.2}
\expandafter\def\csname num@c002.seeds.ma.sel.adopt.min\endcsname{91.7}
\expandafter\def\csname num@c002.seeds.ma.sel.ctrlidx.max\endcsname{0.43}
\expandafter\def\csname num@c004.ours.gpt2.same\endcsname{66.3}
\expandafter\def\csname num@c004.ours.gpt2.same.hi\endcsname{68.9}
\expandafter\def\csname num@c004.ours.gpt2.same.lo\endcsname{63.8}
\expandafter\def\csname num@c004.questions\endcsname{1,319}
\expandafter\def\csname num@c004.ref.gpt2.same\endcsname{66.2}
\expandafter\def\csname num@c004.ref.gpt2.same.hi\endcsname{68.8}
\expandafter\def\csname num@c004.ref.gpt2.same.lo\endcsname{63.7}
\expandafter\def\csname num@c004.ref.llama1b.same\endcsname{96.4}
\expandafter\def\csname num@c004.ref.llama1b.same.hi\endcsname{97.3}
\expandafter\def\csname num@c004.ref.llama1b.same.lo\endcsname{95.4}
\expandafter\def\csname num@c006.am.authors.plane.adopt\endcsname{6.0}
\expandafter\def\csname num@c006.am.authors.plane.reads\endcsname{85.1}
\expandafter\def\csname num@c006.am.simcot.plane.adopt\endcsname{0.3}
\expandafter\def\csname num@c006.am.simcot.plane.reads\endcsname{75.0}
\expandafter\def\csname num@c006.dm.authors.plane.ratio\endcsname{7.1}
\expandafter\def\csname num@c006.ma.all.plane.adopt.max\endcsname{13.8}
\expandafter\def\csname num@c006.ma.all.plane.adopt.min\endcsname{11.0}
\expandafter\def\csname num@c006.ma.all.plane.chance.max\endcsname{0.9}
\expandafter\def\csname num@c006.ma.all.plane.reads.max\endcsname{93.2}
\expandafter\def\csname num@c006.ma.all.plane.reads.min\endcsname{86.2}
\expandafter\def\csname num@c006.ma.authors.plane.adopt\endcsname{13.8}
\expandafter\def\csname num@c006.ma.authors.plane.adopt.div\endcsname{26.0}
\expandafter\def\csname num@c006.ma.authors.plane.adopt.hi\endcsname{17.6}
\expandafter\def\csname num@c006.ma.authors.plane.adopt.lo\endcsname{10.5}
\expandafter\def\csname num@c006.ma.authors.plane.adopt.nodiv\endcsname{6.4}
\expandafter\def\csname num@c006.ma.authors.plane.changed\endcsname{44.8}
\expandafter\def\csname num@c006.ma.authors.plane.other\endcsname{30.9}
\expandafter\def\csname num@c006.ma.authors.plane.reads\endcsname{86.2}
\expandafter\def\csname num@c006.ma.authors.plane.reads.hi\endcsname{89.4}
\expandafter\def\csname num@c006.ma.authors.plane.reads.lo\endcsname{82.6}
\expandafter\def\csname num@c006.ma.authors.plane.readskept\endcsname{49.1}
\expandafter\def\csname num@c006.ma.authors.randshift.kept\endcsname{96.0}
\expandafter\def\csname num@c007.am.authors.drop\endcsname{10.9}
\expandafter\def\csname num@c007.am.authors.drop.beyond\endcsname{10.1}
\expandafter\def\csname num@c007.dm.authors.drop\endcsname{6.6}
\expandafter\def\csname num@c007.dm.authors.drop.beyond\endcsname{5.8}
\expandafter\def\csname num@c007.ma.all.drop.max\endcsname{6.0}
\expandafter\def\csname num@c007.ma.all.pairs.max\endcsname{1,476}
\expandafter\def\csname num@c007.ma.all.pairs.min\endcsname{1,316}
\expandafter\def\csname num@c007.ma.authors.randrefl.adopt\endcsname{88.8}
\expandafter\def\csname num@c007.ma.authors.reflected.adopt\endcsname{43.1}
\expandafter\def\csname num@c007.ma.authors.removed.adopt\endcsname{89.5}
\expandafter\def\csname num@c007.ma.authors.removed.adopt.hi\endcsname{92.8}
\expandafter\def\csname num@c007.ma.authors.removed.adopt.lo\endcsname{85.6}
\expandafter\def\csname num@c007.ma.authors.removed.minus.unrelated\endcsname{-2.3}
\expandafter\def\csname num@c007.ma.authors.removed.minus.unrelated.hi\endcsname{0.1}
\expandafter\def\csname num@c007.ma.authors.removed.minus.unrelated.lo\endcsname{-4.9}
\expandafter\def\csname num@c007.ma.authors.unrelated.adopt\endcsname{91.8}
\expandafter\def\csname num@c007.ma.authors.unrelrefl.adopt\endcsname{64.5}
\expandafter\def\csname num@c007.ma.authors.whole.adopt\endcsname{94.3}
\expandafter\def\csname num@c008.gd.random.adopt.max\endcsname{0.2}
\expandafter\def\csname num@c008.gd.shift.adopt.max\endcsname{80.3}
\expandafter\def\csname num@c008.gd.shift.adopt.min\endcsname{69.1}
\expandafter\def\csname num@c008.gd.shift.x1.adopt\endcsname{3.7}
\expandafter\def\csname num@c008.gd.unrelated.x3.own\endcsname{14.8}
\expandafter\def\csname num@c009.gsm.classmean.adopt\endcsname{83.6}
\expandafter\def\csname num@c009.gsm.classmean.adopt.hi\endcsname{95.2}
\expandafter\def\csname num@c009.gsm.classmean.adopt.lo\endcsname{69.0}
\expandafter\def\csname num@c009.gsm.classmean.adopt.n\endcsname{116}
\expandafter\def\csname num@c009.gsm.whole.adopt\endcsname{81.0}
\expandafter\def\csname num@c010.gd.pairs\endcsname{303}
\expandafter\def\csname num@c010.gd.random.k384.removed\endcsname{51.5}
\expandafter\def\csname num@c010.gd.random.k64.adopt\endcsname{0.0}
\expandafter\def\csname num@c010.gd.unembed.k64.adopt\endcsname{25.4}
\expandafter\def\csname num@c010.gd.unembed.k64.removed\endcsname{50.2}
\expandafter\def\csname num@c010.gd.whole.adopt\endcsname{80.2}
\expandafter\def\csname num@c012.gsm.cos.own\endcsname{0.88}
\expandafter\def\csname num@c012.gsm.cos.own.hi\endcsname{0.90}
\expandafter\def\csname num@c012.gsm.cos.own.lo\endcsname{0.86}
\expandafter\def\csname num@c013.gsm.random.adopt\endcsname{20.9}
\expandafter\def\csname num@c013.gsm.ray.adopt\endcsname{47.2}
\expandafter\def\csname num@c013.gsm.s.max\endcsname{0.65}
\expandafter\def\csname num@c013.gsm.s.min\endcsname{0.55}
\expandafter\def\csname num@c013.seed1.gsm.random.adopt\endcsname{14.8}
\expandafter\def\csname num@c013.seed1.gsm.ray.adopt\endcsname{36.9}
\expandafter\def\csname num@c013.seed1.gsm.ray.minus.random\endcsname{22.1}
\expandafter\def\csname num@c013.seed1.gsm.ray.minus.random.hi\endcsname{30.4}
\expandafter\def\csname num@c013.seed1.gsm.ray.minus.random.lo\endcsname{15.1}
\expandafter\def\csname num@c013.seed1.gsm.runs\endcsname{759}
\expandafter\def\csname num@c013.seed1.gsm.s.max\endcsname{0.65}
\expandafter\def\csname num@c013.seed1.gsm.s.min\endcsname{0.55}
\expandafter\def\csname num@c015.am.sel.disagree.annot\endcsname{5.1}
\expandafter\def\csname num@c015.am.sel.same.agree.moved.n\endcsname{26}
\expandafter\def\csname num@c015.dm.sel.same.agree.moved\endcsname{4.9}
\expandafter\def\csname num@c015.four.gsm.sel.embedremoved.drop.max\endcsname{1.7}
\expandafter\def\csname num@c015.gsm.donors\endcsname{113}
\expandafter\def\csname num@c015.gsm.donors.disagree\endcsname{19}
\expandafter\def\csname num@c015.gsm.sel.adopt\endcsname{69.6}
\expandafter\def\csname num@c015.gsm.sel.adopt.annot\endcsname{59.3}
\expandafter\def\csname num@c015.gsm.sel.adopt.hi\endcsname{79.2}
\expandafter\def\csname num@c015.gsm.sel.adopt.lo\endcsname{59.1}
\expandafter\def\csname num@c015.gsm.sel.adopt.n\endcsname{369}
\expandafter\def\csname num@c015.gsm.sel.ctrlidx\endcsname{0.27}
\expandafter\def\csname num@c015.gsm.sel.disagree.annot\endcsname{1.8}
\expandafter\def\csname num@c015.gsm.sel.disagree.lens\endcsname{57.4}
\expandafter\def\csname num@c015.gsm.sel.embed\endcsname{68.0}
\expandafter\def\csname num@c015.gsm.sel.embed.hi\endcsname{77.4}
\expandafter\def\csname num@c015.gsm.sel.embed.lo\endcsname{57.7}
\expandafter\def\csname num@c015.gsm.sel.same.kept\endcsname{93.0}
\expandafter\def\csname num@c015.gsm.unsel.adopt\endcsname{5.0}
\expandafter\def\csname num@c015.gsm.unsel.adopt.k\endcsname{4}
\expandafter\def\csname num@c015.gsm.unsel.adopt.n\endcsname{80}
\expandafter\def\csname num@c015.seeds.gsm.sel.adopt.annot.max\endcsname{58.0}
\expandafter\def\csname num@c015.seeds.gsm.sel.adopt.annot.min\endcsname{50.7}
\expandafter\def\csname num@c015.seeds.gsm.sel.adopt.max\endcsname{68.3}
\expandafter\def\csname num@c015.seeds.gsm.sel.adopt.min\endcsname{62.7}
\expandafter\def\csname num@c015.seeds.gsm.sel.ctrlidx.max\endcsname{0.58}
\expandafter\def\csname num@c017.gsm.coconut1b.nolat\endcsname{86.8}
\expandafter\def\csname num@c017.gsm.coconut1b.nolat.hi\endcsname{92.1}
\expandafter\def\csname num@c017.gsm.coconut1b.nolat.lo\endcsname{80.9}
\expandafter\def\csname num@c017.gsm.codi.nolat.max\endcsname{72.1}
\expandafter\def\csname num@c017.gsm.codi.nolat.min\endcsname{33.0}
\expandafter\def\csname num@c017.gsm.n_above_half\endcsname{5}
\expandafter\def\csname num@c018.am.coconut1b.sel.adopt\endcsname{2.2}
\expandafter\def\csname num@c018.am.coconut1b.sel.same\endcsname{6.7}
\expandafter\def\csname num@c018.am.codi.sel.adopt.max\endcsname{28.7}
\expandafter\def\csname num@c018.am.codi.sel.adopt.min\endcsname{12.7}
\expandafter\def\csname num@c018.am.codi.sel.gap3.lo.min\endcsname{4.4}
\expandafter\def\csname num@c018.am.codi.sel.recipients.max\endcsname{56}
\expandafter\def\csname num@c018.am.codi.sel.recipients.min\endcsname{23}
\expandafter\def\csname num@c018.am.codi.sel.same.agree.n.max\endcsname{24}
\expandafter\def\csname num@c018.am.codi.sel.same.disagree.max\endcsname{35.1}
\expandafter\def\csname num@c018.am.codi.sel.same.disagree.min\endcsname{16.0}
\expandafter\def\csname num@c018.am.codi.sel.same.max\endcsname{29.2}
\expandafter\def\csname num@c018.am.codi.sel.same.min\endcsname{16.0}
\expandafter\def\csname num@c018.dm.coconut1b.sel.adopt\endcsname{5.4}
\expandafter\def\csname num@c018.dm.coconut1b.sel.gap.same.agree\endcsname{-0.3}
\expandafter\def\csname num@c018.dm.coconut1b.sel.gap.same.agree.hi\endcsname{4.3}
\expandafter\def\csname num@c018.dm.coconut1b.sel.gap.same.agree.lo\endcsname{-7.0}
\expandafter\def\csname num@c018.dm.coconut1b.sel.same.agree\endcsname{5.7}
\expandafter\def\csname num@c018.dm.codi.all.adopt.max\endcsname{33.5}
\expandafter\def\csname num@c018.dm.codi.all.adopt.min\endcsname{17.1}
\expandafter\def\csname num@c018.dm.codi.sel.adopt.max\endcsname{48.6}
\expandafter\def\csname num@c018.dm.codi.sel.adopt.min\endcsname{26.3}
\expandafter\def\csname num@c018.dm.codi.sel.ctrl3.max\endcsname{0.9}
\expandafter\def\csname num@c018.dm.codi.sel.dmath.gap.same.agree.max\endcsname{53.0}
\expandafter\def\csname num@c018.dm.codi.sel.dmath.gap.same.agree.min\endcsname{32.8}
\expandafter\def\csname num@c018.dm.codi.sel.gap.same.agree.lo.max\endcsname{35.6}
\expandafter\def\csname num@c018.dm.codi.sel.gap.same.agree.lo.min\endcsname{12.8}
\expandafter\def\csname num@c018.dm.codi.sel.gap.same.agree.max\endcsname{45.9}
\expandafter\def\csname num@c018.dm.codi.sel.gap.same.agree.min\endcsname{24.5}
\expandafter\def\csname num@c018.dm.codi.sel.nog0.gap.same.agree.max\endcsname{41.4}
\expandafter\def\csname num@c018.dm.codi.sel.nog0.gap.same.agree.min\endcsname{21.8}
\expandafter\def\csname num@c018.dm.codi.sel.same.agree.max\endcsname{8.1}
\expandafter\def\csname num@c018.dm.codi.sel.same.agree.min\endcsname{0.3}
\expandafter\def\csname num@c018.dm.codi.sel.same.agree.n.max\endcsname{1,230}
\expandafter\def\csname num@c018.dm.codi.sel.same.agree.n.min\endcsname{342}
\expandafter\def\csname num@c018.dm.codi.sel.same.disagree.max\endcsname{38.9}
\expandafter\def\csname num@c018.dm.codi.sel.same.disagree.min\endcsname{11.2}
\expandafter\def\csname num@c018.dm.codi.sel.same.max\endcsname{22.4}
\expandafter\def\csname num@c018.dm.codi.sel.same.min\endcsname{8.1}
\expandafter\def\csname num@c018.dm.codi.sel.same.split.lo.max\endcsname{27.7}
\expandafter\def\csname num@c018.dm.codi.sel.same.split.lo.min\endcsname{4.8}
\expandafter\def\csname num@c018.dm.codi.sel.same.split.max\endcsname{36.2}
\expandafter\def\csname num@c018.dm.codi.sel.same.split.min\endcsname{10.9}
\expandafter\def\csname num@c018.gsm.coconut1b.all.adopt\endcsname{4.1}
\expandafter\def\csname num@c018.gsm.codi.all.adopt.max\endcsname{55.0}
\expandafter\def\csname num@c018.gsm.codi.all.adopt.min\endcsname{26.6}
\expandafter\def\csname num@c018.gsm.codi.sel.adopt.max\endcsname{65.3}
\expandafter\def\csname num@c018.gsm.codi.sel.adopt.min\endcsname{29.5}
\expandafter\def\csname num@c018.ma.coconut1b.sel.adopt\endcsname{27.5}
\expandafter\def\csname num@c018.ma.coconut1b.sel.adopt.hi\endcsname{34.8}
\expandafter\def\csname num@c018.ma.coconut1b.sel.adopt.lo\endcsname{20.8}
\expandafter\def\csname num@c018.ma.coconut1b.sel.below.max\endcsname{59.6}
\expandafter\def\csname num@c018.ma.coconut1b.sel.below.min\endcsname{43.0}
\expandafter\def\csname num@c018.ma.coconut1b.sel.same\endcsname{5.2}
\expandafter\def\csname num@c018.ma.codi.all.adopt.max\endcsname{82.4}
\expandafter\def\csname num@c018.ma.codi.all.adopt.min\endcsname{72.2}
\expandafter\def\csname num@c018.ma.codi.sel.adopt.max\endcsname{87.1}
\expandafter\def\csname num@c018.ma.codi.sel.adopt.min\endcsname{70.6}
\expandafter\def\csname num@c018.ma.codi.sel.ctrl.max\endcsname{4.2}
\expandafter\def\csname num@c018.ma.codi.sel.gap.same.lo.max\endcsname{74.4}
\expandafter\def\csname num@c018.ma.codi.sel.gap.same.lo.min\endcsname{60.5}
\expandafter\def\csname num@c018.ma.codi.sel.gap.same.max\endcsname{83.0}
\expandafter\def\csname num@c018.ma.codi.sel.gap.same.min\endcsname{70.0}
\expandafter\def\csname num@c018.ma.six.sel.ctrl.max\endcsname{5.2}
\expandafter\def\csname num@c018.svamp.coconut1b.sel.adopt\endcsname{7.9}
\expandafter\def\csname num@c018.svamp.codi.all.gap.same.lo.min\endcsname{-14.7}
\expandafter\def\csname num@c018.svamp.codi.sel.adopt.max\endcsname{60.1}
\expandafter\def\csname num@c018.svamp.codi.sel.adopt.min\endcsname{38.5}
\expandafter\def\csname num@c018.svamp.codi.sel.gap.same.lo.max\endcsname{22.3}
\expandafter\def\csname num@c018.svamp.codi.sel.gap.same.lo.min\endcsname{4.0}
\expandafter\def\csname num@c018.svamp.codi.sel.gap.same.max\endcsname{41.2}
\expandafter\def\csname num@c018.svamp.codi.sel.gap.same.min\endcsname{24.1}
\expandafter\def\csname num@c018.svamp.codi.sel.gap3.lo.min\endcsname{27.6}
\expandafter\def\csname num@c018.svamp.codi.sel.same.max\endcsname{24.4}
\expandafter\def\csname num@c018.svamp.codi.sel.same.min\endcsname{7.1}
\expandafter\def\csname num@c110.ma.answer\endcsname{17.7}
\expandafter\def\csname num@c110.ma.index2.operator.top5\endcsname{55.8}
\expandafter\def\csname num@c110.ma.index3.operand.rank2\endcsname{78.5}
\expandafter\def\csname num@c110.ma.index3.operand.top5\endcsname{94.4}
\expandafter\def\csname num@c110.ma.lens\endcsname{35.8}
\expandafter\def\csname num@c110.ma.lens.chance\endcsname{0.6}
\expandafter\def\csname num@c110.ma.lens.hi\endcsname{41.7}
\expandafter\def\csname num@c110.ma.lens.lo\endcsname{30.0}
\expandafter\def\csname num@c110.ma.members\endcsname{414}
\expandafter\def\csname num@c110.ma.unread.empty.min\endcsname{93.7}
\expandafter\def\csname num@c112.all.d2out.max\endcsname{61.7}
\expandafter\def\csname num@c112.all.d2out.min\endcsname{44.0}
\expandafter\def\csname num@c112.all.donors.max\endcsname{22}
\expandafter\def\csname num@c112.all.donors.min\endcsname{8}
\expandafter\def\csname num@c112.ctrl.max\endcsname{1.7}
\expandafter\def\csname num@c112.ctrl.positions\endcsname{5}
\expandafter\def\csname num@c112.d2out.lo.min\endcsname{23.7}
\expandafter\def\csname num@c112.donors.high.max\endcsname{7}
\expandafter\def\csname num@c112.donors.high.min\endcsname{3}
\expandafter\def\csname num@c112.donors.low.max\endcsname{6}
\expandafter\def\csname num@c112.donors.low.min\endcsname{3}
\expandafter\def\csname num@c112.mindonors\endcsname{12}
\expandafter\def\csname num@c112.outside.onestep\endcsname{73.5}
\expandafter\def\csname num@c112.outside.onestep.hi\endcsname{85.7}
\expandafter\def\csname num@c112.outside.onestep.k\endcsname{72}
\expandafter\def\csname num@c112.outside.onestep.lo\endcsname{57.6}
\expandafter\def\csname num@c112.outside.onestep.n\endcsname{98}
\expandafter\def\csname num@c112.outside.onestep.other\endcsname{21.3}
\expandafter\def\csname num@c112.outside.onestep.problems\endcsname{42}
\expandafter\def\csname num@c112.outside.problems.shared\endcsname{23}
\expandafter\def\csname num@c112.passing\endcsname{6}
\expandafter\def\csname num@c112.positions\endcsname{9}
\expandafter\def\csname num@c112.simcot3b.n1.unread.donors.chain\endcsname{69}
\expandafter\def\csname num@c112.simcot3b.n1.unread.first\endcsname{30.6}
\expandafter\def\csname num@c112.simcot3b.n1.unread.first.donors\endcsname{75}
\expandafter\def\csname num@c112.simcot3b.n1.unread.first.hi\endcsname{43.9}
\expandafter\def\csname num@c112.simcot3b.n1.unread.first.in5\endcsname{38.7}
\expandafter\def\csname num@c112.simcot3b.n1.unread.first.lo\endcsname{18.9}
\expandafter\def\csname num@c112.simcot3b.n1.unread.first.out5\endcsname{17.9}
\expandafter\def\csname num@c113.ma.cd1b.n2.transfer\endcsname{75.7}
\expandafter\def\csname num@c113.ma.cd1b.n2.transfer.hi\endcsname{82.7}
\expandafter\def\csname num@c113.ma.cd1b.n2.transfer.lo\endcsname{68.0}
\expandafter\def\csname num@c113.ma.ctrlgain.max\endcsname{0.2}
\expandafter\def\csname num@c113.ma.simcot1b.n1.transfer\endcsname{87.8}
\expandafter\def\csname num@c113.ma.simcot1b.n1.transfer.hi\endcsname{92.6}
\expandafter\def\csname num@c113.ma.simcot1b.n1.transfer.lo\endcsname{81.9}
\expandafter\def\csname num@c113.ma.simcot1b.n1q.transfer\endcsname{86.5}
\expandafter\def\csname num@c113.ma.simcot1b.n1q.transfer.hi\endcsname{91.6}
\expandafter\def\csname num@c113.ma.simcot1b.n1q.transfer.lo\endcsname{80.5}
\expandafter\def\csname num@c113.ma.simcot1b.n3.base.own\endcsname{29.0}
\expandafter\def\csname num@c113.ma.simcot1b.n3.transfer\endcsname{11.9}
\expandafter\def\csname num@c113.ma.simcot1b.n3.transfer.hi\endcsname{19.4}
\expandafter\def\csname num@c113.ma.simcot1b.n3.transfer.lo\endcsname{5.9}
\expandafter\def\csname num@c113.ma.simcot3b.n4.transfer\endcsname{70.0}
\expandafter\def\csname num@c113.ma.simcot3b.n4.transfer.hi\endcsname{77.5}
\expandafter\def\csname num@c113.ma.simcot3b.n4.transfer.lo\endcsname{61.9}
\expandafter\def\csname num@c114.annotated.max\endcsname{3.8}
\expandafter\def\csname num@c114.annotated.min\endcsname{1.7}
\expandafter\def\csname num@c114.cd1b.n2.t2out\endcsname{28.6}
\expandafter\def\csname num@c114.cd1b.n2.t2out.hi\endcsname{36.2}
\expandafter\def\csname num@c114.cd1b.n2.t2out.lo\endcsname{21.7}
\expandafter\def\csname num@c114.ctrl.max\endcsname{0.0}
\expandafter\def\csname num@c114.mismatch.max\endcsname{1.0}
\expandafter\def\csname num@c114.planted.max\endcsname{7.6}
\expandafter\def\csname num@c114.simcot1b.n1.t2out\endcsname{59.8}
\expandafter\def\csname num@c114.simcot1b.n1.t2out.hi\endcsname{68.2}
\expandafter\def\csname num@c114.simcot1b.n1.t2out.lo\endcsname{51.3}
\expandafter\def\csname num@c114.simcot1b.n1q.t2out\endcsname{57.0}
\expandafter\def\csname num@c114.simcot3b.n4.donors.never\endcsname{131}
\expandafter\def\csname num@c114.simcot3b.n4.kv.donors\endcsname{204}
\expandafter\def\csname num@c114.simcot3b.n4.t2out\endcsname{18.5}
\expandafter\def\csname num@c114.simcot3b.n4.t2out.hi\endcsname{24.9}
\expandafter\def\csname num@c114.simcot3b.n4.t2out.lo\endcsname{12.8}
\expandafter\def\csname num@c116.ho.cells\endcsname{8}
\expandafter\def\csname num@c116.ho.p.max\endcsname{45.7}
\expandafter\def\csname num@c116.ho.p.min\endcsname{0.0}
\expandafter\def\csname num@c117.am.sel.disagree.lens\endcsname{72.3}
\expandafter\def\csname num@c117.dm.sel.same.agree.moved\endcsname{15.5}
\expandafter\def\csname num@c117.dm.sel.same.agree.moved.hi\endcsname{35.2}
\expandafter\def\csname num@c117.dm.sel.same.agree.moved.lo\endcsname{2.3}
\expandafter\def\csname num@c117.dm.sel.same.disagree.moved.n\endcsname{35}
\expandafter\def\csname num@c117.ma.all.adopt\endcsname{86.0}
\expandafter\def\csname num@c117.ma.all.adopt.hi\endcsname{89.7}
\expandafter\def\csname num@c117.ma.all.adopt.lo\endcsname{82.2}
\expandafter\def\csname num@c117.ma.all.adopt.n\endcsname{1,832}
\expandafter\def\csname num@c117.ma.all.ctrlidx\endcsname{0.16}
\expandafter\def\csname num@c117.ma.all.even\endcsname{18.0}
\expandafter\def\csname num@c117.ma.all.even.hi\endcsname{21.6}
\expandafter\def\csname num@c117.ma.all.even.lo\endcsname{14.6}
\expandafter\def\csname num@c117.ma.sel.adopt\endcsname{92.4}
\expandafter\def\csname num@c117.ma.unsel.adopt\endcsname{69.5}
\expandafter\def\csname num@c126.am.sel.disagree.lens\endcsname{63.9}
\expandafter\def\csname num@c126.dm.sel.same.agree.moved\endcsname{5.4}
\expandafter\def\csname num@c126.gsm.sel.adopt\endcsname{63.9}
\expandafter\def\csname num@c126.gsm.sel.adopt.hi\endcsname{74.3}
\expandafter\def\csname num@c126.gsm.sel.adopt.lo\endcsname{52.3}
\expandafter\def\csname num@c126.gsm.sel.adopt.n\endcsname{402}
\expandafter\def\csname num@c126.gsm.sel.ctrlidx\endcsname{0.00}
\expandafter\def\csname num@c126.ma.sel.adopt\endcsname{85.0}
\expandafter\def\csname num@c126.ma.sel.adopt.hi\endcsname{88.8}
\expandafter\def\csname num@c126.ma.sel.adopt.lo\endcsname{80.9}
\expandafter\def\csname num@c126.ma.sel.adopt.n\endcsname{1,692}
\expandafter\def\csname num@c126.ma.sel.ctrlidx\endcsname{0.06}
\expandafter\def\csname num@c127.ho.other.chain\endcsname{6.1}
\expandafter\def\csname num@c127.ho.other.lens\endcsname{57.1}
\expandafter\def\csname num@c127.ho.other.lens.hi\endcsname{86.4}
\expandafter\def\csname num@c127.ho.other.lens.lo\endcsname{29.4}
\expandafter\def\csname num@c127.ho.other.lens.n\endcsname{49}
\expandafter\def\csname num@c127.ho.reads.adopt\endcsname{74.3}
\expandafter\def\csname num@c127.ho.reads.adopt.hi\endcsname{84.6}
\expandafter\def\csname num@c127.ho.reads.adopt.lo\endcsname{62.8}
\expandafter\def\csname num@c127.ho.unread.adopt\endcsname{11.9}
\expandafter\def\csname num@c127.ho.unread.adopt.donors\endcsname{20}
\expandafter\def\csname num@c127.ho.unread.adopt.hi\endcsname{32.8}
\expandafter\def\csname num@c127.ho.unread.adopt.lo\endcsname{0.0}
\expandafter\def\csname num@c127.ma.other.chain\endcsname{40.3}
\expandafter\def\csname num@c127.ma.other.lens\endcsname{53.7}
\expandafter\def\csname num@c127.ma.other.lens.n\endcsname{67}
\expandafter\def\csname num@c127.ma.other.lensminuschain\endcsname{13.4}
\expandafter\def\csname num@c127.ma.other.lensminuschain.hi\endcsname{66.1}
\expandafter\def\csname num@c127.ma.other.lensminuschain.lo\endcsname{-38.2}
\expandafter\def\csname num@c127.ma.reads.adopt\endcsname{88.5}
\expandafter\def\csname num@c127.ma.unread.adopt\endcsname{30.1}
\expandafter\def\csname num@c127.ma.unread.adopt.donors\endcsname{25}
\expandafter\def\csname num@c127.ma.unread.adopt.hi\endcsname{54.2}
\expandafter\def\csname num@c127.ma.unread.adopt.lo\endcsname{9.9}
\expandafter\def\csname num@c130.ho.n.chain\endcsname{6.9}
\expandafter\def\csname num@c130.ho.n.lens\endcsname{48.6}
\expandafter\def\csname num@c130.ho.o.chain\endcsname{0.0}
\expandafter\def\csname num@c130.ho.o.lens\endcsname{72.4}
\expandafter\def\csname num@c130.ho.o.lens.hi\endcsname{90.9}
\expandafter\def\csname num@c130.ho.o.lens.lo\endcsname{51.9}
\expandafter\def\csname num@c130.ma.n.chain\endcsname{77.5}
\expandafter\def\csname num@c130.ma.n.chain.donors\endcsname{9}
\expandafter\def\csname num@c130.ma.n.lens\endcsname{6.7}
\expandafter\def\csname num@c130.ma.o.chain\endcsname{0.0}
\expandafter\def\csname num@c130.ma.o.lens\endcsname{91.9}
\expandafter\def\csname num@c130.train.n.chain\endcsname{10.0}
\expandafter\def\csname num@c130.train.n.lens\endcsname{43.0}
\expandafter\def\csname num@c130.train.o.chain\endcsname{0.3}
\expandafter\def\csname num@c130.train.o.lens\endcsname{65.3}
\expandafter\def\csname num@c134.gd.index2.operand\endcsname{36.2}
\expandafter\def\csname num@c134.gd.index2.operator\endcsname{30.0}
\expandafter\def\csname num@c134.gd.index2.result\endcsname{2.5}
\expandafter\def\csname num@c134.gd.own.lens\endcsname{44.1}
\expandafter\def\csname num@c134.gd.own.lens.hi\endcsname{54.5}
\expandafter\def\csname num@c134.gd.own.lens.lo\endcsname{34.2}
\expandafter\def\csname num@c134.gd.pairs\endcsname{546}
\expandafter\def\csname num@c141.svamp.codi.mean.e.max\endcsname{39.1}
\expandafter\def\csname num@c141.svamp.codi.mean.e.min\endcsname{16.9}
\expandafter\def\csname num@c141.svamp.codi.noise.e.above.max\endcsname{26.1}
\expandafter\def\csname num@c141.svamp.codi.noise.e.above.min\endcsname{9.1}
\expandafter\def\csname num@c141.svamp.codi.noise.e.above.n\endcsname{4}
\expandafter\def\csname num@c141.svamp.codi.noise.e.rest.min\endcsname{-1.5}
\expandafter\def\csname num@c141.svamp.codi.zeros.e.above.max\endcsname{18.5}
\expandafter\def\csname num@c141.svamp.codi.zeros.e.above.min\endcsname{8.9}
\expandafter\def\csname num@c141.svamp.codi.zeros.e.above.n\endcsname{2}
\expandafter\def\csname num@c141.svamp.codi.zeros.e.rest.max\endcsname{1.5}
\expandafter\def\csname num@c141.svamp.codi.zeros.e.rest.min\endcsname{-3.7}
\expandafter\def\csname num@c141.svamp.simcot1b.mean.drop\endcsname{18.9}
\expandafter\def\csname num@c141.svamp.simcot1b.mean.no0.drop\endcsname{2.8}
\expandafter\def\csname num@c141.svamp.simcot8b.mean.modal.k\endcsname{78}
\expandafter\def\csname num@c141.svamp.simcot8b.mean.modal.n\endcsname{162}
\expandafter\def\csname num@c141.svamp.simcot8b.mean.modal.value\endcsname{13}
\expandafter\def\csname num@c141.svamp.zene1b.mean.drop\endcsname{13.1}
\expandafter\def\csname num@c141.svamp.zene1b.mean.no0.drop\endcsname{-4.6}
\expandafter\def\csname num@c143.svamp.recompute.zeros.e\endcsname{-1.9}
\expandafter\def\csname num@c143.svamp.recompute.zeros.e.hi\endcsname{1.9}
\expandafter\def\csname num@c143.svamp.recompute.zeros.e.lo\endcsname{-5.7}
\expandafter\def\csname num@c143to146.svamp.hold.e.max\endcsname{70.5}
\expandafter\def\csname num@c143to146.svamp.hold.e.min\endcsname{14.6}
\expandafter\def\csname num@c143to146.svamp.lens.rest.max\endcsname{74.7}
\expandafter\def\csname num@c143to146.svamp.lens.rest.min\endcsname{57.1}
\expandafter\def\csname num@c144.svamp.hold.ctrlcost.max\endcsname{61.2}
\expandafter\def\csname num@c144.svamp.hold.zeros.e\endcsname{14.6}
\expandafter\def\csname num@c144.svamp.hold.zeros.e.hi\endcsname{24.6}
\expandafter\def\csname num@c144.svamp.hold.zeros.e.lo\endcsname{4.8}
\expandafter\def\csname num@c144.svamp.lens.idx0\endcsname{16.5}
\expandafter\def\csname num@c144.svamp.lens.idx2\endcsname{27.2}
\expandafter\def\csname num@c144.svamp.recompute.zeros.e\endcsname{3.6}
\expandafter\def\csname num@c144.svamp.recompute.zeros.e.hi\endcsname{12.3}
\expandafter\def\csname num@c144.svamp.recompute.zeros.e.lo\endcsname{-5.8}
\expandafter\def\csname num@c146.svamp.hold.ctrlcost.max\endcsname{2.2}
\expandafter\def\csname num@c147.reads.adopt\endcsname{76.2}
\expandafter\def\csname num@c147.unread.chain\endcsname{5.3}
\expandafter\def\csname num@c147.unread.lens\endcsname{55.8}
\expandafter\def\csname num@c147.unread.lens.hi\endcsname{72.6}
\expandafter\def\csname num@c147.unread.lens.lo\endcsname{39.0}
\expandafter\def\csname num@c148.delta.max\endcsname{23.3}
\expandafter\def\csname num@c148.delta.min\endcsname{3.5}
\expandafter\def\csname num@c148.movedshare.l.max\endcsname{76}
\expandafter\def\csname num@c148.movedshare.l.min\endcsname{56}
\expandafter\def\csname num@c148.number.chance.max\endcsname{0.1}
\expandafter\def\csname num@c148.number.donoranswer.max\endcsname{1.0}
\expandafter\def\csname num@c148.number.l.max\endcsname{22.0}
\expandafter\def\csname num@c148.number.l.min\endcsname{6.0}
\expandafter\def\csname num@c148.reads.moved.max\endcsname{1.0}
\expandafter\def\csname num@c148.reads.moved.min\endcsname{0.2}
\expandafter\def\csname num@c148.recipients\endcsname{250}
\expandafter\def\csname num@c148.simcot3b.delta\endcsname{4.0}
\expandafter\def\csname num@c148.simcot3b.delta.hi\endcsname{8.0}
\expandafter\def\csname num@c148.simcot3b.delta.lo\endcsname{0.9}
\expandafter\def\csname num@c148.zene1b.delta\endcsname{3.5}
\expandafter\def\csname num@c148.zene1b.delta.hi\endcsname{7.3}
\expandafter\def\csname num@c148.zene1b.delta.lo\endcsname{0.4}
\expandafter\def\csname num@c152.train.cd1b.none.n\endcsname{383}
\expandafter\def\csname num@c152.train.cd1b.pair.vs02\endcsname{38.4}
\expandafter\def\csname num@c152.train.cd1b.pair.vs02.hi\endcsname{44.1}
\expandafter\def\csname num@c152.train.cd1b.pair.vs02.lo\endcsname{32.4}
\expandafter\def\csname num@c152.train.cd1b.x1.cost\endcsname{-2.1}
\expandafter\def\csname num@c152.train.cd1b.x4.cost\endcsname{-3.7}
\expandafter\def\csname num@c154.train.cd1b.diff.donorfirst\endcsname{74.8}
\expandafter\def\csname num@c154.train.cd1b.none\endcsname{70.0}
\expandafter\def\csname num@c154.train.cd1b.none.hi\endcsname{74.4}
\expandafter\def\csname num@c154.train.cd1b.none.lo\endcsname{65.5}
\expandafter\def\csname num@c154.train.cd1b.recipients\endcsname{383}
\expandafter\def\csname num@c158.unread.chain.max\endcsname{5.1}
\expandafter\def\csname num@c158.unread.chain.min\endcsname{1.2}
\expandafter\def\csname num@c158.unread.ctrl.max\endcsname{1.9}
\expandafter\def\csname num@c158.unread.lens.max\endcsname{67.9}
\expandafter\def\csname num@c158.unread.lens.min\endcsname{52.9}
\expandafter\def\csname num@c160.early.answer.max\endcsname{5.0}
\expandafter\def\csname num@c160.early.answer.min\endcsname{3.4}
\expandafter\def\csname num@c160.early.lens.max\endcsname{17.9}
\expandafter\def\csname num@c160.early.lens.min\endcsname{4.9}
\expandafter\def\csname num@c160.late.answer.max\endcsname{17.7}
\expandafter\def\csname num@c160.late.answer.min\endcsname{15.8}
\expandafter\def\csname num@c160.late.lens.max\endcsname{35.8}
\expandafter\def\csname num@c160.late.lens.min\endcsname{25.1}
\expandafter\def\csname num@c160.recipe.others.max.max\endcsname{0.6}
\expandafter\def\csname num@c160.recipe.own.empty.min\endcsname{88.2}
\expandafter\def\csname num@c160.seed2.answer.at.read.max\endcsname{42.5}
\expandafter\def\csname num@c160.seed2.answer.at.read.min\endcsname{31.1}
\expandafter\def\csname num@c170.am.coco.drop\endcsname{21.5}
\expandafter\def\csname num@c170.am.coco.drop.beyond\endcsname{20.5}
\expandafter\def\csname num@c170.am.coco.plane.kept\endcsname{17.8}
\expandafter\def\csname num@c170.am.simcoco.drop\endcsname{14.3}
\expandafter\def\csname num@c170.am.simcoco.drop.beyond\endcsname{14.1}
\expandafter\def\csname num@c170.am.simcoco.plane.adopt\endcsname{38.8}
\expandafter\def\csname num@c170.am.simcoco.plane.ratio\endcsname{59.8}
\expandafter\def\csname num@c170.dm.coco.drop\endcsname{15.1}
\expandafter\def\csname num@c170.dm.coco.drop.hi\endcsname{19.2}
\expandafter\def\csname num@c170.dm.coco.drop.lo\endcsname{11.5}
\expandafter\def\csname num@c170.dm.coco.plane.adopt\endcsname{26.8}
\expandafter\def\csname num@c170.dm.coco.plane.adopt.hi\endcsname{34.8}
\expandafter\def\csname num@c170.dm.coco.plane.adopt.lo\endcsname{19.8}
\expandafter\def\csname num@c170.dm.coco.plane.kept\endcsname{29.2}
\expandafter\def\csname num@c170.dm.coco.plane.ratio\endcsname{51.4}
\expandafter\def\csname num@c171.am.coconut1b.lens\endcsname{1.2}
\expandafter\def\csname num@c171.am.codi.annot.max\endcsname{2.9}
\expandafter\def\csname num@c171.am.codi.annot.min\endcsname{1.8}
\expandafter\def\csname num@c171.am.codi.donors.max\endcsname{65}
\expandafter\def\csname num@c171.am.codi.donors.min\endcsname{44}
\expandafter\def\csname num@c171.am.codi.lens.max\endcsname{75.1}
\expandafter\def\csname num@c171.am.codi.lens.min\endcsname{49.4}
\expandafter\def\csname num@c171.am.codi.lminusannot.lo.min\endcsname{35.6}
\expandafter\def\csname num@c171.am.codi.moved.lens.max\endcsname{85.4}
\expandafter\def\csname num@c171.am.codi.moved.lens.min\endcsname{59.7}
\expandafter\def\csname num@c171.dm.coconut1b.lens\endcsname{3.0}
\expandafter\def\csname num@c171.dm.codi.annot.max\endcsname{15.1}
\expandafter\def\csname num@c171.dm.codi.annot.min\endcsname{3.0}
\expandafter\def\csname num@c171.dm.codi.chance.max\endcsname{0.98}
\expandafter\def\csname num@c171.dm.codi.donoranswer.max\endcsname{1.4}
\expandafter\def\csname num@c171.dm.codi.donors.max\endcsname{133}
\expandafter\def\csname num@c171.dm.codi.donors.min\endcsname{100}
\expandafter\def\csname num@c171.dm.codi.lens.max\endcsname{30.5}
\expandafter\def\csname num@c171.dm.codi.lens.min\endcsname{20.0}
\expandafter\def\csname num@c171.dm.codi.lminusannot.max\endcsname{18.9}
\expandafter\def\csname num@c171.dm.codi.lminusannot.min\endcsname{11.3}
\expandafter\def\csname num@c171.dm.codi.moved.lens.max\endcsname{43.0}
\expandafter\def\csname num@c171.dm.codi.moved.lens.min\endcsname{30.1}
\expandafter\def\csname num@c171.dm.simcot1b.lminusannot\endcsname{11.3}
\expandafter\def\csname num@c171.dm.simcot1b.lminusannot.hi\endcsname{27.0}
\expandafter\def\csname num@c171.dm.simcot1b.lminusannot.lo\endcsname{-4.3}
\expandafter\def\csname num@c172.am.simcot1b.projtop.change\endcsname{5.0}
\expandafter\def\csname num@c172.dm.cd1b.hproj.delta\endcsname{5.9}
\expandafter\def\csname num@c172.dm.cd1b.hproj.delta.hi\endcsname{8.2}
\expandafter\def\csname num@c172.dm.cd1b.hproj.delta.lo\endcsname{3.5}
\expandafter\def\csname num@c172.dm.cd1b.principal.share\endcsname{99.4}
\expandafter\def\csname num@c172.dm.simcot1b.hproj.delta\endcsname{4.0}
\expandafter\def\csname num@c172.dm.simcot1b.hproj.delta.hi\endcsname{6.3}
\expandafter\def\csname num@c172.dm.simcot1b.hproj.delta.lo\endcsname{1.7}
\expandafter\def\csname num@c172.dm.simcot1b.pairs\endcsname{2,712}
\expandafter\def\csname num@c172.dm.simcot1b.recipients\endcsname{433}
\expandafter\def\csname num@c172.dm.simcot1b.zeros.change\endcsname{83.6}
\expandafter\def\csname num@c172.dm.simcot3b.hproj.delta\endcsname{1.6}
\expandafter\def\csname num@c172.dm.simcot3b.hproj.delta.hi\endcsname{3.8}
\expandafter\def\csname num@c172.dm.simcot3b.hproj.delta.lo\endcsname{-0.2}
\expandafter\def\csname num@c172.dm.simcot3b.pairs\endcsname{3,600}
\expandafter\def\csname num@c172.dm.simcot3b.principal.share\endcsname{98.3}
\expandafter\def\csname num@c172.dm.simcot3b.recipients\endcsname{590}
\expandafter\def\csname num@c172.dm.simcot3b.zeros.change\endcsname{67.1}
\expandafter\def\csname num@c172.dm.three.classmean.max\endcsname{71.2}
\expandafter\def\csname num@c172.dm.three.classmean.min\endcsname{52.9}
\expandafter\def\csname num@c172.dm.three.hproj.change.max\endcsname{13.9}
\expandafter\def\csname num@c172.dm.three.hproj.change.min\endcsname{4.8}
\expandafter\def\csname num@c172.dm.three.hproj.excess.max\endcsname{7.3}
\expandafter\def\csname num@c172.dm.three.hproj.excess.min\endcsname{1.9}
\expandafter\def\csname num@c172.dm.three.proj.change.max\endcsname{3.1}
\expandafter\def\csname num@c172.dm.three.proj.change.min\endcsname{1.2}
\expandafter\def\csname num@c172.dm.three.projtop.change.max\endcsname{3.4}
\expandafter\def\csname num@c172.dm.three.projtop.change.min\endcsname{1.5}
\expandafter\def\csname num@c172.dm.three.share.max\endcsname{97.2}
\expandafter\def\csname num@c172.dm.three.share.min\endcsname{87.9}
\expandafter\def\csname num@c190.dm.three.j16.de.max\endcsname{27.9}
\expandafter\def\csname num@c190.dm.three.j16.de.min\endcsname{9.4}
\expandafter\def\csname num@c190.dm.three.j16.dp.lo.min\endcsname{3.4}
\expandafter\def\csname num@c190.dm.three.j16.dp.max\endcsname{12.0}
\expandafter\def\csname num@c190.dm.three.j16.dp.min\endcsname{6.7}
\expandafter\def\csname num@c190.dm.three.j8.de.max\endcsname{22.1}
\expandafter\def\csname num@c190.dm.three.j8.de.min\endcsname{8.9}
\expandafter\def\csname num@c190.dm.three.j8.dp.max\endcsname{14.8}
\expandafter\def\csname num@c190.dm.three.j8.dp.min\endcsname{6.6}
\expandafter\def\csname num@c192.dm.cd1b.covered\endcsname{1,615}
\expandafter\def\csname num@c192.dm.cd1b.pairs\endcsname{2,904}
\expandafter\def\csname num@c192.dm.cd1b.rise\endcsname{23.0}
\expandafter\def\csname num@c192.dm.cd1b.rise.hi\endcsname{32.2}
\expandafter\def\csname num@c192.dm.cd1b.rise.lo\endcsname{14.4}
\expandafter\def\csname num@c192.dm.simcot1b.covered\endcsname{1,776}
\expandafter\def\csname num@c192.dm.simcot1b.pairs\endcsname{2,712}
\expandafter\def\csname num@c192.dm.simcot1b.rise\endcsname{31.9}
\expandafter\def\csname num@c192.dm.simcot1b.rise.hi\endcsname{39.0}
\expandafter\def\csname num@c192.dm.simcot1b.rise.lo\endcsname{24.2}
\expandafter\def\csname num@c192.dm.simcot3b.at.donor.donor\endcsname{62.2}
\expandafter\def\csname num@c192.dm.simcot3b.at.donor.recipient\endcsname{4.9}
\expandafter\def\csname num@c192.dm.simcot3b.at.recipient.donor\endcsname{0.4}
\expandafter\def\csname num@c192.dm.simcot3b.at.recipient.recipient\endcsname{70.5}
\expandafter\def\csname num@c192.dm.simcot3b.covered\endcsname{2,863}
\expandafter\def\csname num@c192.dm.simcot3b.fall\endcsname{23.6}
\expandafter\def\csname num@c192.dm.simcot3b.fall.hi\endcsname{27.9}
\expandafter\def\csname num@c192.dm.simcot3b.fall.lo\endcsname{17.5}
\expandafter\def\csname num@c192.dm.simcot3b.pairs\endcsname{3,600}
\expandafter\def\csname num@c192.dm.simcot3b.rise\endcsname{35.9}
\expandafter\def\csname num@c192.dm.simcot3b.rise.hi\endcsname{40.4}
\expandafter\def\csname num@c192.dm.simcot3b.rise.lo\endcsname{29.9}
\expandafter\def\csname num@gpt2.am.sel.adopt.max\endcsname{89.7}
\expandafter\def\csname num@gpt2.am.sel.adopt.min\endcsname{64.8}
\expandafter\def\csname num@gpt2.am.sel.chance.max\endcsname{0.62}
\expandafter\def\csname num@gpt2.am.sel.ctrlidx.max\endcsname{0.75}
\expandafter\def\csname num@gpt2.am.sel.edit.max\endcsname{94.0}
\expandafter\def\csname num@gpt2.am.sel.edit.min\endcsname{71.6}
\expandafter\def\csname num@gpt2.dm.sel.adopt.max\endcsname{69.3}
\expandafter\def\csname num@gpt2.dm.sel.adopt.min\endcsname{51.0}
\expandafter\def\csname num@gpt2.dm.sel.chance.max\endcsname{0.95}
\expandafter\def\csname num@gpt2.dm.sel.ctrlidx.max\endcsname{0.35}
\expandafter\def\csname num@gpt2.dm.sel.disagree.annot.max\endcsname{8.0}
\expandafter\def\csname num@gpt2.dm.sel.disagree.annot.min\endcsname{5.0}
\expandafter\def\csname num@gpt2.dm.sel.disagree.lens.max\endcsname{46.0}
\expandafter\def\csname num@gpt2.dm.sel.disagree.lens.min\endcsname{33.1}
\expandafter\def\csname num@gpt2.dm.sel.edit.max\endcsname{67.3}
\expandafter\def\csname num@gpt2.dm.sel.edit.min\endcsname{54.2}
\expandafter\def\csname num@gpt2.dm.sel.same.agree.moved.max\endcsname{15.5}
\expandafter\def\csname num@gpt2.dm.sel.same.agree.moved.min\endcsname{3.3}
\expandafter\def\csname num@gpt2.dm.sel.same.disagree.moved.max\endcsname{42.6}
\expandafter\def\csname num@gpt2.dm.sel.same.disagree.moved.min\endcsname{24.0}
\expandafter\def\csname num@setup.acc.coconut.authors\endcsname{33.1}
\expandafter\def\csname num@setup.acc.coconut.seeds.max\endcsname{35.0}
\expandafter\def\csname num@setup.acc.coconut.seeds.min\endcsname{33.4}
\expandafter\def\csname num@setup.acc.codi.authors\endcsname{42.5}
\expandafter\def\csname num@setup.acc.codi.seeds.max\endcsname{41.8}
\expandafter\def\csname num@setup.acc.codi.seeds.min\endcsname{41.4}
\expandafter\def\csname num@setup.acc.n\endcsname{1,319}
\expandafter\def\csname num@setup.boot.level\endcsname{95}
\expandafter\def\csname num@setup.boot.resamples\endcsname{2,000}
\expandafter\def\csname num@setup.llama.coconut1b.qualifying\endcsname{6}
\expandafter\def\csname num@setup.llama.entry.level\endcsname{95}
\expandafter\def\csname num@setup.llama.entry.margin\endcsname{10}
\expandafter\def\csname num@setup.llama.entry.maxsize\endcsname{4}
\expandafter\def\csname num@setup.llama.entry.sets\endcsname{98}
\expandafter\def\csname num@setup.llama.entry.specific\endcsname{10}
\expandafter\def\csname num@setup.llama.s.max\endcsname{3}
\expandafter\def\csname num@setup.llama.s.threshold\endcsname{25}
\expandafter\def\csname num@unseen.am.candidates\endcsname{939}
\expandafter\def\csname num@unseen.am.hand.inspected\endcsname{63}
\expandafter\def\csname num@unseen.am.hand.removed\endcsname{4}
\expandafter\def\csname num@unseen.am.overlap.removed\endcsname{673}
\expandafter\def\csname num@unseen.am.problems\endcsname{262}
\expandafter\def\csname num@unseen.am.two\endcsname{231}
\expandafter\def\csname num@unseen.am.two.asdiv\endcsname{189}
\expandafter\def\csname num@unseen.am.two.groups\endcsname{211}
\expandafter\def\csname num@unseen.am.two.groups.largest\endcsname{6}
\expandafter\def\csname num@unseen.am.two.mawps\endcsname{42}
\expandafter\def\csname num@unseen.dm.candidates\endcsname{2,198}
\expandafter\def\csname num@unseen.dm.hand.inspected\endcsname{346}
\expandafter\def\csname num@unseen.dm.hand.removed\endcsname{9}
\expandafter\def\csname num@unseen.dm.overlap.removed\endcsname{49}
\expandafter\def\csname num@unseen.dm.problems\endcsname{1,891}
\expandafter\def\csname num@unseen.dm.two\endcsname{1,493}
\expandafter\def\csname num@unseen.dm.two.dmath\endcsname{775}
\expandafter\def\csname num@unseen.dm.two.excluded.equation\endcsname{76}
\expandafter\def\csname num@unseen.dm.two.excluded.mistake\endcsname{134}
\expandafter\def\csname num@unseen.dm.two.groups\endcsname{689}
\expandafter\def\csname num@unseen.dm.two.groups.largest\endcsname{139}
\expandafter\def\csname num@unseen.dm.two.mathqa\endcsname{718}
\expandafter\def\csname num@unseen.dm.two.used\endcsname{1,283}

\newcommand{\ckpt}[1]{\nolinkurl{#1}}
\newcommand{\CodiG}{CODI-GPT2}
\newcommand{\SimCodiG}{SIM-CoT-CODI-GPT2}
\newcommand{\CocoG}{Coconut-GPT2}
\newcommand{\SimCocoG}{SIM-CoT-Coconut-GPT2}
\newcommand{\CodiZ}{CODI-1B\textsuperscript{z}}
\newcommand{\CodiC}{CODI-1B\textsuperscript{c}}
\newcommand{\SimOne}{SIM-CoT-1B}
\newcommand{\SimThree}{SIM-CoT-3B}
\newcommand{\SimEight}{SIM-CoT-8B}
\newcommand{\CocoOne}{Coconut-1B}
\newcommand{\xv}[1]{x_{#1}}
\newcommand{\hv}[1]{h_{#1}}
\newcommand{\hash}{\texttt{\#\#\#}}

\icmltitlerunning{What the logit lens shows about continuous thoughts}

\begin{document}

\twocolumn[
  \icmltitle{What the logit lens shows about continuous thoughts,\\ and what it misses}
  \begin{icmlauthorlist}
    \icmlauthor{Mohamed Amine Merzouk}{mila,mcgill}
    \icmlauthor{Adam Oberman}{mila,mcgill}
  \end{icmlauthorlist}
  \icmlaffiliation{mila}{Mila -- Quebec AI Institute}
  \icmlaffiliation{mcgill}{McGill University}
  \icmlcorrespondingauthor{Mohamed Amine Merzouk}{\href{mailto:mohamed-amine.merzouk@mila.quebec}{\texttt{mohamed-amine.merzouk@mila.quebec}}}
  \icmlkeywords{latent reasoning, continuous thoughts, logit lens, activation patching, interpretability}
  \vskip 0.3in
]
\printAffiliationsAndNotice{}

\begin{abstract}
Latent reasoning models reason in continuous hidden states instead of text. Their
reasoning cannot be read, so overseeing it depends on tools that decode those states,
most often the logit lens. On arithmetic problems the lens reads many of these thoughts
as the intermediate results of a worked solution. We test whether such a readout shows
what the model uses. We copy the thought in which the lens reads an intermediate result
from one problem into another, and check whether the answer computes with the copied
number. In checkpoints from GPT-2 to Llama 3.1 8B, the lens finds the thought that
carries the number, also on new unseen problems. Where the
lens and the annotated solution name different numbers, a transplant passes on the
lens-read number more often than the annotated one. The lens does not
show how that value is held: in CODI GPT-2 checkpoints, removing the directions the lens
reads costs the answer little, and exchanging them alone makes the
lens read the other problem's number far more often than it brings the answer to that
number. In one checkpoint, a thought whose top lens token is a separator carries the
next operation. For oversight, a lens readout confirmed by such a transplant can locate
the value a model computes with, but a separator as the top token does not mean an empty
thought, and an edit along the lens's directions can change what the lens reads without
moving the answer to match.
\end{abstract}

\section{Introduction}\label{sec:intro}

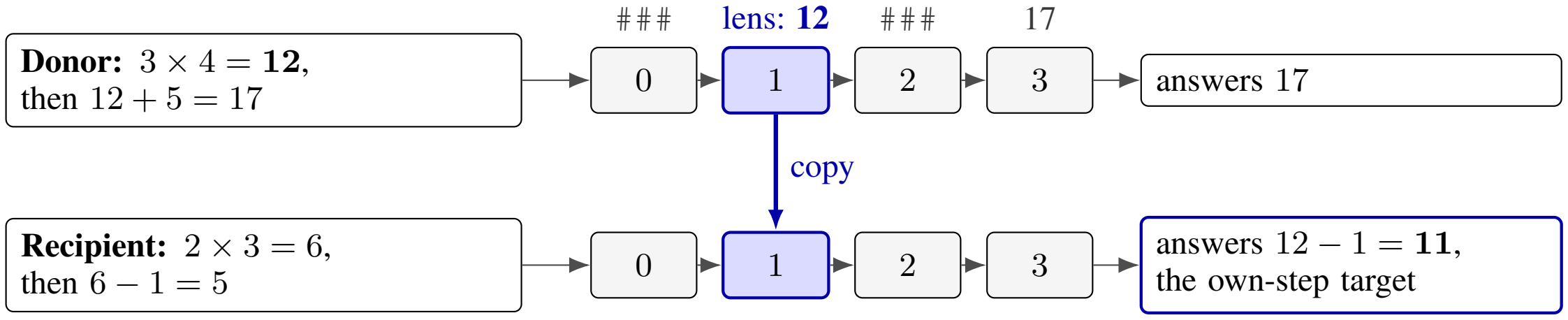
\begin{figure*}[t]
\centering
\begin{tikzpicture}[
  font=\small, >={Latex[length=2mm]},
  q/.style={draw, rounded corners=2pt, align=left, inner sep=4pt, text width=4.6cm},
  th/.style={draw, rounded corners=2pt, minimum width=1.0cm, minimum height=0.62cm,
    fill=gray!8},
  sel/.style={th, fill=blue!14, draw=blue!65!black, thick},
  lens/.style={font=\footnotesize, text=gray!45!black},
  ans/.style={draw, rounded corners=2pt, align=left, inner sep=4pt, text width=3.7cm}]
  \node[q] (dq) at (0,1.75) {\textbf{Donor:} $3 \times 4 = \mathbf{12}$,\\ then $12 + 5 = 17$};
  \node[th]  (d0) at (3.6,1.75) {$0$};
  \node[sel] (d1) at (4.85,1.75) {$1$};
  \node[th]  (d2) at (6.1,1.75) {$2$};
  \node[th]  (d3) at (7.35,1.75) {$3$};
  \node[ans] (da) at (10.3,1.75) {answers $17$};
  \node[lens, above=1pt of d0] {\hash};
  \node[lens, above=1pt of d1, text=blue!65!black] {lens: \textbf{12}};
  \node[lens, above=1pt of d2] {\hash};
  \node[lens, above=1pt of d3] {17};
  \node[q] (rq) at (0,0) {\textbf{Recipient:} $2 \times 3 = 6$,\\ then $6 - 1 = 5$};
  \node[th]  (r0) at (3.6,0) {$0$};
  \node[sel] (r1) at (4.85,0) {$1$};
  \node[th]  (r2) at (6.1,0) {$2$};
  \node[th]  (r3) at (7.35,0) {$3$};
  \node[ans, draw=blue!65!black, thick] (ra) at (10.3,0)
    {answers $12 - 1 = \mathbf{11}$,\\ the own-step target};
  \foreach \a/\b in {dq/d0,d0/d1,d1/d2,d2/d3,d3/da,rq/r0,r0/r1,r1/r2,r2/r3,r3/ra}
    \draw[->, gray!60!black] (\a) -- (\b);
  \draw[->, very thick, blue!65!black] (d1.south) -- node[right, font=\footnotesize]
    {copy} (r1.north);
\end{tikzpicture}
\caption{The transplant on one pair of problems. The model reasons in continuous
thoughts, numbered here $0$ to $3$, each fed forward to the next, and the logit lens
reads the donor's intermediate result, $12$, at thought $1$. We copy that thought into
the recipient, which then answers $12 - 1 = 11$: its own second step on the donor's
number. Real checkpoints have six or ten thoughts, and the indices the lens reads differ
between checkpoints (\cref{sec:setup}).}
\label{fig:transplant}
\end{figure*}

Latent reasoning models answer after a sequence of \emph{continuous thoughts}: hidden
states fed back as inputs in place of written reasoning steps
\citep{hao2024training,shen2025codi,wei2025simcot}. A chain of thought written in text
can be read by a monitor. A continuous thought has to be decoded first, so oversight of
these models depends on tools that decode or probe the thoughts
\citep{ferreira2026does,ramjee2026ulterior}. The most common is the logit lens
\citep{nostalgebraist2020interpreting,belrose2023eliciting}, which applies the model's
output layer to a thought. On arithmetic problems it often reads a thought as an
intermediate result of a worked solution. But a
readout shows what is available at a position, not what the model uses. We ask whether a
lens readout shows what the model uses. It could name the right thought and the right
value and still be wrong about how the model holds that value, or miss content that its
top token does not name.

Readable often does not mean used: fine-tuned models answer logic tasks without their
thoughts \citep{dilgren2026are,rizvimartel2026the}, and the lens signatures appear in
control models that do not reason in latents \citep{aswal2026observable}. On arithmetic
the thoughts are used \citep{qiu2026does}, yet targeted edits of a decoded value rarely
steer the answer \citep{cywinski2025interpret,bauer2026codi}, and the one localized
carrier reported in a CODI checkpoint did not recur in new training seeds
\citep{ding2026scit}. In standard transformers, a swap along an intermediate's
unembedding rows redirects answers far less often than one along Jacobian-lens
directions \citep{zahedi2026microlens}, the lens of \citet{gurnee2026verbalizable}. None of this work asks
whether the number that transfers is the lens-read or the annotated one, or removes the
logit lens's own directions from a continuous thought (\cref{sec:related}).

We test the lens with transplants (\cref{fig:transplant}). We use problems with two
arithmetic steps, $a \circ b = r_1$ followed by $r_1 \circ' c = r_2$: a first operation
on two numbers of the question gives an intermediate result, and a second operation
combines it with a third number to give the answer. We take two such problems, a donor
and a recipient, and copy the donor's thought in which the lens reads its intermediate
result into the recipient. If that thought holds the number the answer uses, the
recipient applies its own second step to the donor's number $n^{\mathrm{donor}}$ and
answers $n^{\mathrm{donor}} \circ' c$, the \emph{own-step target}. Neither problem has
this answer, so reaching it shows that the copied thought supplied the number.

We study checkpoints of three latent reasoning recipes (Coconut, CODI and
SIM-CoT): nine public ones, from GPT-2 to Llama 3.1 8B, and six GPT-2 checkpoints that we
retrained from new seeds (\cref{sec:setup}). We find:

\begin{itemize}
  \item \textbf{The lens finds the thought and the number the answer uses}
  (\cref{sec:carries,sec:necessity,sec:model-number}). Copying the thoughts the lens
  reads moves the recipient's answer to the own-step target in every checkpoint, and
  copying the thoughts at other indices almost never does. In the Llama checkpoints
  the rates are \pct{c018.ma.codi.sel.adopt.min} to \pct{c018.ma.codi.sel.adopt.max} of
  pairs on MultiArith and \pct{c018.dm.codi.sel.adopt.min} to
  \pct{c018.dm.codi.sel.adopt.max} on a new set of unseen problems. Where the lens and
  the annotated solution disagree about a donor's intermediate result, a transplant
  passes on the lens-read number more often than the annotated one: the lens reads the
  number the model computed, not the one the solution prescribes. Replacing these
  thoughts by their average over problems costs more answers than the same replacement
  at other indices.
  \item \textbf{CODI GPT-2 checkpoints do not need the lens's directions}
  (\cref{sec:directions}). The lens reads a number by projecting a thought onto the
  output directions of number tokens. In CODI GPT-2 checkpoints, removing from the
  copied thoughts the directions that tell the donor's number from the recipient's
  costs at most \N{c007.ma.all.drop.max} points of own-step answers on MultiArith and
  \N{c007.am.authors.drop} on unseen problems. Exchanging only that part of a thought
  makes the lens read the donor's number in \pct{c006.ma.all.plane.reads.min} to
  \pct{c006.ma.all.plane.reads.max} of pairs, but gives the own-step target in only
  \pct{c006.ma.all.plane.adopt.min} to \pct{c006.ma.all.plane.adopt.max}. What the lens
  reads and what the answer uses come apart.
  \item \textbf{The top token can miss a step} (\cref{sec:empty}). In \CocoG{}, a
  thought the lens reads as the separator \hash{} carries the next operation: copying it
  makes the lens at the next thought read the donor's step in \pct{c110.ma.lens} of
  pairs, against \pct{c110.ma.lens.chance} by chance, and the answer takes that step in
  \pct{c110.ma.answer} with the last thought kept. Which thought carries the step
  moves between retrained seeds.
\end{itemize}

These findings bear on how latent reasoning can be monitored. Once a transplant
confirms it, a lens readout locates a value: it says which thought holds it and which
number the answer takes from the thoughts. It does not describe how the model holds that value. An
empty readout is not an empty thought, so a monitor that reads only the top token can
miss a step. An edit or ablation along the lens's directions can change what the lens
reads without changing what the model does, so removing a value as the lens sees it is
not evidence that the model has lost it. And since the thought that carries a step moves
between training runs, a monitor fitted to one checkpoint need not transfer to another.
We therefore suggest locating with the lens and confirming with a transplant before a
readout is trusted (\cref{sec:limits}). Our tests use two-step arithmetic, models up to
8B and the plain logit lens: they show specific blind spots of a common tool, not that
latent reasoning cannot be monitored.
\section{Setup}\label{sec:setup}

\paragraph{Models.}
A latent reasoning model answers a question after a fixed number of \emph{continuous
thoughts}: positions whose input is not a token but a vector computed at the position
before. Coconut \citep{hao2024training} feeds the last hidden state forward unchanged.
CODI \citep{shen2025codi} passes it through a learned projection and trains the thoughts
by self-distillation from the same model's written chain of thought. SIM-CoT
\citep{wei2025simcot} adds to either recipe a training-time decoder that must recover
step $k$ from thought $k$.

\paragraph{Checkpoints.}
We study nine public checkpoints, all trained by their authors on GSM8k-Aug
\citep{deng2023implicit}, grade-school word problems with solutions written as chains of
equations. Four are GPT-2 checkpoints: CODI, Coconut, and SIM-CoT on each. Five are Llama
checkpoints of 1B to 8B, trained with CODI alone or under SIM-CoT. All have six thoughts
except \SimCocoG{}, which has ten.

We name a checkpoint by recipe and size, as in \CodiG{} or \SimThree{}; a superscript
letter tells apart the two public CODI checkpoints of Llama 3.2 1B, \CodiZ{} and \CodiC{}
(\cref{tab:checkpoints} in \cref{app:checkpoints}). To separate a recipe from one training run, we retrained \CodiG{} and \CocoG{} from three
new seeds each, with accuracy close to the public checkpoints' (\cref{app:checkpoints}).
In a tenth public checkpoint, \CocoOne{} (Coconut on Llama 3.2 1B), the transplant does
not confirm the lens: we report it in \cref{app:carries} and discuss it in
\cref{sec:limits}, and the results below are for the others.

\paragraph{Thoughts and the lens.}
We number thought positions from $0$, the token that opens the thoughts, so six thoughts
have indices $0$ to $5$. At index $k$, $\hv{k}$ is the final-layer state, after the
final layer norm, and $\xv{k}$ is the vector fed forward as the input of index $k+1$:
$\xv{k}=\hv{k}$ in Coconut and $\xv{k}=\mathrm{proj}(\hv{k})$ in CODI. The \emph{logit
lens} \citep{nostalgebraist2020interpreting,belrose2023eliciting} applies the model's
output layer, the unembedding, to $\hv{k}$. The lens \emph{reads} a token at index $k$
when that token scores highest there.

\paragraph{Lens-read and control indices.}
In every checkpoint the lens reads numbers at some indices and format tokens, such as a
separator, at others. For each checkpoint we fix the set $S$ of \emph{lens-read
indices}, where the lens reads the problem's first intermediate result
(\cref{tab:checkpoints}; \cref{app:llama} for Llama). The other indices are
\emph{control indices}: an effect that is specific to $S$ should not appear there. All
inference is unpadded (\cref{app:repro}).

\paragraph{Problems.}
We use two-step problems whose annotated chain is $a \circ b = r_1$ followed by
$r_1 \circ' c = r_2$, as in \cref{sec:intro}, with $r_1$ a single token that the second
step uses once. A checkpoint's \emph{pool} is the set of such problems that it answers
correctly; every problem we transplant from or into comes from the pool.

\paragraph{Pairs.}
Each pool problem serves as a \emph{recipient}. It is paired with up to four donors whose
number differs from its first result, and with up to three \emph{same-number donors},
other problems with the same first result but a different question and answer; on AM
and DM, below, a recipient has more donors of both kinds (\cref{app:unseen}). A
donor's \emph{number} is its annotated $r_1$, except in \CodiG{}, \CocoG{} and their
seeds, and in all four public GPT-2 checkpoints on AM and DM, where it is the number
the donor's own lens reads at $S$. The two usually agree,
and \cref{sec:model-number} studies the donors where they do not.

\paragraph{The transplant.}
A \emph{transplant} at an index set $I$ reruns the recipient with its vectors $\xv{k}$,
$k\in I$, replaced by the donor's, and recomputes everything after them. The
\emph{own-step target} is the recipient's second step applied to the donor's number,
$n^{\mathrm{donor}} \circ' c$, and a pair is \emph{adopted} when the answer equals it.
Pairs are drawn so that the target differs from both problems' answers and first
results. Adoption therefore needs the transplanted vectors to supply a number and the
recipient to compute with it.

\paragraph{Controls.}
A transplant at $S$ has up to four controls. (i) \emph{Control indices}: the donor's
vectors at as many indices outside $S$. (ii) \emph{Noise}, in Llama: random vectors of
the donor's norm at $S$, which tests whether any damage at $S$ moves the answer.
(iii) \emph{Same-number donors}, scored as \emph{moved} when the answer changes at all.
Such a donor brings the recipient's own first result, so it moves the answer only through
something else in its vectors. (iv) \emph{Chance}: each run scored against the targets
of the recipient's other donors.

\paragraph{Selection.}
A recipient is \emph{lens-selected} when its own lens reads its first result at every
index of $S$ (\cref{tab:checkpoints} gives one exception): the lens says where its
value is. Our main rates are over lens-selected recipients. Choosing recipients by the
lens could by itself favor the lens, so we also give rates over all recipients in the
pool. Where the donor's number is lens-read, the donors of those rates are still chosen
by the lens (\cref{app:checkpoints}).

\paragraph{Data.}
GSM8k-Aug's test and validation problems were split once, by index, into a
\emph{development half}, on which we chose $S$ and designed the tests, and a
\emph{held-out half}. MultiArith \citep{roy2015solving} and SVAMP \citep{patel2021nlp}
supply two-step problems that no checkpoint was trained on. We built two further sets later: the \emph{ASDiv--MAWPS set} (AM), from ASDiv
\citep{miao2020asdiv} and MAWPS \citep{koncelkedziorski2016mawps}, and the larger
\emph{DMath--MathQA set} (DM), from DMath \citep{kim2023dmath} and MathQA
\citep{amini2019mathqa}. Neither is in the data on which any checkpoint was trained as a
continuous-thought model, the sense in which we call their problems \emph{unseen}; the
base models' pretraining is not covered (\cref{app:unseen}). Tests on GSM8k-Aug
training problems say so. Intervals are \N{setup.boot.level}\% bootstrap intervals over
problems, and on AM and DM over groups of problems that share a template
(\cref{app:checkpoints}).
\section{The lens-read thought carries the value}
\label{sec:carries}

\begin{figure*}[t]
  \centering
  \includegraphics[width=\textwidth]{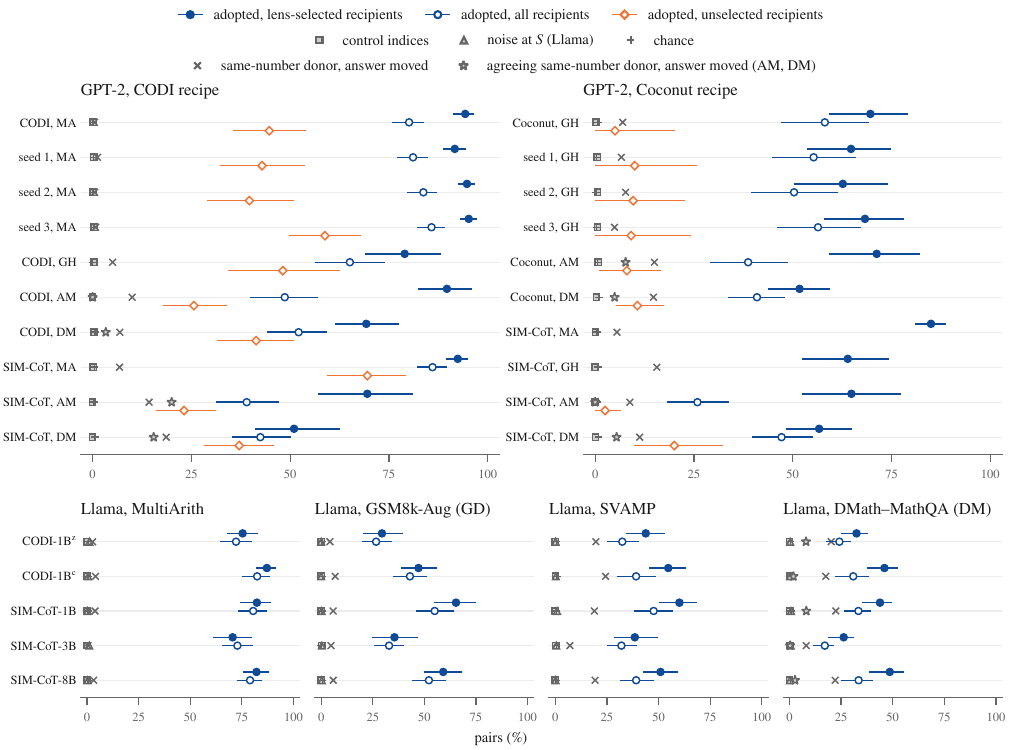}
  \caption{Pairs whose answer is the own-step target after a donor's vectors are
  transplanted at the lens-read indices $S$, for lens-selected, all and (GPT-2)
  unselected recipients, with \N{setup.boot.level}\% intervals, and the rates of controls
  (i) to (iv) of \cref{sec:setup} in gray. Each row is one checkpoint on one set of
  two-step problems (MA: MultiArith; GH, GD: held-out and development half of GSM8k-Aug;
  AM, DM: the ASDiv--MAWPS and DMath--MathQA sets of unseen problems;
  ``seed'': a retrained checkpoint). On AM and DM a star marks the pairs whose answer
  moves with a same-number donor whose own lens reads the shared number
  (\cref{sec:model-number}). The GPT-2 panels drop the recipe from the row names:
  SIM-CoT is \SimCodiG{} (left) and \SimCocoG{} (right). \Cref{app:carries} gives the
  recipients and pairs behind each mark.}
  \label{fig:adoption}
\end{figure*}

In every checkpoint, a donor's vectors at the lens-read indices $S$ make the recipient
compute its own second step on the donor's number far more often than the same vectors
at control indices, noise at $S$ or chance does (\cref{fig:adoption};
\cref{tab:carries-gpt2,tab:carries-llama} give every arm). How often a same-number
donor changes the answer depends on what that donor's own lens reads, the subject of
\cref{sec:model-number}.

\paragraph{GPT-2.}
In \CodiG{} the lens reads the first result at the even indices, $S=\{0,2,4\}$. With a
different donor's $\xv{0}$, $\xv{2}$ and $\xv{4}$, lens-selected recipients give the
own-step target in \pctci{c002.ma.sel.adopt} of \N{c002.ma.sel.adopt.n} MultiArith
pairs, against \pct{c002.ma.sel.ctrlidx} with the donor's vectors at the odd indices.
Over all recipients in the pool the rate is \pct{c002.ma.all.adopt}.

In \CocoG{} the lens reads the first result at one index, $S=\{1\}$, and a donor's
$\xv{1}$ alone gives the target in \pctci{c015.gsm.sel.adopt} of held-out GSM8k-Aug
pairs, against \pct{c015.gsm.sel.ctrlidx} for $\xv{3}$. The three retrained seeds of each
recipe, and the SIM-CoT checkpoint of each with its own $S$, behave alike
(\cref{fig:adoption}). In \CodiG{}, \CocoG{} and their seeds
the target uses the number the donor's lens reads. Scored on the annotated first result
instead, their rates are lower (\cref{tab:carries-gpt2}), and \cref{sec:model-number}
explains why.

On the two sets of unseen problems the four public checkpoints adopt in
\pct{gpt2.am.sel.adopt.min} to \pct{gpt2.am.sel.adopt.max} of lens-selected pairs (AM)
and \pct{gpt2.dm.sel.adopt.min} to \pct{gpt2.dm.sel.adopt.max} (DM), against at most
\pct{gpt2.am.sel.ctrlidx.max} at control indices. DM is harder for them throughout:
with the donor's number written into the recipient's question itself, they give the
target in \pct{gpt2.dm.sel.edit.min} to \pct{gpt2.dm.sel.edit.max} of DM pairs
(\cref{app:carries}).

\paragraph{Llama.}
The five Llama checkpoints give the own-step target in
\pct{c018.ma.codi.sel.adopt.min} to \pct{c018.ma.codi.sel.adopt.max} of lens-selected
MultiArith pairs (\pct{c018.ma.codi.all.adopt.min} to \pct{c018.ma.codi.all.adopt.max}
over all recipients), and no control exceeds \pct{c018.ma.codi.sel.ctrl.max}. On the
development half of GSM8k-Aug and on SVAMP they adopt less often
(\cref{tab:carries-llama}).

On DM, unseen problems, the five adopt in \pct{c018.dm.codi.sel.adopt.min} to
\pct{c018.dm.codi.sel.adopt.max} of lens-selected pairs, against at most
\pct{c018.dm.codi.sel.ctrl3.max} for control indices, noise and chance. Same-number
donors whose own lens reads the shared first result at every index of $S$
(\emph{agreeing} donors, \cref{sec:model-number}) change
\pct{c018.dm.codi.sel.same.agree.min} to
\pct{c018.dm.codi.sel.same.agree.max} of answers, and adoption exceeds that rate in all
five checkpoints, by \N{c018.dm.codi.sel.gap.same.agree.min} to
\N{c018.dm.codi.sel.gap.same.agree.max} points. AM, the smaller set, has too few
agreeing donors for this comparison (\cref{app:carries}).

A check without the lens agrees in \CodiC{}: with the
question hidden, the thought positions that the answer has to read, found by blocking
its attention to sets of positions, are those whose inputs are the two lens-read vectors
(\cref{app:llama}).
\section{Does the answer need the lens-read vectors?}
\label{sec:necessity}

\begin{figure}[t]
\centering
\includegraphics[width=\linewidth]{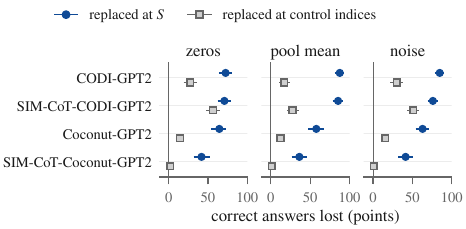}
\caption{Correct answers lost on SVAMP in the four public GPT-2 checkpoints, question
visible and every other vector kept, when vectors are replaced by zeros, the pool mean or norm-matched noise: at the
lens-read indices $S$ (circles) and at as many control indices (squares), with
\N{setup.boot.level}\% intervals. The Llama checkpoints are in
\cref{tab:necessity-llama}.}
\label{fig:necessity}
\end{figure}

A transplant shows that the vectors at $S$ can set the value the answer uses, not that
the answer needs them. To test need, we replace a recipient's own vectors at $S$ with
vectors that hold none of its content: zeros, the pool's mean vector at that index, or
random noise of the same norm. The same replacement at as many control indices is the
comparison.

\paragraph{GPT-2.}
On the two-step SVAMP problems that each public GPT-2 checkpoint answers correctly,
replacing the vectors at $S$ loses \N{c143to146.svamp.hold.e.min} to
\N{c143to146.svamp.hold.e.max} points more correct answers than replacing as many
control vectors, in all four checkpoints and with all three replacements
(\cref{fig:necessity}). Here every other vector keeps its own value; with the later
thoughts recomputed instead, most of these gaps remain (\cref{app:necessity}).

\paragraph{Llama, question hidden.}
In Llama we first \emph{hide} the question from the answer, blocking the answer's
attention to it, so that the answer can only report what the thoughts supply. We count
answers that give the recipient's first result. In the five Llama checkpoints, the
pool mean at $S$ lowers them by \N{c141.svamp.codi.mean.e.min} to
\N{c141.svamp.codi.mean.e.max} points more than at control indices
(\cref{tab:necessity-llama}). The mean is not an empty vector: it brings a number of its
own, so its cost shows that the answer takes the value it finds at $S$. Noise and zeros,
which bring no number, cost more at $S$ in \N{c141.svamp.codi.noise.e.above.n} and
\N{c141.svamp.codi.zeros.e.above.n} of the five checkpoints (\cref{app:necessity}).

\paragraph{Llama, question visible.}
With the question in view, the answer often does not need the thoughts. With every
thought hidden from the answer, and the answer begun with ``The answer is:'' so that it
cannot first write the steps out, the five checkpoints still solve
\pct{c017.gsm.codi.nolat.min} to \pct{c017.gsm.codi.nolat.max} of the two-step
development-half problems they otherwise solve. The value at $S$ is used when it is
there, but the answer can often be reached from the question alone (\cref{sec:limits}).
\section{The answer follows the lens's number, not the annotation}\label{sec:model-number}

\begin{figure}[!t]
\centering
\includegraphics[width=\linewidth]{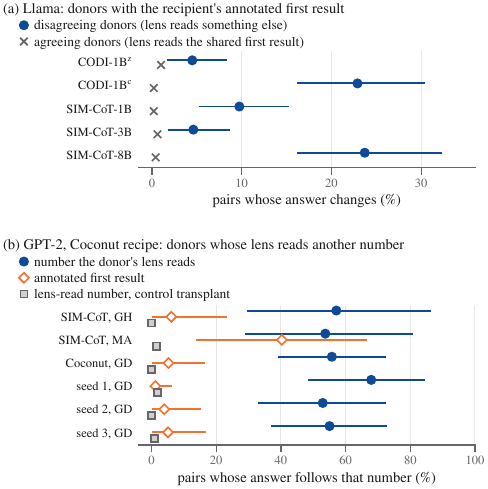}
\caption{Where the lens and the annotation part, the answer follows the number the lens
reads. (a) Llama, transplants at $S$ from same-number donors: pairs whose answer
changes, for disagreeing donors (lens reads something else at some index of $S$) and,
as the comparison, agreeing donors (lens reads the shared first result at every index).
(b) GPT-2 checkpoints of the Coconut recipe (SIM-CoT: \SimCocoG{}; Coconut: \CocoG{}),
transplants of $\xv{1}$ from donors whose lens reads another number than their
annotated first result: pairs whose answer applies the recipient's second step to the
lens-read number, to the annotated first result, and, as the control, to the lens-read
number after the donor's vector is transplanted at another index ($\xv{4}$ in
\SimCocoG{}, $\xv{3}$ in the others). Gray marks are controls, shown without intervals;
the other marks carry \N{setup.boot.level}\% intervals. GH, GD: held-out and development half of GSM8k-Aug; MA: MultiArith;
``seed'': a retrained checkpoint.}
\label{fig:model-number}
\end{figure}

The annotated chain says what a problem's first result should be, and a model need not
compute it. For some donors the lens reads another number than the annotated first
result. A transplant from such a donor passes on the lens-read number more often than
the annotated one (\cref{fig:model-number}).

\paragraph{Llama: same-number donors.}
In the Llama checkpoints the target is built on the annotated first result,
so we compare the two numbers through same-number donors, which share the recipient's
annotated first result. We sort them by their own runs, before any transplant.
\emph{Agreeing} donors are those whose lens reads that shared result at every index of
$S$; \emph{disagreeing} donors are those whose lens reads something else at some index.
The first test uses GSM8k-Aug training problems.

Most pairs of either kind keep the recipient's answer. An agreeing donor changes it in
\pct{c148.reads.moved.min} to \pct{c148.reads.moved.max} of pairs, and a disagreeing
donor \N{c148.delta.min} to \N{c148.delta.max} points more often
(\cref{fig:model-number}a). Where a disagreeing donor's lens reads another number at
$S$, the answer applies the recipient's second step to that number in
\pct{c148.number.l.min} to \pct{c148.number.l.max} of pairs, against at most
\pct{c148.number.chance.max} for another donor's lens-read number. These are
\N{c148.movedshare.l.min} to \pct{c148.movedshare.l.max} of the changed answers. The answers that
same-number donors move go through donors whose lens disagrees with their annotation.

Unseen problems give the same picture. On DM, agreeing donors change
\pct{c018.dm.codi.sel.same.agree.min} to \pct{c018.dm.codi.sel.same.agree.max} of
answers and disagreeing donors \N{c018.dm.codi.sel.same.split.min} to
\N{c018.dm.codi.sel.same.split.max} points more. A second test uses donors whose lens
reads, at some index of $S$, a number that their annotated chain never writes. With
such a donor the answer is the recipient's second step applied to that number in
\pct{c171.am.codi.lens.min} to \pct{c171.am.codi.lens.max} of AM pairs and
\pct{c171.dm.codi.lens.min} to \pct{c171.dm.codi.lens.max} of DM pairs. It is the second
step applied to the donor's annotated first result in \pct{c171.am.codi.annot.min} to
\pct{c171.am.codi.annot.max} and \pct{c171.dm.codi.annot.min} to
\pct{c171.dm.codi.annot.max}, and the target of another donor's number in at most
\pct{c171.dm.codi.chance.max} (\cref{app:model-number}).

\paragraph{GPT-2.}
In \CodiG{}, \CocoG{} and their seeds the target of \cref{sec:carries} is built on the
donor's lens-read number, so those transplants already hold the comparison. In \CodiG{}
on MultiArith, pairs whose donor's lens reads another number than its annotated first
result give the lens-read number's target in \pct{c002.ma.sel.disagree.lens} of
\N{c002.ma.sel.disagree.lens.n} pairs, and the annotated number's target in
\N{c002.ma.sel.disagree.annot.k} of the \N{c002.ma.sel.disagree.annot.n} pairs on which
that target can be scored. In \CocoG{} on the held-out half the two rates are
\pct{c015.gsm.sel.disagree.lens} and \pct{c015.gsm.sel.disagree.annot}. On DM the four
public checkpoints give the lens-read number's target in
\pct{gpt2.dm.sel.disagree.lens.min} to \pct{gpt2.dm.sel.disagree.lens.max} of such
pairs and the annotated number's in \pct{gpt2.dm.sel.disagree.annot.min} to
\pct{gpt2.dm.sel.disagree.annot.max} (\cref{tab:model-number-gpt2}).

Sorting all donors of the Coconut-recipe checkpoints by whether their own lens reads
their annotated first result gives the same picture, in each retrained seed as well
(\cref{fig:model-number}b, \cref{app:model-number}).
\section{CODI GPT-2 checkpoints do not need the lens's directions}\label{sec:directions}

\begin{figure}[!t]
\centering
\includegraphics[width=\linewidth]{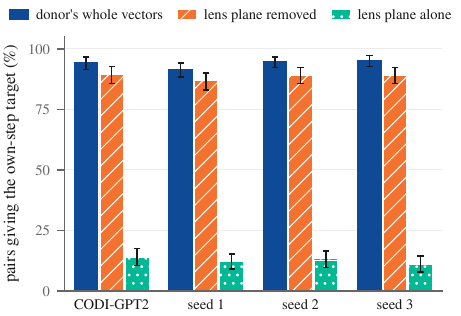}
\caption{Pairs whose answer is the own-step target when the recipient receives the
donor's whole vectors at $S$, the donor's vectors with the lens plane removed, or its
own vectors with only the lens-plane component exchanged for the donor's. \CodiG{} and
three retrained seeds on MultiArith, lens-selected recipients,
\N{c007.ma.all.pairs.min} to \N{c007.ma.all.pairs.max} pairs per checkpoint, with
\N{setup.boot.level}\% intervals. Chance is at most \pct{c006.ma.all.plane.chance.max}.}
\label{fig:directions}
\end{figure}

The lens reads a number by scoring a state against the unembedding row of each number
token. A natural account of \cref{sec:carries} is that the model writes the number along
these rows, the lens's directions. In the CODI GPT-2 checkpoints the model does not
need them:
removing them from a donor's vectors costs little, and exchanged alone they rarely carry
the number (\cref{fig:directions}).

\paragraph{The lens plane.}
Take a pair with first results $n_d$ (donor) and $n_r$ (recipient). Its \emph{lens
plane} is spanned by the differences between the unembedding rows of $n_d$ and $n_r$,
each with and without a leading space: the directions along which the lens tells the two
numbers apart. We use \CodiG{} and its seeds, $S=\{0,2,4\}$, and the lens-selected
MultiArith pairs of \cref{sec:carries}.

At each index $k$ of $S$ we test the plane in two ways. \emph{Removed}: the donor's
$\hv{k}$ without its component in the plane, so that the lens scores the two numbers
equally, then projected to $\xv{k}$ and transplanted. \emph{Alone}: the recipient's own
$\hv{k}$ with only that component replaced by the donor's.

\paragraph{The lens plane is not needed.}
In \CodiG{}, the donor's vectors with the lens plane removed give the own-step target in
\pctci{c007.ma.authors.removed.adopt} of pairs, against
\pct{c007.ma.authors.whole.adopt} for the whole vectors, and in no checkpoint does the
removal cost more than \N{c007.ma.all.drop.max} points (\cref{tab:directions}). Removing
an unrelated pair's lens plane, an edit of the same size, leaves
\pct{c007.ma.authors.unrelated.adopt}. On the two sets of unseen problems the removal costs
\N{c007.dm.authors.drop} to \N{c007.am.authors.drop} points in \CodiG{} and \SimCodiG{}
(\cref{tab:directions-unseen}).

\paragraph{The lens plane alone, at its own size.}
Exchanging only the lens-plane component, by the amount the two problems differ along
it, makes the lens read the donor's number at all three indices in
\pctci{c006.ma.authors.plane.reads} of \CodiG{} pairs, but gives the own-step target in
only \pctci{c006.ma.authors.plane.adopt}. Over the four checkpoints the target is given
in \pct{c006.ma.all.plane.adopt.min} to \pct{c006.ma.all.plane.adopt.max} of pairs
(\cref{tab:directions}), and on the two sets of unseen problems in
\pct{c006.am.simcot.plane.adopt} to \pct{c006.am.authors.plane.adopt} in \CodiG{} and
\SimCodiG{}.

\paragraph{Coconut, and larger edits.}
Both results are for the CODI recipe and for an edit of the size by which two problems
differ. In the Coconut GPT-2 checkpoints the exchanged component alone gives the target
at \pct{c170.dm.coco.plane.ratio} to \pct{c170.am.simcoco.plane.ratio} of the whole
vector's rate on unseen problems. Coconut feeds its state forward unchanged, and GPT-2
uses one matrix for its input embedding and its unembedding, so there the lens plane is
also the plane of the two number tokens' input embeddings, and the test cannot tell the
two apart. In \CodiG{}, shifts along the two numbers' rows that are several times larger
than the one that swaps their logits do move the answer to the target
(\cref{app:directions}).

\paragraph{What does carry the number.}
The lens still supplies a description that carries the number at its own size: not its
unembedding rows, but the mean vector of the problems in which it reads a given number.
In \CodiG{}, on the GSM8k-Aug held-out half, these \emph{class means} of the donor's
number at $S$ give the own-step target in \pct{c009.gsm.classmean.adopt} of pairs,
against \pct{c009.gsm.whole.adopt} for the donor's own vectors. In retrained seed~1,
moving the recipient's vectors along the difference of the two numbers' class means
gives the target in \pct{c013.seed1.gsm.ray.adopt} of runs, against
\pct{c013.seed1.gsm.random.adopt} for a matched random direction
(\cref{app:directions}, \cref{tab:directions-classmean}).

In three Llama checkpoints the fed-forward vectors behave the same way on unseen
problems: projecting the first result's unembedding row out of them changes few answers,
and the donor's component along the class-mean directions carries its number
(\cref{app:directions}).
\section{Thoughts with an empty top-1 reading carry the next operation}\label{sec:empty}

\begin{figure}[t]
  \centering
  \includegraphics[width=\linewidth]{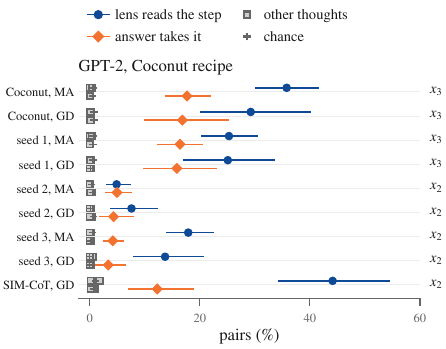}
  \caption{Pairs in which, after one thought is transplanted, the lens at the next
  index reads the donor's second step applied to the recipient's first result
  (circles), and pairs whose answer is that value when the next state is fed forward and
  the later thoughts are kept (diamonds), with \N{setup.boot.level}\% intervals. The transplanted thought, named at
  the right, precedes the index where the checkpoint's lens reads the second result.
  Gray marks, on the line of the rate they control: squares, the same rate after any
  other thought is transplanted (one per thought, and for the answer one per schedule
  run); plus signs, a third problem's step (chance). MA: MultiArith; GD: development
  half of GSM8k-Aug; Coconut: \CocoG{}; ``seed'': a retrained \CocoG{} checkpoint;
  SIM-CoT: \SimCocoG{}.}
  \label{fig:empty}
\end{figure}

In \CocoG{} the lens reads the first result at index~$1$ and the second at index~$4$.
At the four indices where it reads neither, its top token is the separator \hash{} or
end-of-text in at least \pct{c110.ma.unread.empty.min} of the \N{c110.ma.members}
two-step MultiArith problems the checkpoint answers correctly whose second step is one
operation on the first result, and at index~$3$ it is
\hash{} in all of them. A monitor that reads only the top token would take these
thoughts as empty.

\paragraph{The thought at index 3 carries the second step.}
We paired these problems so that donor and recipient differ in their second step, the
operation and the third number, and have first results within a factor of two, and
transplanted $\xv{3}$ alone. The lens at index~$4$ then reads the donor's second step applied to the recipient's own first
result in \pctci{c110.ma.lens} of pairs, against \pct{c110.ma.lens.chance} for a third
problem's step.

This thought, whose top token is a separator, holds the operation that the next
position applies; we call it the \emph{carrier} of the step. When the state at index~$4$
is fed forward and the last thought is kept, the answer is that value in
\pct{c110.ma.answer} of pairs (\cref{tab:empty} gives the recomputed case). Below its top
token the lens is not blind to the step: at index~$3$ the second step's operand is among its top five tokens in \pct{c110.ma.index3.operand.top5} of these
problems.

\paragraph{The carrier moves with retraining.}
The index of the second result depends on the training run: seed~1 reads it at
index~$4$, like the public checkpoint, and seeds~2 and~3 at index~$3$. In each run the
carrier is the thought just before that index, and the lens reads it as a format token
in at least \pct{c160.recipe.own.empty.min} of problems. Transplanting it makes the lens
at the next index read the donor's step in \pct{c160.late.lens.min} to
\pct{c160.late.lens.max} of pairs in the public checkpoint and seed~1 and in
\pct{c160.early.lens.min} to \pct{c160.early.lens.max} in seeds~2 and~3, against at most
\pct{c160.recipe.others.max.max} for any other thought we transplanted
(\cref{fig:empty}), partly by
construction, since the lens reads a second result only after the carrier.

\paragraph{How often the answer follows differs between runs.}
The answer takes the step in \pct{c160.late.answer.min} to \pct{c160.late.answer.max} of
pairs in the public checkpoint and seed~1, but in only \pct{c160.early.answer.min} to
\pct{c160.early.answer.max} in seeds~2 and~3. The lens locates the carrier in each run
but does not say how often the answer uses it (\cref{app:empty}, which also gives
\SimCocoG{}).
\section{Related work}\label{sec:related}

\paragraph{Readouts of thoughts.}
Intermediate results decode at particular thoughts of CODI and Coconut models
\citep{shen2025codi,dilgren2026are,cywinski2025interpret}, and SIM-CoT trains a decoder
that verbalizes each thought \citep{wei2025simcot}. On logic tasks, answers are readable
even from chains whose deletion changes nothing \citep{qiu2026does}.

\paragraph{Interventions on thoughts.}
On arithmetic, replacing every thought with another problem's costs accuracy
\citep{qiu2026does}, but targeted edits rarely move the answer. Patching a decoded value
steers a CODI Llama model to the implied answer in about a tenth of cases
\citep{cywinski2025interpret}, and in an 8B CODI model transplanted thought vectors
seldom transfer the donor's answer \citep{bauer2026codi}.

In a three-layer CODI model
trained on a synthetic modular task, the activations of a prompt with another
intermediate state flip the answer to the donor's in most cases at the first two
thoughts and in almost none at the last two \citep{liang2026do}.

\paragraph{Closest work.}
\Citet{ding2026scit} transplant cached values in a CODI GPT-2 checkpoint, score an
answer that combines the source's intermediate with the recipient's own step, and find
that their localized carrier does not recur in three new seeds. \Citet{brauer2026reading}
find that, with prompted filler tokens in DeepSeek V3, the positions where a lens
decodes a value carry a cache transplant's effect.

None of these asks whether the number
that transfers is the lens-read or the annotated one (\cref{sec:model-number}), and our
transplants carry the value in each retrained seed of CODI and of Coconut.

\paragraph{Directions.}
In standard transformers, swapping an intermediate along Jacobian-lens directions
redirects two-hop answers in more than half of trials in Claude models
\citep{gurnee2026verbalizable} and in nearly all in Gemma-3-4B-it, where a swap along the
entity's unembedding rows, the logit lens's directions, redirects far fewer
\citep{zahedi2026microlens}. \Citet{gurnee2026verbalizable} also project their lens's
top directions out, which drives two-hop accuracy to near zero, with a random-direction
control.

Our removal is of the logit lens's directions for the one value in question, in
continuous thoughts, with a control of the same size and in retrained seeds, and in CODI GPT-2
checkpoints it costs little (\cref{sec:directions}); \citet{zahedi2026microlens} report
no removal. Our
exchange at the size of a pair's difference is the logit-lens side of their contrast.

What carries a value can instead be a class-mean subspace \citep{merin2026copied} or one
defined by the loss gradient, whose ablation costs about as much as removing the
thoughts in Coconut GPT-2 but not in Coconut on Llama 3.2 1B \citep{aswal2026observable}.

\section{Discussion and limits}\label{sec:limits}

These results suggest how to use a logit lens on continuous thoughts. The lens locates:
on development problems it fixes the indices $S$ at which it reads an intermediate
result. A transplant confirms: a donor's vectors at $S$ should give the own-step target
far more often than the controls of \cref{sec:setup} do (control indices, agreeing
same-number donors, chance), over all recipients as well as lens-selected ones
(\cref{sec:carries,sec:model-number}). A readout that passes says which thought carries
a value and which value the answer uses. It does not show that the value is held along
the lens's directions: in CODI GPT-2 checkpoints an edit there can change what the lens
reads and leave the answer (\cref{sec:directions}). Nor does a separator as the top
token show that a thought is empty (\cref{sec:empty}).

The confirmation can fail, which is why it is needed. In \CocoOne{} the lens often reads
the first result, at each of its six thought indices, yet a transplant gives the target
far less often
than in any other checkpoint, and on unseen problems no more often than same-number
donors change the answer (\cref{app:carries}). There a readable thought is not shown to
be a used one.

\paragraph{Scope.}
All tests in the main text use correctly answered two-step problems with a single-token
first result, models up to 8B and the plain logit lens; three-step chains appear only in
\cref{app:carries}. The lens fixes $S$, selects the recipients of our main rates and
sorts donors, and in most GPT-2 tests it supplies the donor's number
(\cref{tab:checkpoints}), so we also give rates over all recipients and on the annotated
target; we did not sort donors by a criterion that ignores the lens. That the lens's
directions are not needed is shown for one pair's plane in CODI GPT-2 checkpoints and
for a small projection out of the fed-forward vectors in three Llama checkpoints, not
for larger edits or for the Coconut recipe (\cref{sec:directions}). At Llama scale we
show which value the answer takes from the thoughts, not that it needs them
(\cref{sec:necessity}). Rates differ between data sets: the Llama transplant is adopted
far more often on MultiArith than elsewhere, a gap that no measured property of the
problems or pairs explains, so we report every rate per data set (\cref{app:carries}).
Our intervals carry no correction for the number of tests, and only on AM and DM do they
resample groups of problems that share a template (\cref{app:checkpoints}).

\section*{Acknowledgments}
This work was supported by the \href{https://www.nserc-crsng.gc.ca}{Natural Sciences and Engineering Research Council of Canada} (NSERC), by \href{https://www.coefficientgiving.org}{Coefficient Giving}, and by a \href{https://cifar.ca/ai/canada-cifar-ai-chairs/}{Canada CIFAR AI Chair}.
This research was enabled in part by support provided by \href{https://www.calculquebec.ca}{Calcul Qu\'ebec} and the \href{https://alliancecan.ca}{Digital Research Alliance of Canada}.

\section*{AI Use Statement}\label{sec:end-of-main}
An AI coding agent (Claude) was used to help with
the literature review, implementing experiments, and writing first drafts of
the paper. The authors read every cited source and heavily
revised the text. The authors verified all claims, results and citations and
take full responsibility for the paper.

\section*{Impact Statement}
This paper studies how to interpret models that reason in continuous hidden states.
Such models are harder to oversee than models that reason in text: a chain of thought
written in text can be read, while a continuous thought has to be decoded with a tool
such as the logit lens. If latent reasoning is adopted in larger and more capable
models, their hidden thoughts could carry harmful reasoning, such as a plan toward a
goal their developers did not intend, and oversight would then depend on what such tools
can show. In small models and on two-step arithmetic, we find that a common tool for
reading these thoughts tells which number the model is working with, but not how the
model stores it, and that its top token can miss a step. We hope this work encourages
testing readouts against interventions before relying on them for safety, and building
monitors that do not rest on a single readout. We see no direct negative use of this
work.

\newpage
\appendix
\crefalias{section}{appendix}
\crefalias{subsection}{appendix}
\crefalias{subsubsection}{appendix}
\onecolumn
\section{Checkpoints}\label{app:checkpoints}

\Cref{tab:checkpoints} lists the checkpoints with the short names used in the text, the
public repository of each, its lens-read indices $S$, and the number a donor contributes
to the own-step target (\cref{sec:setup}). All were trained by their authors on
GSM8k-Aug: the CODI and Coconut checkpoints' model cards name this set, and for the
SIM-CoT checkpoints it is stated in their paper. GSM8k-Aug holds GSM8K-style problems generated by GPT-4 from GSM8K's training
problems, with solutions written as chains of equations. Where the donor's number is lens-read,
only pool members whose lens reads a number at $S$ serve as donors, so the donors of the
all-recipient rates are still chosen by the lens. MultiArith \citep{roy2015solving}
problems are taken with each problem's equation from MAWPS
\citep{koncelkedziorski2016mawps}. \Cref{app:unseen} describes the ASDiv--MAWPS and
DMath--MathQA sets.

The table also lists \CocoOne{}, the tenth public checkpoint, in which the transplant
does not confirm the lens; the main text leaves it to this appendix
(\cref{sec:setup,app:carries}). Where it is set beside the five Llama checkpoints of the
main text, we call those \emph{CODI-style}: all five are trained with CODI, alone or
under SIM-CoT.

\paragraph{The retrained checkpoints.}
The three CODI seeds use the authors' code and their GPT-2 arguments for GSM8k-Aug, with
a new seed set before training, so that initialization changes too, and half the
micro-batch size at twice the accumulation, which leaves the examples per optimizer step
unchanged. The three Coconut seeds use the configuration of the public \CocoG{}
checkpoint with three changes. The first, chain-of-thought stage is shortened from
twenty-five epochs to six. The checkpoint is the one with the best validation accuracy
among those of the last stage, not the one of a fixed epoch. And seeds~2 and~3 were
trained on another GPU type than seed~1, in four jobs that each resume from the last
checkpoint; a resumed job sets the seed again, so the data order and dropout of the
epochs after each restart repeat those of the stage's first epochs. Seeds~2 and~3 thus
share a set-up that seed~1 does not. The retrained checkpoints solve
\pct{setup.acc.codi.seeds.min} to \pct{setup.acc.codi.seeds.max} (CODI) and
\pct{setup.acc.coconut.seeds.min} to \pct{setup.acc.coconut.seeds.max} (Coconut) of the
\N{setup.acc.n} GSM8K test problems, against \pct{setup.acc.codi.authors} and
\pct{setup.acc.coconut.authors} for the public checkpoints in the same evaluation.

\begin{table*}[t]
\caption{The checkpoints. \emph{Name}: the short name used in the text; a superscript,
the first letter of the repository, tells apart two public CODI checkpoints of
Llama 3.2 1B. \emph{Repository}: the public repository; the seeds are our own runs of two
recipes (see the text). \emph{Thoughts}: the number of continuous thoughts.
\emph{Lens-read $S$}: the thought indices at which the logit lens reads a problem's first
intermediate result. \emph{Donor's number}: the number the own-step target of the
transplant at $S$ is built on, the one the donor's lens reads at $S$ or the donor's
annotated first result. A recipient is lens-selected when its lens reads its first result
at every index of $S$; in \SimCodiG{}, whose $S$ has five indices, at three or more of
them, in recipient and donor. Data sets:
MA, MultiArith; GH and GD, the held-out and the development half of GSM8k-Aug's test and
validation problems; SV, SVAMP; TR, GSM8k-Aug training problems; AM, the ASDiv--MAWPS
set; DM, the DMath--MathQA set (\cref{app:unseen}). On AM and DM the donor's number is
lens-read in all four public GPT-2 checkpoints. All problems are two-step.}
\label{tab:checkpoints}
\centering\small
\sbox0{%
\begin{tabular}{@{}lllccll@{}}
\toprule
Name & Repository & Recipe & Thoughts & Lens-read $S$ & Donor's number & Data sets \\
\midrule
\multicolumn{7}{@{}l}{\emph{GPT-2 (124M)}} \\
\CodiG{} & \ckpt{zen-E/CODI-gpt2} & CODI & 6 & $\{0,2,4\}$ & lens-read & MA, GH, SV, AM, DM \\
\quad seeds 1--3 & retrained by us (see the text) & CODI & 6 & $\{0,2,4\}$ & lens-read & MA; GH (seed 1) \\
\SimCodiG{} & \ckpt{internlm/SIM_COT-GPT2-CODI} & SIM-CoT on CODI & 6 & $\{0,2,3,4,5\}$ & annotated & MA, SV, AM, DM \\
\CocoG{} & \ckpt{connordilgren/gpt2-gsm8k-coconut} & Coconut & 6 & $\{1\}$ & lens-read & GH, GD, MA, SV, AM, DM \\
\quad seeds 1--3 & retrained by us (see the text) & Coconut & 6 & $\{1\}$ & lens-read & GH, GD, MA \\
\SimCocoG{} & \ckpt{internlm/SIM_COT-GPT2-Coconut} & SIM-CoT on Coconut & 10 & $\{1\}$ & annotated & MA, GH, SV, AM, DM \\
\midrule
\multicolumn{7}{@{}l}{\emph{Llama 3.2 1B}} \\
\CodiZ{} & \ckpt{zen-E/CODI-llama3.2-1b-Instruct} & CODI & 6 & $\{0,1,4\}$ & annotated & MA, GD, SV, GH, TR, AM, DM \\
\CodiC{} & \ckpt{connordilgren/llama32-1b-gsm8k-codi} & CODI & 6 & $\{1,4\}$ & annotated & MA, GD, SV, GH, TR, AM, DM \\
\SimOne{} & \ckpt{internlm/SIM_COT-LLaMA3-CODI-1B} & SIM-CoT on CODI & 6 & $\{0,2\}$ & annotated & MA, GD, SV, GH, TR, AM, DM \\
\CocoOne{} & \ckpt{connordilgren/llama32-1b-gsm8k-coconut} & Coconut & 6 & $\{0,1,2\}$ & annotated & MA, GD, SV, AM, DM \\
\midrule
\multicolumn{7}{@{}l}{\emph{Llama 3.2 3B and Llama 3.1 8B}} \\
\SimThree{} & \ckpt{internlm/SIM_COT-LLaMA3-CODI-3B} & SIM-CoT on CODI & 6 & $\{1,3,5\}$ & annotated & MA, GD, SV, GH, TR, AM, DM \\
\SimEight{} & \ckpt{internlm/SIM_COT-LLaMA3-CODI-8B} & SIM-CoT on CODI & 6 & $\{3,4,5\}$ & annotated & MA, GD, SV, TR, AM, DM \\
\bottomrule
\end{tabular}}%
\ifdim\wd0>\linewidth\resizebox{\linewidth}{!}{\usebox0}\else\usebox0\fi
\end{table*}

\paragraph{Intervals.}
Intervals are percentile intervals from \N{setup.boot.resamples} bootstrap resamples of
problems. A problem drawn $m$ times in a bootstrap resample counts $m$-fold in every role it plays,
so a pair is weighted by the product of its recipient's and its donor's counts.
Differences between arms are taken within a resample. On the ASDiv--MAWPS and
DMath--MathQA sets, whose problems come in groups that share a template
(\cref{app:unseen}), the resamples draw whole groups, so that problems written to one
pattern do not count as independent; the largest group holds
\N{unseen.dm.two.groups.largest} of the \N{unseen.dm.two} two-step DMath--MathQA
problems. Every interval takes the drawn pairing of donors as given. Ranges over
checkpoints are minima and maxima, with no correction for the number of tests. A
correction could change the small contrasts: the lens plane alone, and the smallest
differences between agreeing and disagreeing donors. MultiArith's problems follow a few
templates, so intervals that resample them as independent are too narrow for problems
outside those templates. Some tests use GSM8k-Aug training problems (TR in
\cref{tab:checkpoints}), each flagged where it appears; the checkpoints were trained on
them, so their rates need not hold on unseen problems.

\section{Llama: lens-read indices, entry positions and hidden positions}\label{app:llama}

\paragraph{Lens-read indices.}
In the Llama checkpoints the index at which the lens reads the first result varies
from problem to problem, and we take as $S$ the up to \N{setup.llama.s.max} indices whose lens reads the first result
most often, among those that read it in at least \N{setup.llama.s.threshold}\% of the
correctly answered problems of the development half. Control indices are taken from the
others. In \CocoOne{} all \N{setup.llama.coconut1b.qualifying} indices qualify, so it
has no control index.

\paragraph{Entry positions.}
Thought index $a\geq 1$, seen as a position that later positions attend to, has the
fed-forward vector $\xv{a-1}$ as its input. Position $0$ is that of the token that
opens the thoughts, which has no thought as its input. An \emph{entry position} is one
of these positions that the answer needs to read. We find a checkpoint's entry positions without
the lens: with the question hidden, we hide sets of thought positions from the answer
and take the smallest set whose hiding lowers first-result answers, and lowers them
more than hiding other sets of the same size. In \CodiC{} the entry positions are $2$
and $5$, the positions whose inputs are the two lens-read vectors $\xv{1}$ and $\xv{4}$.
A swap at an entry position replaces the keys and values that the answer's positions
read there with the donor's, and recomputes nothing.

The rule is applied to the development half. Every set of $1$ to
\N{setup.llama.entry.maxsize} of these positions, position $0$ included, is hidden in
turn (\N{setup.llama.entry.sets} sets), and a set lowers first-result answers if the whole
\N{setup.llama.entry.level}\% interval of the change lies more than
\N{setup.llama.entry.margin} points below zero, both for the last number of the answer
and for the first result anywhere in it. The entry set is the smallest set that does so;
among several of that size, the one with the lowest rate. It must also lower answers more
than the other sets of its size: the interval of its rate minus their mean must lie more
than \N{setup.llama.entry.specific} points below zero. For this rule alone the intervals
resample recipients. \Cref{tab:entry} lists the entry set of each checkpoint and the
positions at which \cref{app:carries,app:model-number} swap keys and values.

\begin{table}[ht]
\caption{Entry positions of the Llama checkpoints. \emph{Entry positions}: the set the
rule finds on the development half; \SimEight{} has none. \emph{Swapped}: the entry
positions at which a donor's keys and values are swapped in \cref{app:carries,app:model-number}, on the held-out
half (GH) and on MultiArith (MA).}
\label{tab:entry}
\centering
\sbox0{\scriptsize%
\begin{tabular}{@{}llll@{}}
\toprule
Checkpoint & Entry positions & Swapped, GH (\cref{app:model-number}) & Swapped, MA (\cref{app:carries,app:model-number}) \\
\midrule
\CodiZ{} & 1, 2, 5, 6 & 2, 5, 6 & -- \\
\CodiC{} & 2, 5 & 2, 5 & 2 \\
\SimOne{} & 1, 3 & 1, 3 & 1, 3 \\
\SimThree{} & 1, 4, 5, 6 & 4, 6 & 4 \\
\SimEight{} & none found & -- & -- \\
\CocoOne{} & 0, 1, 2 & -- & -- \\
\bottomrule
\end{tabular}}%
\ifdim\wd0>\linewidth\resizebox{\linewidth}{!}{\usebox0}\else\usebox0\fi
\end{table}

\paragraph{Hidden positions and the answer prefix.}
To hide a position, we block the attention of the answer's positions to it. In the runs
that hide thoughts or entry positions while the question is visible, the answer is
generated after the fixed prefix ``The answer is:'' (\hash{} in Coconut), so that the
model cannot first write out a chain of steps as text.

\section{Reproduction and padding}\label{app:repro}

On the \N{c004.questions} GSM8K test problems, our inference code for \CodiG{} gives the
same final answer as the authors' code in \pctci{c001.gpt2.unpadded.same} of problems
without padding and \pctci{c001.gpt2.padded.same} with batches padded on the left. This
is the size of numerical noise: our own code run twice, at two precisions, agrees with
itself in \pct{c001.gpt2.precision.unpadded.same} (unpadded) and
\pct{c001.gpt2.precision.padded.same} (padded) of problems. Padding
itself changes much more. The authors' code gives the same answer padded and unpadded in
only \pctci{c004.ref.gpt2.same} of problems for \CodiG{}, and our code in
\pctci{c004.ours.gpt2.same}; for \CodiZ{}, in the authors' code, the figure is
\pctci{c004.ref.llama1b.same}. Every GPT-2 run in this paper is therefore unpadded.

\section{Two sets of unseen problems}\label{app:unseen}

The ASDiv--MAWPS set (AM) and the DMath--MathQA set (DM) hold arithmetic word problems
that are not in the data on which any checkpoint was trained as a continuous-thought
model. DM played no part in the design of any test, and AM none in the design of the
tests first run on it. Three things reported on DM were first tried on AM's pairs: the
comparison of the top class-mean directions with principal directions, the line
between two class means (\cref{app:directions}), and the sorting of the GPT-2
checkpoints' same-number donors. \Cref{tab:unseen-sets} gives their sizes for each checkpoint.

\paragraph{Sources.}
AM draws on ASDiv \citep{miao2020asdiv} and on MAWPS \citep{koncelkedziorski2016mawps},
the latter in the copy distributed with SVAMP \citep{patel2021nlp}. ASDiv's license
allows non-commercial use only, and the set inherits that limit. DM draws on DMath
\citep{kim2023dmath}, grade-school problems written in Korean whose English text is a
machine translation revised by people, and on MathQA \citep{amini2019mathqa}, which
annotates the exam-style problems of AQuA-RAT \citep{ling2017program} with programs.

\paragraph{Chains.}
A problem enters a set when its annotation reduces to one arithmetic expression over
numbers written in the question, with two or three operations, whose value is the
stated answer. Each operation is a step, the innermost first and the left before the
right; an expression of additions and subtractions alone takes its numbers in the
order in which the question writes them, where that order is unambiguous. Every number in the chain is a non-negative
integer. From MathQA we take only problems in plain ASCII text whose correct option
writes exactly one number and whose question does not refer to the options. Exact duplicates are dropped. AM holds \N{unseen.am.problems}
problems, \N{unseen.am.two} of them two-step (\N{unseen.am.two.asdiv} from ASDiv,
\N{unseen.am.two.mawps} from MAWPS); DM holds \N{unseen.dm.problems},
\N{unseen.dm.two} of them two-step (\N{unseen.dm.two.dmath} from DMath,
\N{unseen.dm.two.mathqa} from MathQA). Every test on the two sets uses their two-step problems.

\paragraph{Overlap with the training data.}
Each candidate was compared with every problem of the GSM8k-Aug training file, of
GSM8K's training and test sets, of GSM8k-Aug's test and validation sets, of MultiArith
and of SVAMP; DM's candidates also with AM, with all of ASDiv and with the MAWPS copy.
A candidate was removed when, with numbers masked, another problem has the same text,
the two share half of their words and word pairs (Jaccard index), or they share a run
of twelve or more words, and also when another problem has the same numbers and a
Jaccard index of three tenths. This removed \N{unseen.am.overlap.removed} of the
\N{unseen.am.candidates} AM candidates, most of them MAWPS problems that are
MultiArith's own, and \N{unseen.dm.overlap.removed} of the \N{unseen.dm.candidates} DM
candidates; a size limit then set aside further MathQA candidates. The remaining
candidates nearest to a problem of those sets, \N{unseen.am.hand.inspected} in AM and
\N{unseen.dm.hand.inspected} in DM, were read beside their closest matches, and
\N{unseen.am.hand.removed} and \N{unseen.dm.hand.removed} of them were removed as
rewordings of one such problem.

This check covers the data on which the checkpoints were trained as continuous-thought
models. It does not cover the pretraining of GPT-2 and Llama. For DM we scored each
question in GPT-2 and in the Llama Instruct weights of the three sizes in two ways: its
likelihood against that of ten versions with numbers and names changed, and its greedy
completion from its first half. Both were compared with the same scores for problems
newly written in each source's style. No question was completed verbatim. Beyond the
newly written problems, likelihood favored the originals by at most a fraction of a
nat per problem, and only in Llama 3.2 1B did completions of DMath questions match the
original slightly more often. The same test picks out famous texts, but it does not
separate GSM8K's test problems in the Llama models from GPT-2, which cannot have seen
them. It therefore bounds verbatim memorization and nothing more (for other detection
methods see \citealp{shi2023detecting,xu2024benchmarking}). ASDiv and MAWPS, public
since 2020 and 2016, were not tested this way.

\paragraph{Problems left out of the tests on DM.}
Two kinds of two-step DM problems are not used: MathQA problems whose question states
an equation (\N{unseen.dm.two.excluded.equation}), many of which have no story, and
problems whose question contains ``accidentally'', ``mistakenly'', ``wrongly'',
``incorrectly'' or ``by mistake'' (\N{unseen.dm.two.excluded.mistake}), a type in which
a sample showed slips of translation that make the annotated chain wrong. The tests use
the other \N{unseen.dm.two.used}.

\paragraph{Template groups.}
Many problems of a source follow one pattern. Problems that, with numbers masked, have
the same text or share half of their words and word pairs are joined into a
\emph{template group}. AM's two-step problems fall into \N{unseen.am.two.groups} groups
of at most \N{unseen.am.two.groups.largest} problems, and DM's into
\N{unseen.dm.two.groups}, the largest of which, DMath's problems about the quotient
and remainder of a division, holds \N{unseen.dm.two.groups.largest}. No donor comes
from its recipient's group, and the bootstrap draws whole groups
(\cref{app:checkpoints}). \Cref{tab:carries-subsets} repeats the transplant's rates on
DM without the largest group, and on DMath's problems alone.

\paragraph{How the tests run on the two sets.}
Twenty-four two-step problems of each set served only to try out the code. A
checkpoint's pool is, as elsewhere, the remaining two-step problems of the form of
\cref{sec:setup} that it answers correctly; that form depends on the tokenizer, so the
GPT-2 and the Llama checkpoints start from slightly different problems
(\cref{tab:unseen-sets}). A lens-selected recipient is paired with up to eight donors of a
different number in the GPT-2 checkpoints and with up to twelve in the Llama
checkpoints, and with the same-number donors of its pool. In
all four GPT-2 checkpoints the donors are pool problems whose lens reads a number at
$S$, and the own-step target is built on that number; in the Llama checkpoints it is
built on the annotated first result, as on the other data sets. Same-number donors are
sorted by their own runs into agreeing and disagreeing donors
(\cref{sec:model-number}). In Llama they share the recipient's annotated first result,
and a donor agrees when its lens reads that result at every index of $S$. In GPT-2
their lens-read number is the recipient's first result, and a donor agrees when that
number is also its own annotated first result.

\paragraph{The annotated chains.}
An annotated chain need not be the way a model, or a person, solves the problem. In a
sample of forty two-step chains from each source of DM, checked one by one against the
question, about a fifth of MathQA's reach the answer through a numerical coincidence or
a formula's intermediate value that is no quantity of the story, and a few chains of either source
take a valid first step that a solver would not take first. On AM fewer of the
correctly answered problems are lens-selected than on the other data sets
(\cref{tab:unseen-sets}): in many of the others the lens reads the first result of
another valid chain than the annotated one, for instance $b+c$ in a problem annotated
as $a-b-c$. Lens selection and the requirement of a correct answer
remove part of such problems; the rest stay in the tests.

\begin{table}[ht]
\caption{The two sets of unseen problems. \emph{Problems}: the two-step problems of the
form of \cref{sec:setup} that the tests can use. \emph{Correct}: those the checkpoint
answers correctly, its pool, as a count and in percent. \emph{Lens-sel.}: the
lens-selected recipients of the transplant at $S$.}
\label{tab:unseen-sets}
\centering
\sbox0{\scriptsize%
\begin{tabular}{@{}lrrrrrrrr@{}}
\toprule
 & \multicolumn{4}{c}{ASDiv--MAWPS} & \multicolumn{4}{c}{DMath--MathQA} \\
\cmidrule(lr){2-5}\cmidrule(l){6-9}
 & Problems & Correct & Correct (\%) & Lens-sel. & Problems & Correct & Correct (\%) & Lens-sel. \\
\midrule
\multicolumn{9}{@{}l}{\emph{GPT-2}} \\
\CodiG{} & 194 & 128 & 66.0 & 46 & 1,119 & 295 & 26.4 & 114 \\
\SimCodiG{} & 194 & 120 & 61.9 & 41 & 1,119 & 260 & 23.2 & 101 \\
\CocoG{} & 194 & 103 & 53.1 & 50 & 1,119 & 243 & 21.7 & 178 \\
\SimCocoG{} & 194 & 128 & 66.0 & 48 & 1,119 & 301 & 26.9 & 223 \\
\midrule
\multicolumn{9}{@{}l}{\emph{Llama}} \\
\CodiZ{} & 199 & 170 & 85.4 & 38 & 1,153 & 458 & 39.7 & 185 \\
\CodiC{} & 199 & 170 & 85.4 & 56 & 1,153 & 466 & 40.4 & 263 \\
\SimOne{} & 199 & 161 & 80.9 & 40 & 1,153 & 443 & 38.4 & 182 \\
\SimThree{} & 199 & 182 & 91.5 & 23 & 1,153 & 619 & 53.7 & 198 \\
\SimEight{} & 199 & 184 & 92.5 & 55 & 1,153 & 721 & 62.5 & 376 \\
\CocoOne{} & 199 & 124 & 62.3 & 75 & 1,153 & 289 & 25.1 & 175 \\
\bottomrule
\end{tabular}}%
\ifdim\wd0>\linewidth\resizebox{\linewidth}{!}{\usebox0}\else\usebox0\fi
\end{table}

\section{The transplant at $S$: further results}\label{app:carries}

\Cref{tab:carries-gpt2,tab:carries-llama} give every arm of the transplant at $S$
(\cref{sec:carries}). A row is a checkpoint and data set; \emph{Pairs} counts the
lens-selected pairs. The first columns are the share of answers that are the own-step
target with the donor's vectors at $S$: for lens-selected recipients, for the other
correctly answered recipients, and for all. In GPT-2, \emph{Annot.} scores the
lens-selected pairs on the target built on the donor's annotated first result; it
differs from \emph{Lens-sel.} only where the donor's number is lens-read
(\cref{tab:checkpoints}). \emph{Kept} is the share of the same runs
that keep the recipient's own answer. The controls are the same swap at the control
indices, norm-matched noise at $S$, the targets of the recipient's other donors
(\emph{chance}), and donors with the same first result, scored as the share of answers
that move. On the two sets of unseen problems (AM and DM; \cref{app:unseen}),
\emph{Agr.\ moved} is that share for the agreeing same-number donors alone
(\cref{sec:model-number}) and \emph{Agr.\ pairs} their number; in Llama,
\emph{Adopted $-$ agr.}\ is the lens-selected rate minus it, given where a checkpoint has
forty or more such pairs. In GPT-2, \emph{No swap} is the own-step target without any swap, and
\emph{Edited q.} the target when the question itself is edited to carry the donor's
number, a reference rate rather than a control. In \CocoOne{} every index is lens-read, so it has no control index.

In \cref{fig:adoption} the controls are over lens-selected recipients, except in
\SimCodiG{} on MultiArith, where they are over all recipients. On MultiArith and the
held-out half, \SimCocoG{} was run on lens-selected recipients only. On AM the stars of
the GPT-2 panel rest on \N{c002.am.sel.same.agree.moved.n} to
\N{c015.am.sel.same.agree.moved.n} agreeing same-number pairs per checkpoint.

\begin{table}[ht]
\caption{The transplant at $S$ in the GPT-2 checkpoints, in percent, with the
\N{setup.boot.level}\% interval beneath. Data sets as in \cref{tab:checkpoints}. For
\SimCodiG{} on MultiArith the controls are over all pairs.}
\label{tab:carries-gpt2}
\centering
\sbox0{\scriptsize%
\begin{tabular}{@{}lrrrrrrrrrrrr@{}}
\toprule
 & Pairs & Lens-sel. & Annot. & Unsel. & All & Control idx & Chance & Same no.\ moved & Agr.\ moved & Agr.\ pairs & No swap & Edited q. \\
\midrule
\multicolumn{13}{@{}l}{\emph{CODI recipe}} \\
\CodiG{}, MA & 1,316 & 94.3 & 89.4 & 44.7 & 80.1 & 0.2 & 0.1 & 0.5 & -- & -- & 0.0 & 95.4 \\
 &  & {\tiny[91.3, 96.6]} & {\tiny[84.8, 93.3]} & {\tiny[35.4, 53.9]} & {\tiny[75.7, 83.8]} & {\tiny[0.0, 0.6]} & {\tiny[0.0, 0.3]} & {\tiny[0.0, 1.8]} &  &  & {\tiny[0.0, 0.0]} & {\tiny[92.7, 97.5]} \\[1pt]
\quad seed 1, MA & 1,476 & 91.7 & 88.6 & 42.9 & 81.1 & 0.3 & 0.2 & 1.2 & -- & -- & 0.0 & 93.6 \\
 &  & {\tiny[88.6, 94.4]} & {\tiny[84.5, 91.8]} & {\tiny[32.1, 53.8]} & {\tiny[77.0, 85.0]} & {\tiny[0.0, 0.9]} & {\tiny[0.0, 0.5]} & {\tiny[0.2, 2.9]} &  &  & {\tiny[0.0, 0.0]} & {\tiny[90.9, 96.0]} \\[1pt]
\quad seed 2, MA & 1,468 & 94.8 & 91.3 & 39.7 & 83.7 & 0.1 & 0.1 & 0.5 & -- & -- & 0.0 & 94.6 \\
 &  & {\tiny[92.4, 96.7]} & {\tiny[87.6, 94.4]} & {\tiny[29.0, 51.1]} & {\tiny[79.7, 87.3]} & {\tiny[0.0, 0.6]} & {\tiny[0.0, 0.3]} & {\tiny[0.0, 1.4]} &  &  & {\tiny[0.0, 0.0]} & {\tiny[92.1, 96.7]} \\[1pt]
\quad seed 3, MA & 1,396 & 95.2 & 93.1 & 58.8 & 85.8 & 0.4 & 0.2 & 0.8 & -- & -- & 0.0 & 95.6 \\
 &  & {\tiny[93.0, 97.2]} & {\tiny[90.1, 95.8]} & {\tiny[49.7, 68.0]} & {\tiny[82.2, 89.1]} & {\tiny[0.0, 1.2]} & {\tiny[0.0, 0.5]} & {\tiny[0.1, 2.0]} &  &  & {\tiny[0.0, 0.0]} & {\tiny[93.0, 97.6]} \\[1pt]
\CodiG{}, GH & 295 & 79.0 & 74.2 & 48.1 & 65.1 & 0.3 & 0.0 & 5.1 & -- & -- & 0.0 & 84.9 \\
 &  & {\tiny[69.0, 88.3]} & {\tiny[63.4, 83.7]} & {\tiny[34.4, 62.5]} & {\tiny[56.2, 74.0]} & {\tiny[0.0, 2.0]} & {\tiny[0.0, 0.0]} & {\tiny[0.0, 20.3]} &  &  & {\tiny[0.0, 0.0]} & {\tiny[74.5, 93.9]} \\[1pt]
\CodiG{}, AM & 368 & 89.7 & 89.1 & 25.6 & 48.6 & 0.0 & 0.0 & 10.0 & 0.0 & 8 & 0.0 & 94.0 \\
 &  & {\tiny[82.3, 96.0]} & {\tiny[81.5, 95.5]} & {\tiny[17.7, 34.0]} & {\tiny[39.8, 57.1]} & {\tiny[0.0, 0.0]} & {\tiny[0.0, 0.2]} & {\tiny[0.0, 100.0]} & {\tiny[0.0, 0.0]} &  & {\tiny[0.0, 0.0]} & {\tiny[87.6, 99.1]} \\[1pt]
\CodiG{}, DM & 898 & 69.3 & 63.3 & 41.4 & 52.1 & 0.3 & 0.6 & 6.9 & 3.3 & 120 & 0.0 & 67.3 \\
 &  & {\tiny[61.4, 77.6]} & {\tiny[54.9, 71.6]} & {\tiny[31.5, 50.9]} & {\tiny[44.2, 59.4]} & {\tiny[0.0, 1.1]} & {\tiny[0.2, 1.2]} & {\tiny[0.0, 17.6]} & {\tiny[0.0, 12.2]} &  & {\tiny[0.0, 0.0]} & {\tiny[57.0, 78.2]} \\[1pt]
\SimCodiG{}, MA & 1,832 & 92.4 & -- & 69.5 & 86.0 & 0.2 & 0.5 & 6.8 & -- & -- & 0.0 & 92.5 \\
 &  & {\tiny[89.3, 95.1]} &  & {\tiny[59.4, 79.3]} & {\tiny[82.2, 89.7]} & {\tiny[0.0, 0.6]} & {\tiny[0.2, 1.0]} & {\tiny[3.7, 10.7]} &  &  & {\tiny[0.0, 0.0]} & {\tiny[89.5, 95.0]} \\[1pt]
\SimCodiG{}, AM & 328 & 69.5 & 38.7 & 23.1 & 39.0 & 0.0 & 0.4 & 14.3 & 20.0 & 10 & 0.0 & 84.2 \\
 &  & {\tiny[57.0, 81.0]} & {\tiny[25.4, 51.1]} & {\tiny[16.0, 31.2]} & {\tiny[31.3, 47.2]} & {\tiny[0.0, 0.0]} & {\tiny[0.0, 1.0]} & {\tiny[0.0, 38.5]} & {\tiny[0.0, 50.0]} &  & {\tiny[0.0, 0.0]} & {\tiny[72.7, 93.3]} \\[1pt]
\SimCodiG{}, DM & 767 & 51.0 & 43.4 & 37.1 & 42.5 & 0.0 & 0.6 & 18.6 & 15.5 & 110 & 0.0 & 60.7 \\
 &  & {\tiny[41.1, 62.6]} & {\tiny[34.6, 54.0]} & {\tiny[28.1, 45.9]} & {\tiny[35.4, 50.2]} & {\tiny[0.0, 0.0]} & {\tiny[0.2, 1.1]} & {\tiny[4.1, 38.4]} & {\tiny[2.3, 35.2]} &  & {\tiny[0.0, 0.0]} & {\tiny[49.2, 73.9]} \\[1pt]
\midrule
\multicolumn{13}{@{}l}{\emph{Coconut recipe}} \\
\CocoG{}, GH & 369 & 69.6 & 59.3 & 5.0 & 58.1 & 0.3 & 0.7 & 7.0 & -- & -- & 0.0 & 84.7 \\
 &  & {\tiny[59.1, 79.2]} & {\tiny[48.0, 69.7]} & {\tiny[0.0, 20.3]} & {\tiny[47.0, 69.3]} & {\tiny[0.0, 1.6]} & {\tiny[0.0, 2.0]} & {\tiny[1.0, 18.3]} &  &  & {\tiny[0.0, 0.0]} & {\tiny[75.1, 92.7]} \\[1pt]
\quad seed 1, GH & 383 & 64.8 & 55.9 & 10.0 & 55.3 & 0.5 & 0.4 & 6.6 & -- & -- & 0.0 & 77.8 \\
 &  & {\tiny[53.7, 74.9]} & {\tiny[44.0, 66.9]} & {\tiny[0.0, 25.8]} & {\tiny[44.8, 66.1]} & {\tiny[0.0, 2.2]} & {\tiny[0.0, 1.2]} & {\tiny[0.5, 16.9]} &  &  & {\tiny[0.0, 0.0]} & {\tiny[67.4, 87.2]} \\[1pt]
\quad seed 2, GH & 343 & 62.7 & 50.7 & 9.6 & 50.3 & 0.6 & 0.2 & 7.7 & -- & -- & 0.0 & 71.0 \\
 &  & {\tiny[50.3, 74.1]} & {\tiny[39.0, 63.2]} & {\tiny[0.0, 22.7]} & {\tiny[39.4, 61.6]} & {\tiny[0.0, 2.6]} & {\tiny[0.0, 0.8]} & {\tiny[0.0, 20.8]} &  &  & {\tiny[0.0, 0.0]} & {\tiny[57.3, 83.0]} \\[1pt]
\quad seed 3, GH & 350 & 68.3 & 58.0 & 9.1 & 56.4 & 0.6 & 0.3 & 4.9 & -- & -- & 0.0 & 71.7 \\
 &  & {\tiny[57.9, 78.1]} & {\tiny[45.5, 69.4]} & {\tiny[0.0, 24.3]} & {\tiny[46.0, 67.3]} & {\tiny[0.0, 2.3]} & {\tiny[0.0, 1.0]} & {\tiny[0.0, 13.6]} &  &  & {\tiny[0.0, 0.0]} & {\tiny[58.7, 83.2]} \\[1pt]
\CocoG{}, AM & 400 & 71.2 & 38.8 & 8.0 & 38.7 & 0.8 & 0.6 & 15.0 & 7.7 & 26 & 0.0 & 71.6 \\
 &  & {\tiny[59.1, 82.1]} & {\tiny[25.8, 50.3]} & {\tiny[1.1, 16.6]} & {\tiny[29.0, 48.7]} & {\tiny[0.0, 2.6]} & {\tiny[0.1, 1.4]} & {\tiny[0.0, 37.9]} & {\tiny[0.0, 44.6]} &  & {\tiny[0.0, 0.0]} & {\tiny[59.6, 82.3]} \\[1pt]
\CocoG{}, DM & 1,419 & 51.7 & 44.5 & 10.7 & 41.0 & 0.4 & 0.9 & 14.8 & 4.9 & 386 & 0.0 & 54.2 \\
 &  & {\tiny[43.7, 59.5]} & {\tiny[36.5, 52.5]} & {\tiny[5.3, 17.5]} & {\tiny[33.7, 48.1]} & {\tiny[0.0, 1.0]} & {\tiny[0.5, 1.6]} & {\tiny[8.0, 23.4]} & {\tiny[1.3, 10.6]} &  & {\tiny[0.0, 0.0]} & {\tiny[45.5, 62.4]} \\[1pt]
\SimCocoG{}, MA & 1,692 & 85.0 & -- & -- & -- & 0.1 & 0.5 & 5.5 & -- & -- & 0.0 & 91.1 \\
 &  & {\tiny[80.9, 88.8]} &  &  &  & {\tiny[0.0, 0.3]} & {\tiny[0.2, 0.9]} & {\tiny[3.0, 9.0]} &  &  & {\tiny[0.0, 0.0]} & {\tiny[87.8, 93.8]} \\[1pt]
\SimCocoG{}, GH & 402 & 63.9 & -- & -- & -- & 0.0 & 0.7 & 15.6 & -- & -- & 0.0 & 76.7 \\
 &  & {\tiny[52.3, 74.3]} &  &  &  & {\tiny[0.0, 0.0]} & {\tiny[0.1, 1.6]} & {\tiny[5.7, 28.2]} &  &  & {\tiny[0.0, 0.0]} & {\tiny[65.9, 87.0]} \\[1pt]
\SimCocoG{}, AM & 384 & 64.8 & 24.2 & 2.5 & 25.9 & 0.0 & 0.6 & 8.8 & 0.0 & 20 & 0.0 & 80.2 \\
 &  & {\tiny[52.3, 77.4]} & {\tiny[14.4, 33.8]} & {\tiny[0.0, 6.6]} & {\tiny[18.2, 34.0]} & {\tiny[0.0, 0.0]} & {\tiny[0.1, 1.3]} & {\tiny[0.0, 28.6]} & {\tiny[0.0, 0.0]} &  & {\tiny[0.0, 0.0]} & {\tiny[67.6, 91.0]} \\[1pt]
\SimCocoG{}, DM & 1,780 & 56.7 & 48.3 & 20.0 & 47.2 & 0.1 & 0.8 & 11.3 & 5.4 & 684 & 0.0 & 62.4 \\
 &  & {\tiny[48.4, 65.0]} & {\tiny[39.4, 57.2]} & {\tiny[9.9, 32.5]} & {\tiny[39.7, 55.2]} & {\tiny[0.0, 0.3]} & {\tiny[0.5, 1.2]} & {\tiny[5.0, 19.4]} & {\tiny[1.6, 10.9]} &  & {\tiny[0.0, 0.0]} & {\tiny[53.0, 71.6]} \\[1pt]
\bottomrule
\end{tabular}}%
\ifdim\wd0>\linewidth\resizebox{\linewidth}{!}{\usebox0}\else\usebox0\fi
\end{table}

\begin{table}[ht]
\caption{The transplant at $S$ in the Llama checkpoints (two-step problems, question
visible, nothing hidden), in percent, with the \N{setup.boot.level}\% interval beneath.
The controls are over lens-selected pairs.}
\label{tab:carries-llama}
\centering
\sbox0{\scriptsize%
\begin{tabular}{@{}lrrrrrrrrrrr@{}}
\toprule
 & Pairs & Lens-sel. & All & Kept & Control idx & Noise at $S$ & Chance & Same no.\ moved & Agr.\ moved & Agr.\ pairs & Adopted $-$ agr. \\
\midrule
\multicolumn{12}{@{}l}{\emph{MultiArith}} \\
\CodiZ{} & 512 & 75.4 & 72.2 & 9.0 & 0.0 & 1.2 & 0.6 & 2.8 & -- & -- & -- \\
 &  & {\tiny[67.7, 83.1]} & {\tiny[64.3, 80.0]} & {\tiny[4.9, 14.2]} & {\tiny[0.0, 0.0]} & {\tiny[0.0, 3.4]} & {\tiny[0.0, 1.6]} & {\tiny[0.0, 7.4]} &  &  & \\[1pt]
\CodiC{} & 692 & 87.1 & 82.4 & 2.3 & 0.1 & 0.6 & 0.5 & 4.2 & -- & -- & -- \\
 &  & {\tiny[81.6, 91.8]} & {\tiny[75.1, 88.7]} & {\tiny[0.6, 4.8]} & {\tiny[0.0, 0.8]} & {\tiny[0.0, 1.8]} & {\tiny[0.1, 1.2]} & {\tiny[0.7, 10.3]} &  &  & \\[1pt]
\SimOne{} & 452 & 82.3 & 80.5 & 7.3 & 0.0 & 0.2 & 0.4 & 3.9 & -- & -- & -- \\
 &  & {\tiny[74.2, 89.2]} & {\tiny[73.0, 87.4]} & {\tiny[3.2, 12.4]} & {\tiny[0.0, 0.0]} & {\tiny[0.0, 1.3]} & {\tiny[0.0, 1.3]} & {\tiny[0.0, 10.0]} &  &  & \\[1pt]
\SimThree{} & 360 & 70.6 & 72.9 & 23.1 & 0.0 & 1.1 & 0.2 & 0.5 & -- & -- & -- \\
 &  & {\tiny[61.2, 80.0]} & {\tiny[65.3, 80.2]} & {\tiny[14.9, 31.8]} & {\tiny[0.0, 0.0]} & {\tiny[0.0, 3.9]} & {\tiny[0.0, 0.9]} & {\tiny[0.0, 3.3]} &  &  & \\[1pt]
\SimEight{} & 576 & 82.1 & 79.0 & 8.7 & 0.0 & 0.3 & 0.6 & 3.2 & -- & -- & -- \\
 &  & {\tiny[75.5, 87.9]} & {\tiny[72.5, 85.0]} & {\tiny[4.5, 13.6]} & {\tiny[0.0, 0.0]} & {\tiny[0.0, 1.7]} & {\tiny[0.1, 1.4]} & {\tiny[0.3, 8.6]} &  &  & \\[1pt]
\CocoOne{} & 632 & 27.5 & 27.1 & 27.5 & -- & 1.3 & 1.4 & 5.2 & -- & -- & -- \\
 &  & {\tiny[20.8, 34.8]} & {\tiny[20.5, 34.5]} & {\tiny[21.1, 34.7]} &  & {\tiny[0.0, 2.9]} & {\tiny[0.6, 2.5]} & {\tiny[1.4, 10.8]} &  &  & \\[1pt]
\midrule
\multicolumn{12}{@{}l}{\emph{GSM8k-Aug, development half}} \\
\CodiZ{} & 336 & 29.5 & 26.6 & 52.7 & 0.0 & 0.0 & 0.3 & 4.3 & -- & -- & -- \\
 &  & {\tiny[20.2, 39.9]} & {\tiny[20.0, 34.4]} & {\tiny[41.7, 63.4]} & {\tiny[0.0, 0.0]} & {\tiny[0.0, 0.0]} & {\tiny[0.0, 1.1]} & {\tiny[0.0, 11.3]} &  &  & \\[1pt]
\CodiC{} & 600 & 47.2 & 43.0 & 30.2 & 0.0 & 0.0 & 0.6 & 6.8 & -- & -- & -- \\
 &  & {\tiny[38.6, 56.0]} & {\tiny[35.0, 51.2]} & {\tiny[22.4, 38.3]} & {\tiny[0.0, 0.0]} & {\tiny[0.0, 0.0]} & {\tiny[0.1, 1.5]} & {\tiny[2.2, 13.4]} &  &  & \\[1pt]
\SimOne{} & 424 & 65.3 & 55.0 & 19.1 & 0.0 & 0.2 & 0.3 & 5.8 & -- & -- & -- \\
 &  & {\tiny[54.6, 74.8]} & {\tiny[45.7, 64.2]} & {\tiny[11.6, 27.4]} & {\tiny[0.0, 0.0]} & {\tiny[0.0, 1.5]} & {\tiny[0.0, 1.3]} & {\tiny[1.2, 12.9]} &  &  & \\[1pt]
\SimThree{} & 276 & 35.5 & 32.9 & 51.4 & 0.4 & 0.4 & 0.0 & 4.8 & -- & -- & -- \\
 &  & {\tiny[24.5, 46.7]} & {\tiny[25.7, 40.4]} & {\tiny[39.9, 63.5]} & {\tiny[0.0, 2.1]} & {\tiny[0.0, 2.2]} & {\tiny[0.0, 0.0]} & {\tiny[0.0, 13.4]} &  &  & \\[1pt]
\SimEight{} & 548 & 59.1 & 52.2 & 22.8 & 0.0 & 0.4 & 0.6 & 5.9 & -- & -- & -- \\
 &  & {\tiny[49.7, 68.4]} & {\tiny[44.0, 60.6]} & {\tiny[15.6, 31.0]} & {\tiny[0.0, 0.0]} & {\tiny[0.0, 1.6]} & {\tiny[0.1, 1.5]} & {\tiny[1.3, 13.0]} &  &  & \\[1pt]
\CocoOne{} & 456 & 5.3 & 4.1 & 73.0 & -- & 0.0 & 0.5 & 3.4 & -- & -- & -- \\
 &  & {\tiny[1.9, 9.7]} & {\tiny[1.5, 7.8]} & {\tiny[64.1, 81.1]} &  & {\tiny[0.0, 0.0]} & {\tiny[0.0, 1.4]} & {\tiny[0.0, 10.7]} &  &  & \\[1pt]
\midrule
\multicolumn{12}{@{}l}{\emph{SVAMP}} \\
\CodiZ{} & 660 & 43.8 & 32.4 & 21.4 & 0.0 & 0.2 & 0.6 & 19.6 & -- & -- & -- \\
 &  & {\tiny[34.2, 53.3]} & {\tiny[25.1, 40.6]} & {\tiny[14.2, 29.8]} & {\tiny[0.0, 0.0]} & {\tiny[0.0, 0.9]} & {\tiny[0.2, 1.2]} & {\tiny[7.3, 37.1]} &  &  & \\[1pt]
\CodiC{} & 1,128 & 54.7 & 39.1 & 8.2 & 0.1 & 0.3 & 0.9 & 24.4 & -- & -- & -- \\
 &  & {\tiny[45.5, 63.2]} & {\tiny[29.9, 48.5]} & {\tiny[4.4, 13.4]} & {\tiny[0.0, 0.6]} & {\tiny[0.0, 1.0]} & {\tiny[0.4, 1.8]} & {\tiny[12.7, 38.3]} &  &  & \\[1pt]
\SimOne{} & 840 & 60.1 & 47.6 & 10.5 & 0.0 & 0.8 & 0.7 & 18.9 & -- & -- & -- \\
 &  & {\tiny[50.5, 68.8]} & {\tiny[38.0, 57.0]} & {\tiny[6.2, 15.7]} & {\tiny[0.0, 0.0]} & {\tiny[0.0, 2.2]} & {\tiny[0.1, 1.6]} & {\tiny[8.1, 33.6]} &  &  & \\[1pt]
\SimThree{} & 444 & 38.5 & 32.0 & 40.8 & 0.2 & 0.5 & 0.5 & 7.1 & -- & -- & -- \\
 &  & {\tiny[28.2, 49.8]} & {\tiny[25.0, 39.6]} & {\tiny[29.8, 51.7]} & {\tiny[0.0, 1.3]} & {\tiny[0.0, 1.9]} & {\tiny[0.0, 1.5]} & {\tiny[0.0, 18.8]} &  &  & \\[1pt]
\SimEight{} & 936 & 51.0 & 39.2 & 22.1 & 0.0 & 0.1 & 0.4 & 19.3 & -- & -- & -- \\
 &  & {\tiny[42.5, 59.6]} & {\tiny[31.5, 47.6]} & {\tiny[15.0, 29.7]} & {\tiny[0.0, 0.0]} & {\tiny[0.0, 0.6]} & {\tiny[0.0, 1.2]} & {\tiny[7.3, 35.9]} &  &  & \\[1pt]
\CocoOne{} & 756 & 7.9 & 5.7 & 45.6 & -- & 1.2 & 1.0 & 17.6 & -- & -- & -- \\
 &  & {\tiny[4.2, 12.8]} & {\tiny[2.9, 9.5]} & {\tiny[35.1, 56.9]} &  & {\tiny[0.1, 3.0]} & {\tiny[0.3, 2.0]} & {\tiny[5.7, 35.1]} &  &  & \\[1pt]
\midrule
\multicolumn{12}{@{}l}{\emph{ASDiv--MAWPS}} \\
\CodiZ{} & 456 & 20.2 & 8.3 & 31.4 & 0.0 & 0.2 & 0.5 & 22.7 & 0.0 & 6 & -- \\
 &  & {\tiny[12.4, 27.6]} & {\tiny[4.9, 12.6]} & {\tiny[21.8, 41.1]} & {\tiny[0.0, 0.0]} & {\tiny[0.0, 1.3]} & {\tiny[0.2, 0.9]} & {\tiny[3.6, 51.1]} & {\tiny[0.0, 0.0]} &  & \\[1pt]
\CodiC{} & 672 & 28.7 & 10.2 & 23.2 & 0.0 & 0.1 & 0.4 & 27.4 & 0.0 & 14 & -- \\
 &  & {\tiny[19.5, 37.1]} & {\tiny[5.7, 15.5]} & {\tiny[15.8, 32.3]} & {\tiny[0.0, 0.0]} & {\tiny[0.0, 0.9]} & {\tiny[0.2, 0.7]} & {\tiny[9.7, 49.1]} & {\tiny[0.0, 0.0]} &  & \\[1pt]
\SimOne{} & 480 & 25.4 & 10.7 & 19.8 & 0.0 & 0.0 & 0.6 & 29.2 & 0.0 & 6 & -- \\
 &  & {\tiny[16.3, 34.6]} & {\tiny[6.3, 15.9]} & {\tiny[11.8, 29.5]} & {\tiny[0.0, 0.0]} & {\tiny[0.0, 0.0]} & {\tiny[0.2, 1.1]} & {\tiny[7.1, 59.3]} & {\tiny[0.0, 0.0]} &  & \\[1pt]
\SimThree{} & 276 & 12.7 & 5.1 & 59.4 & 0.0 & 0.4 & 0.3 & 16.0 & -- & -- & -- \\
 &  & {\tiny[5.3, 21.5]} & {\tiny[2.6, 8.6]} & {\tiny[47.9, 70.6]} & {\tiny[0.0, 0.0]} & {\tiny[0.0, 2.2]} & {\tiny[0.0, 0.8]} & {\tiny[0.0, 55.0]} &  &  & \\[1pt]
\SimEight{} & 660 & 20.3 & 7.8 & 47.7 & 0.0 & 0.0 & 0.2 & 25.9 & 4.2 & 24 & -- \\
 &  & {\tiny[13.2, 27.9]} & {\tiny[4.4, 12.0]} & {\tiny[38.6, 57.1]} & {\tiny[0.0, 0.0]} & {\tiny[0.0, 0.0]} & {\tiny[0.1, 0.5]} & {\tiny[9.1, 47.8]} & {\tiny[0.0, 26.7]} &  & \\[1pt]
\CocoOne{} & 900 & 2.2 & 1.5 & 74.3 & -- & 0.4 & 0.4 & 6.7 & 5.2 & 58 & $-$3.0 \\
 &  & {\tiny[0.7, 4.3]} & {\tiny[0.5, 2.9]} & {\tiny[65.5, 82.2]} &  & {\tiny[0.0, 1.5]} & {\tiny[0.1, 0.8]} & {\tiny[0.0, 18.1]} & {\tiny[0.0, 18.4]} &  & {\tiny[$-$16.0, 3.6]} \\[1pt]
\midrule
\multicolumn{12}{@{}l}{\emph{DMath--MathQA}} \\
\CodiZ{} & 2,211 & 32.5 & 24.2 & 29.5 & 0.0 & 0.3 & 0.6 & 20.2 & 8.0 & 362 & 24.5 \\
 &  & {\tiny[24.9, 38.1]} & {\tiny[17.5, 30.0]} & {\tiny[23.4, 39.2]} & {\tiny[0.0, 0.0]} & {\tiny[0.0, 0.9]} & {\tiny[0.3, 0.9]} & {\tiny[13.8, 29.8]} & {\tiny[1.7, 16.4]} &  & {\tiny[12.8, 32.8]} \\[1pt]
\CodiC{} & 3,142 & 46.0 & 30.9 & 15.9 & 0.4 & 0.2 & 0.9 & 17.6 & 1.9 & 840 & 44.1 \\
 &  & {\tiny[37.5, 52.7]} & {\tiny[22.3, 38.4]} & {\tiny[12.0, 22.4]} & {\tiny[0.1, 1.0]} & {\tiny[0.0, 0.6]} & {\tiny[0.6, 1.2]} & {\tiny[12.4, 24.6]} & {\tiny[0.0, 4.5]} &  & {\tiny[35.6, 50.8]} \\[1pt]
\SimOne{} & 2,183 & 43.8 & 33.4 & 17.5 & 0.2 & 0.7 & 0.7 & 22.4 & 8.1 & 430 & 35.7 \\
 &  & {\tiny[35.0, 49.8]} & {\tiny[26.3, 39.4]} & {\tiny[13.1, 26.1]} & {\tiny[0.0, 0.6]} & {\tiny[0.2, 1.5]} & {\tiny[0.4, 1.0]} & {\tiny[14.8, 29.2]} & {\tiny[1.8, 12.6]} &  & {\tiny[27.3, 43.1]} \\[1pt]
\SimThree{} & 2,376 & 26.3 & 17.1 & 50.2 & 0.3 & 0.6 & 0.3 & 8.1 & 0.3 & 342 & 26.0 \\
 &  & {\tiny[18.6, 31.5]} & {\tiny[11.6, 21.6]} & {\tiny[43.2, 60.2]} & {\tiny[0.0, 0.9]} & {\tiny[0.0, 1.4]} & {\tiny[0.2, 0.5]} & {\tiny[4.2, 13.5]} & {\tiny[0.0, 2.4]} &  & {\tiny[18.1, 31.1]} \\[1pt]
\SimEight{} & 4,512 & 48.6 & 33.5 & 18.3 & 0.0 & 0.2 & 0.5 & 22.1 & 2.7 & 1,230 & 45.9 \\
 &  & {\tiny[38.6, 55.4]} & {\tiny[24.7, 40.6]} & {\tiny[13.7, 25.2]} & {\tiny[0.0, 0.0]} & {\tiny[0.0, 0.6]} & {\tiny[0.4, 0.9]} & {\tiny[17.3, 28.5]} & {\tiny[0.7, 7.1]} &  & {\tiny[33.6, 53.5]} \\[1pt]
\CocoOne{} & 2,077 & 5.4 & 3.9 & 60.4 & -- & 0.7 & 0.8 & 11.1 & 5.7 & 542 & $-$0.3 \\
 &  & {\tiny[2.3, 8.0]} & {\tiny[1.9, 5.7]} & {\tiny[51.6, 72.1]} &  & {\tiny[0.2, 1.4]} & {\tiny[0.5, 1.3]} & {\tiny[5.9, 17.0]} & {\tiny[2.0, 10.8]} &  & {\tiny[$-$7.0, 4.3]} \\[1pt]
\bottomrule
\end{tabular}}%
\ifdim\wd0>\linewidth\resizebox{\linewidth}{!}{\usebox0}\else\usebox0\fi
\end{table}

\paragraph{The transplant at $S$, checkpoint by checkpoint.}
In \CodiG{} the lens reads the first result at the even thought indices and at no odd
one, and $S=\{0,2,4\}$. Of the \N{c002.ma.correct} two-step MultiArith problems it
answers correctly, \N{c002.ma.recipients} are lens-selected. With a different donor's
$\xv{0}$, $\xv{2}$ and $\xv{4}$ these recipients give the own-step target in
\pctci{c002.ma.sel.adopt} of \N{c002.ma.sel.adopt.n} pairs. The target here is built on
the number the donor's lens reads (\cref{sec:setup}), which is the annotated first
result for all but \N{c002.ma.donors.disagree} of the \N{c002.ma.donors} donors; scored
on the annotated first result, the same runs adopt in \pct{c002.ma.sel.adopt.annot}.
The donor's vectors at the odd indices give the target in \pct{c002.ma.sel.ctrlidx},
and same-number donors leave the answer unchanged in \pct{c002.ma.sel.same.kept}. Unselected recipients adopt in
\pctci{c002.ma.unsel.adopt}, and all correctly answered recipients in
\pctci{c002.ma.all.adopt}. Three checkpoints retrained
from new seeds also adopt in \pct{c002.seeds.ma.sel.adopt.min} to
\pct{c002.seeds.ma.sel.adopt.max} of lens-selected pairs
(\pct{c002.seeds.ma.sel.adopt.annot.min} to \pct{c002.seeds.ma.sel.adopt.annot.max} on
the annotated target; \cref{tab:carries-gpt2}), against at most
\pct{c002.seeds.ma.sel.ctrlidx.max} for the odd indices.

\paragraph{Coconut GPT-2.}
In \CocoG{} the lens reads the first result at one index, $S=\{1\}$. On the GSM8k-Aug
held-out half, a different donor's $\xv{1}$ alone gives the own-step target in
\pctci{c015.gsm.sel.adopt} of \N{c015.gsm.sel.adopt.n} pairs for lens-selected
recipients, against \pct{c015.gsm.sel.ctrlidx} for $\xv{3}$; same-number donors leave
the answer unchanged in \pct{c015.gsm.sel.same.kept}. Here too the target is built on
the donor's lens-read number, and more donors' lens parts from the annotation
(\N{c015.gsm.donors.disagree} of \N{c015.gsm.donors}): scored on the annotated first
result the rate is \pct{c015.gsm.sel.adopt.annot}. Unselected recipients adopt in
\pct{c015.gsm.unsel.adopt} (\kofn{c015.gsm.unsel.adopt} pairs). Retraining reproduces
the result: three checkpoints retrained from new seeds adopt in
\pct{c015.seeds.gsm.sel.adopt.min} to \pct{c015.seeds.gsm.sel.adopt.max} of pairs on
the same half, each inside the public checkpoint's interval
(\pct{c015.seeds.gsm.sel.adopt.annot.min} to \pct{c015.seeds.gsm.sel.adopt.annot.max}
on the annotated target), against at most \pct{c015.seeds.gsm.sel.ctrlidx.max} for
$\xv{3}$. \Cref{sec:model-number} returns to the gap between the two
scores.

\paragraph{A second checkpoint of each recipe.}
Which indices carry the value is a property of the checkpoint. In \SimCodiG{},
$S=\{0,2,3,4,5\}$: over all correctly answered MultiArith recipients, a different
donor's vectors at $S$ give the own-step target in \pctci{c117.ma.all.adopt} of
\N{c117.ma.all.adopt.n} pairs (\pct{c117.ma.sel.adopt} lens-selected,
\pct{c117.ma.unsel.adopt} the others), against \pct{c117.ma.all.ctrlidx} for index 1
and \pctci{c117.ma.all.even} for the even triple that suffices in \CodiG{}. In \SimCocoG{}, which has ten thoughts, $S=\{1\}$ again: a different
donor's $\xv{1}$ gives lens-selected recipients the target in
\pctci{c126.ma.sel.adopt} of \N{c126.ma.sel.adopt.n} MultiArith pairs and
\pctci{c126.gsm.sel.adopt} of \N{c126.gsm.sel.adopt.n} held-out pairs, against
\pct{c126.ma.sel.ctrlidx} and \pct{c126.gsm.sel.ctrlidx} for $\xv{4}$.

\paragraph{GPT-2 on the two sets of unseen problems.}
The four public GPT-2 checkpoints give the own-step target in
\pct{gpt2.am.sel.adopt.min} to \pct{gpt2.am.sel.adopt.max} of lens-selected pairs on AM
and in \pct{gpt2.dm.sel.adopt.min} to \pct{gpt2.dm.sel.adopt.max} on DM, against at
most \pct{gpt2.am.sel.ctrlidx.max} and \pct{gpt2.dm.sel.ctrlidx.max} for the control
indices and \pct{gpt2.am.sel.chance.max} and \pct{gpt2.dm.sel.chance.max} for chance
(\cref{tab:carries-gpt2}). The rates on DM are lower than on the other data sets, and
so is the reference rate: with the question itself edited to carry the donor's number,
the same recipients give the target in \pct{gpt2.dm.sel.edit.min} to
\pct{gpt2.dm.sel.edit.max} of pairs on DM, against \pct{gpt2.am.sel.edit.min} to
\pct{gpt2.am.sel.edit.max} on AM. DM's problems are harder for these checkpoints
(\cref{tab:unseen-sets}). Agreeing same-number donors change the answer in \pct{c002.dm.sel.same.agree.moved}, \pct{c015.dm.sel.same.agree.moved} and
\pct{c126.dm.sel.same.agree.moved} of DM pairs in \CodiG{}, \CocoG{} and \SimCocoG{},
and in \pctci{c117.dm.sel.same.agree.moved} in \SimCodiG{}. On AM the checkpoints have
\N{c002.am.sel.same.agree.moved.n} to \N{c015.am.sel.same.agree.moved.n} agreeing
same-number pairs each, too few to set that rate. The rates on DM are higher on
DMath's problems alone, in all four checkpoints, and change little without the largest
template group
(\cref{tab:carries-subsets}).

\paragraph{Llama.}
We ran the same transplant at $S$, with the question visible and nothing hidden, in the
six Llama checkpoints. On one third of the two-step MultiArith problems the five
CODI-style checkpoints
give the own-step target in \pct{c018.ma.codi.sel.adopt.min} to
\pct{c018.ma.codi.sel.adopt.max} of pairs with lens-selected recipients and in
\pct{c018.ma.codi.all.adopt.min} to \pct{c018.ma.codi.all.adopt.max} with all
recipients, and no control exceeds \pct{c018.ma.six.sel.ctrl.max} in any checkpoint
(\cref{fig:adoption}). \CocoOne{} adopts in \pctci{c018.ma.coconut1b.sel.adopt} of
lens-selected pairs, \N{c018.ma.coconut1b.sel.below.min} to
\N{c018.ma.coconut1b.sel.below.max} points less than the CODI-style checkpoints.

On two other sets of two-step problems the same transplant is adopted less often. On
the development half of GSM8k-Aug the five CODI-style checkpoints adopt in
\pct{c018.gsm.codi.all.adopt.min} to \pct{c018.gsm.codi.all.adopt.max} of pairs with all
recipients (\pct{c018.gsm.codi.sel.adopt.min} to \pct{c018.gsm.codi.sel.adopt.max}
lens-selected) and \CocoOne{} in \pct{c018.gsm.coconut1b.all.adopt}. On SVAMP the five
adopt in \pct{c018.svamp.codi.sel.adopt.min} to \pct{c018.svamp.codi.sel.adopt.max} of
lens-selected pairs and \CocoOne{} in \pct{c018.svamp.coconut1b.sel.adopt}. There the
same-number donors are not inert: they change the answer in
\pct{c018.svamp.codi.sel.same.min} to \pct{c018.svamp.codi.sel.same.max} of pairs.
Adoption exceeds that rate in each of the five checkpoints, and every other control by
at least \N{c018.svamp.codi.sel.gap3.lo.min} points at the lower end of its interval.
\Cref{sec:model-number} traces those answers to donors whose lens does not read the
annotated first result.

On DM the five CODI-style checkpoints adopt in \pct{c018.dm.codi.sel.adopt.min} to
\pct{c018.dm.codi.sel.adopt.max} of lens-selected pairs
(\pct{c018.dm.codi.all.adopt.min} to \pct{c018.dm.codi.all.adopt.max} with all
recipients), and the control indices, noise and chance stay at or below
\pct{c018.dm.codi.sel.ctrl3.max}. Same-number donors change the answer in
\pct{c018.dm.codi.sel.same.min} to \pct{c018.dm.codi.sel.same.max} of pairs, but the
agreeing ones among them in only \pct{c018.dm.codi.sel.same.agree.min} to
\pct{c018.dm.codi.sel.same.agree.max}
(\N{c018.dm.codi.sel.same.agree.n.min} to \N{c018.dm.codi.sel.same.agree.n.max} pairs
per checkpoint). Adoption exceeds the agreeing rate by
\N{c018.dm.codi.sel.gap.same.agree.min} to \N{c018.dm.codi.sel.gap.same.agree.max}
points in the five checkpoints, with lower ends of
\N{c018.dm.codi.sel.gap.same.agree.lo.min} to
\N{c018.dm.codi.sel.gap.same.agree.lo.max} points. On DMath's problems alone the
margins are \N{c018.dm.codi.sel.dmath.gap.same.agree.min} to
\N{c018.dm.codi.sel.dmath.gap.same.agree.max} points, and without the largest template
group \N{c018.dm.codi.sel.nog0.gap.same.agree.min} to
\N{c018.dm.codi.sel.nog0.gap.same.agree.max} (\cref{tab:carries-subsets}). \CocoOne{}
adopts in \pct{c018.dm.coconut1b.sel.adopt} of pairs, no more often than its agreeing
same-number donors change the answer (\pct{c018.dm.coconut1b.sel.same.agree}; difference
\N{c018.dm.coconut1b.sel.gap.same.agree} \ci{c018.dm.coconut1b.sel.gap.same.agree}
points).

On AM fewer recipients are lens-selected (\N{c018.am.codi.sel.recipients.min} to
\N{c018.am.codi.sel.recipients.max} per CODI-style checkpoint; \cref{app:unseen}). The
five adopt in \pct{c018.am.codi.sel.adopt.min} to \pct{c018.am.codi.sel.adopt.max} of
lens-selected pairs, at least \N{c018.am.codi.sel.gap3.lo.min} points above the
control indices, noise and chance at the lower end of the interval. Same-number donors
change the answer in \pct{c018.am.codi.sel.same.min} to
\pct{c018.am.codi.sel.same.max} of pairs, about as often as the five adopt. Most of
these pairs have disagreeing donors (\cref{tab:model-number-unseen}), and the
checkpoints have at most \N{c018.am.codi.sel.same.agree.n.max} agreeing same-number
pairs, too few for a margin over the agreeing rate. \CocoOne{}
adopts in \pct{c018.am.coconut1b.sel.adopt} of pairs, no more often than its
same-number donors change the answer (\pct{c018.am.coconut1b.sel.same}).

\paragraph{Margins over same-number donors.}
In the five CODI-style checkpoints, adoption by lens-selected recipients exceeds the
same-number rate by \N{c018.ma.codi.sel.gap.same.min} to
\N{c018.ma.codi.sel.gap.same.max} points on MultiArith,
\N{c018.svamp.codi.sel.gap.same.min} to \N{c018.svamp.codi.sel.gap.same.max} on SVAMP
and, with agreeing same-number donors, \N{c018.dm.codi.sel.gap.same.agree.min} to
\N{c018.dm.codi.sel.gap.same.agree.max} on DM. The lower ends of the intervals are
\N{c018.ma.codi.sel.gap.same.lo.min} to \N{c018.ma.codi.sel.gap.same.lo.max},
\N{c018.svamp.codi.sel.gap.same.lo.min} to \N{c018.svamp.codi.sel.gap.same.lo.max} and
\N{c018.dm.codi.sel.gap.same.agree.lo.min} to
\N{c018.dm.codi.sel.gap.same.agree.lo.max} points. Over all recipients on SVAMP the
lower end is as low as $\N{c018.svamp.codi.all.gap.same.lo.min}$, so there the margin
rests on the lens's selection of recipients.

\paragraph{\CocoOne{}.}
\CocoOne{} is the one checkpoint we ran in which the transplant does not confirm the
lens (\cref{sec:setup}). Its lens often reads the first result at each of its six
thought indices: every index qualifies for $S$, so it has no control index
(\cref{app:llama}). With a different donor's vectors at $S$ it gives the own-step target
in \pctci{c018.ma.coconut1b.sel.adopt} of lens-selected MultiArith pairs, where
same-number donors change \pct{c018.ma.coconut1b.sel.same} of its answers, and in
\pct{c018.am.coconut1b.sel.adopt} to \pct{c018.svamp.coconut1b.sel.adopt} of pairs on
the other four data sets (\cref{tab:carries-llama}). On SVAMP, AM and DM that is no more
often than its same-number donors change the answer. It is also the Llama checkpoint
whose answers depend least on its thoughts: with every thought hidden from the answer it
still solves \pctci{c017.gsm.coconut1b.nolat} of the development-half problems it
otherwise solves, against \pct{c017.gsm.codi.nolat.min} to
\pct{c017.gsm.codi.nolat.max} for the other five (\cref{sec:necessity}). A checkpoint
whose lens reads the first result at every index, but whose answer seldom takes a
transplanted value, is the case the transplant is meant to catch (\cref{sec:limits}).

\begin{table}[ht]
\caption{The transplant at $S$ on the DMath--MathQA set, on three sets of pairs: every
pair, pairs whose two problems both come from DMath, and pairs with neither problem in
the largest template group. In percent, with the \N{setup.boot.level}\% interval
beneath; lens-selected recipients. The difference is given for the Llama checkpoints.}
\label{tab:carries-subsets}
\centering
\sbox0{\scriptsize%
\begin{tabular}{@{}lrrrrrrrrr@{}}
\toprule
 & \multicolumn{3}{c}{Adopted} & \multicolumn{3}{c}{Agreeing same-number donor, moved} & \multicolumn{3}{c}{Adopted $-$ agreeing} \\
\cmidrule(lr){2-4}\cmidrule(lr){5-7}\cmidrule(l){8-10}
 & Every pair & DMath only & No largest group & Every pair & DMath only & No largest group & Every pair & DMath only & No largest group \\
\midrule
\CodiG{} & 69.3 & 74.3 & 71.0 & 3.3 & 4.2 & 2.9 & -- & -- & -- \\
 & {\tiny[61.4, 77.6]} & {\tiny[65.1, 83.6]} & {\tiny[62.8, 78.9]} & {\tiny[0.0, 12.2]} & {\tiny[0.0, 16.2]} & {\tiny[0.0, 12.7]} &  &  &  \\[1pt]
\SimCodiG{} & 51.0 & 59.7 & 53.8 & 15.5 & 13.8 & 10.2 & -- & -- & -- \\
 & {\tiny[41.1, 62.6]} & {\tiny[48.0, 73.4]} & {\tiny[42.9, 65.0]} & {\tiny[2.3, 35.2]} & {\tiny[0.0, 38.2]} & {\tiny[0.0, 24.0]} &  &  &  \\[1pt]
\CocoG{} & 51.7 & 55.7 & 52.8 & 4.9 & 6.5 & 5.0 & -- & -- & -- \\
 & {\tiny[43.7, 59.5]} & {\tiny[45.7, 65.0]} & {\tiny[44.5, 60.5]} & {\tiny[1.3, 10.6]} & {\tiny[0.9, 14.3]} & {\tiny[1.1, 11.3]} &  &  &  \\[1pt]
\SimCocoG{} & 56.7 & 62.6 & 58.0 & 5.4 & 7.6 & 5.3 & -- & -- & -- \\
 & {\tiny[48.4, 65.0]} & {\tiny[52.3, 73.0]} & {\tiny[49.5, 66.7]} & {\tiny[1.6, 10.9]} & {\tiny[0.0, 16.8]} & {\tiny[1.2, 11.3]} &  &  &  \\[1pt]
\midrule
\CodiZ{} & 32.5 & 39.8 & 29.8 & 8.0 & 5.7 & 8.0 & 24.5 & 34.1 & 21.8 \\
 & {\tiny[24.9, 38.1]} & {\tiny[30.7, 46.0]} & {\tiny[23.6, 36.0]} & {\tiny[1.7, 16.4]} & {\tiny[0.0, 12.9]} & {\tiny[1.3, 17.2]} & {\tiny[12.8, 32.8]} & {\tiny[22.8, 42.5]} & {\tiny[9.7, 30.9]} \\[1pt]
\CodiC{} & 46.0 & 51.3 & 43.0 & 1.9 & 1.7 & 1.6 & 44.1 & 49.6 & 41.4 \\
 & {\tiny[37.5, 52.7]} & {\tiny[41.2, 58.2]} & {\tiny[35.7, 50.1]} & {\tiny[0.0, 4.5]} & {\tiny[0.0, 4.3]} & {\tiny[0.0, 4.8]} & {\tiny[35.6, 50.8]} & {\tiny[39.9, 56.6]} & {\tiny[33.7, 49.1]} \\[1pt]
\SimOne{} & 43.8 & 50.4 & 40.7 & 8.1 & 7.5 & 5.1 & 35.7 & 42.9 & 35.6 \\
 & {\tiny[35.0, 49.8]} & {\tiny[39.8, 56.7]} & {\tiny[33.6, 47.5]} & {\tiny[1.8, 12.6]} & {\tiny[0.0, 12.3]} & {\tiny[0.8, 11.3]} & {\tiny[27.3, 43.1]} & {\tiny[33.8, 51.7]} & {\tiny[26.1, 43.9]} \\[1pt]
\SimThree{} & 26.3 & 32.8 & 23.7 & 0.3 & 0.0 & 0.7 & 26.0 & 32.8 & 23.0 \\
 & {\tiny[18.6, 31.5]} & {\tiny[25.6, 39.2]} & {\tiny[17.2, 29.7]} & {\tiny[0.0, 2.4]} & {\tiny[0.0, 0.0]} & {\tiny[0.0, 3.7]} & {\tiny[18.1, 31.1]} & {\tiny[25.6, 39.2]} & {\tiny[16.7, 29.1]} \\[1pt]
\SimEight{} & 48.6 & 55.5 & 44.8 & 2.7 & 2.5 & 3.7 & 45.9 & 53.0 & 41.1 \\
 & {\tiny[38.6, 55.4]} & {\tiny[47.8, 61.2]} & {\tiny[36.7, 52.0]} & {\tiny[0.7, 7.1]} & {\tiny[0.3, 7.5]} & {\tiny[0.9, 8.3]} & {\tiny[33.6, 53.5]} & {\tiny[42.7, 59.6]} & {\tiny[31.4, 49.2]} \\[1pt]
\CocoOne{} & 5.4 & 7.1 & 3.8 & 5.7 & 5.1 & 6.0 & $-$0.3 & 2.0 & $-$2.2 \\
 & {\tiny[2.3, 8.0]} & {\tiny[3.0, 10.4]} & {\tiny[2.1, 6.3]} & {\tiny[2.0, 10.8]} & {\tiny[1.0, 11.4]} & {\tiny[1.8, 11.6]} & {\tiny[$-$7.0, 4.3]} & {\tiny[$-$6.3, 7.4]} & {\tiny[$-$8.3, 2.6]} \\[1pt]
\bottomrule
\end{tabular}}%
\ifdim\wd0>\linewidth\resizebox{\linewidth}{!}{\usebox0}\else\usebox0\fi
\end{table}

\paragraph{The Llama data-set gap.}
The Llama transplant is adopted far more often on MultiArith than on GSM8k-Aug's
development half or on SVAMP. No measured property of the problems
or pairs accounts for the gap, and crossing the first two data sets shows that donors
and recipients both carry it.

\paragraph{CODI GPT-2: further arms.}
In \CodiG{} on MultiArith the edited question reaches the target in
\pct{c002.ma.sel.edit} of lens-selected pairs, about as often as the transplant. On the GSM8k-Aug held-out half
\CodiG{} adopts in \pctci{c002.gsm.sel.adopt} of \N{c002.gsm.sel.adopt.n} lens-selected
pairs (\pct{c002.gsm.sel.adopt.annot} on the annotated target), and same-number donors
leave the answer unchanged in \pct{c002.gsm.sel.same.kept}.

\paragraph{Llama: what the answer reads at one position.}
A narrower test leaves the recipient's thoughts as they are and replaces only what its
answer reads at one entry position (\cref{app:llama}), with the keys and values of a
donor whose lens reads its own first result there. On a third of MultiArith disjoint from the one
used above,
with the question visible and the other entry positions hidden, this single swap raises
own-step-target answers over no swap by \N{c113.ma.simcot1b.n1.transfer} points
\ci{c113.ma.simcot1b.n1.transfer} at entry position~$1$ of \SimOne{}, by
\N{c113.ma.simcot3b.n4.transfer} \ci{c113.ma.simcot3b.n4.transfer} at position~$4$ of
\SimThree{}, and by \N{c113.ma.cd1b.n2.transfer} \ci{c113.ma.cd1b.n2.transfer} at
position~$2$ of \CodiC{}. The same swap at a control position gains at most
\N{c113.ma.ctrlgain.max} points. With nothing hidden the first gain is
\N{c113.ma.simcot1b.n1q.transfer} \ci{c113.ma.simcot1b.n1q.transfer}. One position is
therefore enough for the answer to take the donor's value. The second entry position
of \SimOne{}, position~$3$, gains \N{c113.ma.simcot1b.n3.transfer}
\ci{c113.ma.simcot1b.n3.transfer}, but its test starts from a disturbed answer: with
position~$1$ hidden, only \pct{c113.ma.simcot1b.n3.base.own} of recipients still give
their own answer before any swap (\cref{tab:carries-entry} has each position's pairs
and donors).

\Cref{tab:carries-entry} gives the swap at one entry position on MultiArith, question
visible: the share of own-step-target answers without and with the swap, the gain, and
the gain from the same swap at a control position. \Cref{tab:carries-three}
gives the transplant on the three-step chains of the held-out half, question visible and
nothing hidden, at the indices whose lens reads the first or the second result. The target
is the recipient's own later steps applied to the donor's value; the controls are the
donor's vectors at the control indices, and noise of the donor vectors' norms at the swapped indices.
In four Llama checkpoints the answer continues from the donor's value in
\pct{c116.ho.p.min} to \pct{c116.ho.p.max} of pairs over \N{c116.ho.cells} cells.

\begin{table}[ht]
\caption{The swap at one entry position (MultiArith, question visible), in percent and
points, with the \N{setup.boot.level}\% interval beneath.}
\label{tab:carries-entry}
\centering
\sbox0{\scriptsize%
\begin{tabular}{@{}lrlrrrrrr@{}}
\toprule
Checkpoint & Pos. & Other entry pos. & Pairs & Donors & No swap & Swap & Gain & Control gain \\
\midrule
\SimOne{} & 1 & others hidden & 631 & 154 & 0.0 & 87.8 & 87.8 & 0.0 \\
 &  &  &  &  & {\tiny[0.0, 0.0]} & {\tiny[81.9, 92.6]} & {\tiny[81.9, 92.6]} & {\tiny[0.0, 0.0]} \\[1pt]
\SimOne{} & 1 & nothing hidden & 631 & 154 & 0.0 & 86.5 & 86.5 & 0.0 \\
 &  &  &  &  & {\tiny[0.0, 0.0]} & {\tiny[80.5, 91.6]} & {\tiny[80.5, 91.6]} & {\tiny[0.0, 0.0]} \\[1pt]
\SimOne{} & 3 & others hidden & 403 & 96 & 2.7 & 14.6 & 11.9 & 0.2 \\
 &  &  &  &  & {\tiny[0.6, 6.0]} & {\tiny[8.4, 22.4]} & {\tiny[5.9, 19.4]} & {\tiny[$-$1.0, 1.8]} \\[1pt]
\SimThree{} & 4 & others hidden & 609 & 151 & 0.2 & 70.1 & 70.0 & 0.0 \\
 &  &  &  &  & {\tiny[0.0, 1.0]} & {\tiny[62.0, 77.5]} & {\tiny[61.9, 77.5]} & {\tiny[0.0, 0.0]} \\[1pt]
\CodiC{} & 2 & others hidden & 626 & 156 & 0.0 & 75.7 & 75.7 & 0.0 \\
 &  &  &  &  & {\tiny[0.0, 0.0]} & {\tiny[68.0, 82.7]} & {\tiny[68.0, 82.7]} & {\tiny[0.0, 0.0]} \\[1pt]
\bottomrule
\end{tabular}}%
\ifdim\wd0>\linewidth\resizebox{\linewidth}{!}{\usebox0}\else\usebox0\fi
\end{table}

\begin{table}[ht]
\caption{Three-step chains (GSM8k-Aug held-out half, question visible, nothing hidden),
in percent and points, with the \N{setup.boot.level}\% interval beneath. \emph{Own
answer}: the recipient's own answer kept under the swap.}
\label{tab:carries-three}
\centering
\sbox0{\scriptsize%
\begin{tabular}{@{}llrrrrrrr@{}}
\toprule
Checkpoint & Result & Pairs & Target & Control idx & Noise & Target $-$ ctrl & Target $-$ noise & Own answer \\
\midrule
\SimOne{} & first & 291 & 32.0 & 0.3 & 2.1 & 31.6 & 29.9 & 14.8 \\
 &  &  & {\tiny[20.1, 46.0]} & {\tiny[0.0, 2.1]} & {\tiny[0.0, 5.4]} & {\tiny[19.9, 45.7]} & {\tiny[18.5, 43.3]} & {\tiny[7.7, 23.1]} \\[1pt]
\SimOne{} & second & 291 & 45.7 & 5.5 & 2.4 & 40.2 & 43.3 & 24.1 \\
 &  &  & {\tiny[32.0, 60.2]} & {\tiny[1.2, 10.9]} & {\tiny[0.3, 5.9]} & {\tiny[23.6, 56.6]} & {\tiny[30.0, 56.9]} & {\tiny[12.6, 37.0]} \\[1pt]
\SimThree{} & first & 353 & 28.9 & 0.3 & 0.6 & 28.6 & 28.3 & 36.0 \\
 &  &  & {\tiny[19.2, 39.9]} & {\tiny[0.0, 1.7]} & {\tiny[0.0, 2.4]} & {\tiny[19.0, 39.7]} & {\tiny[18.7, 39.4]} & {\tiny[24.6, 47.4]} \\[1pt]
\SimThree{} & second & 353 & 15.0 & 0.3 & 1.4 & 14.7 & 13.6 & 70.3 \\
 &  &  & {\tiny[7.9, 23.5]} & {\tiny[0.0, 1.7]} & {\tiny[0.0, 3.9]} & {\tiny[7.1, 23.3]} & {\tiny[6.4, 22.4]} & {\tiny[59.9, 80.2]} \\[1pt]
\CodiZ{} & first & 305 & 6.6 & 0.0 & 0.3 & 6.6 & 6.2 & 75.7 \\
 &  &  & {\tiny[2.0, 13.4]} & {\tiny[0.0, 0.0]} & {\tiny[0.0, 1.9]} & {\tiny[2.0, 13.4]} & {\tiny[1.6, 13.1]} & {\tiny[65.8, 84.7]} \\[1pt]
\CodiZ{} & second & 305 & 39.7 & 0.3 & 0.0 & 39.3 & 39.7 & 14.1 \\
 &  &  & {\tiny[28.8, 52.6]} & {\tiny[0.0, 2.0]} & {\tiny[0.0, 0.0]} & {\tiny[28.1, 52.4]} & {\tiny[28.8, 52.6]} & {\tiny[7.3, 21.9]} \\[1pt]
\CodiC{} & first & 288 & 0.0 & 1.0 & 0.0 & $-$1.0 & 0.0 & 96.5 \\
 &  &  & {\tiny[0.0, 0.0]} & {\tiny[0.0, 3.5]} & {\tiny[0.0, 0.0]} & {\tiny[$-$3.5, 0.0]} & {\tiny[0.0, 0.0]} & {\tiny[91.3, 100.0]} \\[1pt]
\CodiC{} & second & 288 & 17.0 & 0.3 & 0.7 & 16.7 & 16.3 & 61.1 \\
 &  &  & {\tiny[8.4, 27.9]} & {\tiny[0.0, 2.1]} & {\tiny[0.0, 2.9]} & {\tiny[7.6, 27.7]} & {\tiny[7.7, 26.9]} & {\tiny[47.3, 73.7]} \\[1pt]
\bottomrule
\end{tabular}}%
\ifdim\wd0>\linewidth\resizebox{\linewidth}{!}{\usebox0}\else\usebox0\fi
\end{table}

\section{Necessity: further results}\label{app:necessity}

\Cref{tab:necessity-gpt2,tab:necessity-llama} give every arm of the replacement at $S$
(\cref{sec:necessity}). For each replacement, \emph{$S$} is what replacing the vectors at
$S$ costs, \emph{Ctrl} what replacing as many control vectors costs, and \emph{Diff.}
their difference. In \SimCodiG{} $S$ holds five of the six indices, so the three
comparison sets, $\{0,1,2,4,5\}$, $\{0,1,2,3,5\}$ and $\{0,1,2,3,4\}$, each share four
indices with $S$ and put $\xv{1}$ in place of one lens-read vector. In \CocoG{} the
control indices include $\xv{3}$, the carrier of \cref{sec:empty}. $S$ was fixed on
GSM8k-Aug: on SVAMP the lens reads the first result at an index of $S$ in
\pct{c143to146.svamp.lens.rest.min} to \pct{c143to146.svamp.lens.rest.max} of the
problems a checkpoint answers correctly, except at indices $0$ and $2$ of \SimCodiG{}
(\pct{c144.svamp.lens.idx0} and \pct{c144.svamp.lens.idx2}). In GPT-2 the cost is in
correct answers, on the problems of \emph{Problems}, with the question visible, either
keeping every other vector or recomputing the later thoughts; the last two columns hide
the entry positions from the answer instead. In Llama the cost
is in first-result answers with the question hidden from the answer; \emph{No thoughts}
is the share of development-half problems a checkpoint still answers with all its
thoughts hidden from the answer; \N{c017.gsm.n_above_half} of the six solve more than half.

\paragraph{GPT-2.}
The smallest difference is zeros in \SimCodiG{},
\N{c144.svamp.hold.zeros.e} \ci{c144.svamp.hold.zeros.e}, where $S$ holds five of the six
indices. Replacing the other vectors also has a
cost: a control set costs up to \N{c144.svamp.hold.ctrlcost.max} points in
\SimCodiG{}, and only in \SimCocoG{} do all cost at most
\N{c146.svamp.hold.ctrlcost.max}. The difference also
depends on keeping the other vectors. When the thoughts after a replaced vector are
recomputed, zeros cost no more at $S$ than elsewhere in the two CODI checkpoints
(\N{c143.svamp.recompute.zeros.e} \ci{c143.svamp.recompute.zeros.e} and
\N{c144.svamp.recompute.zeros.e} \ci{c144.svamp.recompute.zeros.e} points), nor does
noise in \SimCodiG{}; the other replacements, and every one in the two Coconut
checkpoints, keep their difference.

\paragraph{Llama.}
In the Llama checkpoints we hid the question from the answer, so that the answer can
only report what the thoughts supply, and scored answers that give the recipient's
first result. Replacing the vectors at $S$ with the pool mean lowers such answers by
\N{c141.svamp.codi.mean.e.min} to \N{c141.svamp.codi.mean.e.max} points more than the
same mean at control indices, in all five CODI-style checkpoints. The mean is not an
empty vector, though: it brings a number of its own, and with it \SimEight{} answers
\N{c141.svamp.simcot8b.mean.modal.value} for \kofn{c141.svamp.simcot8b.mean.modal}
recipients. In \CodiZ{} and \SimOne{} its cost rests on index~$0$: the mean lowers first-result
answers by \N{c141.svamp.zene1b.mean.drop} and \N{c141.svamp.simcot1b.mean.drop} points
at $S$, and by $\N{c141.svamp.zene1b.mean.no0.drop}$ and
\N{c141.svamp.simcot1b.mean.no0.drop} at $S$ without index~$0$. Noise
and zeros bring no number. Noise at $S$ costs more than at the control indices in
\N{c141.svamp.codi.noise.e.above.n} of the five checkpoints, by
\N{c141.svamp.codi.noise.e.above.min} to \N{c141.svamp.codi.noise.e.above.max} points
(\SimThree{}: $\N{c141.svamp.codi.noise.e.rest.min}$). Zeros do so in
\N{c141.svamp.codi.zeros.e.above.n}, \SimThree{} and \SimEight{}, by
\N{c141.svamp.codi.zeros.e.above.min} and \N{c141.svamp.codi.zeros.e.above.max} points;
in the other three the difference is $\N{c141.svamp.codi.zeros.e.rest.min}$ to
\N{c141.svamp.codi.zeros.e.rest.max}. A likely reason for the small effect of zeros is
that the thoughts after a replaced vector are recomputed with the question in view, and
can compute the value again.

\paragraph{Two redundant carriers.}
To close that route we hid the question from the thoughts as well and kept every
vector that was not replaced. In \CodiC{}, where $S=\{1,4\}$, zeroing
$\xv{1}$ and $\xv{4}$ together then lowers first-result answers by
\N{c152.train.cd1b.pair.vs02} points \ci{c152.train.cd1b.pair.vs02} more than zeroing a
pair of control vectors, on \N{c152.train.cd1b.none.n} GSM8k-Aug training problems.
Zeroing either vector alone costs nothing ($\N{c152.train.cd1b.x1.cost}$ and
$\N{c152.train.cd1b.x4.cost}$ points). The two lens-read vectors each carry the first
result, and the answer needs one of them. We ran this pair test in three checkpoints
and found such a pair only here: in \SimThree{} and \SimEight{} no pair within $S$
shows the pattern at a comparable size.

\begin{table}[ht]
\caption{Replacing the vectors at $S$ in the GPT-2 checkpoints (SVAMP, question visible):
correct answers lost, in points, with the \N{setup.boot.level}\% interval beneath.}
\label{tab:necessity-gpt2}
\centering
\sbox0{\scriptsize%
\begin{tabular}{@{}lrrrrrrrrrrrr@{}}
\toprule
 & Problems & \multicolumn{3}{c}{Zeros} & \multicolumn{3}{c}{Pool mean} & \multicolumn{3}{c}{Noise} & \multicolumn{2}{c}{Entry pos.\ hidden} \\
\cmidrule(lr){3-5}\cmidrule(lr){6-8}\cmidrule(lr){9-11}\cmidrule(lr){12-13}
 &  & $S$ & Ctrl & Diff. & $S$ & Ctrl & Diff. & $S$ & Ctrl & Diff. & $S$ & Diff. \\
\midrule
\multicolumn{13}{@{}l}{\emph{Other vectors kept}} \\
\CodiG{} & 105 & 72.4 & 27.6 & 44.8 & 87.6 & 17.1 & 70.5 & 84.8 & 30.2 & 54.6 & 80.0 & 59.0 \\
 &  & {\tiny[63.8, 80.0]} & {\tiny[19.0, 36.2]} & {\tiny[34.3, 54.3]} & {\tiny[81.0, 93.3]} & {\tiny[10.5, 24.8]} & {\tiny[61.0, 80.0]} & {\tiny[78.4, 90.8]} & {\tiny[21.9, 38.4]} & {\tiny[44.4, 64.1]} & {\tiny[72.4, 86.7]} & {\tiny[48.6, 68.6]} \\[1pt]
\SimCodiG{} & 103 & 70.9 & 56.3 & 14.6 & 85.4 & 27.5 & 57.9 & 76.1 & 51.1 & 24.9 & 46.6 & 2.6 \\
 &  & {\tiny[62.1, 79.6]} & {\tiny[47.9, 64.7]} & {\tiny[4.8, 24.6]} & {\tiny[78.6, 92.2]} & {\tiny[20.4, 35.3]} & {\tiny[49.2, 66.3]} & {\tiny[69.3, 82.5]} & {\tiny[43.7, 58.6]} & {\tiny[15.5, 34.3]} & {\tiny[36.9, 56.3]} & {\tiny[$-$7.8, 13.6]} \\[1pt]
\CocoG{} & 90 & 64.4 & 14.4 & 50.0 & 57.8 & 12.2 & 45.6 & 63.0 & 15.6 & 47.4 & 21.1 & 13.0 \\
 &  & {\tiny[54.4, 73.3]} & {\tiny[9.3, 20.0]} & {\tiny[39.6, 60.4]} & {\tiny[47.8, 67.8]} & {\tiny[8.5, 16.3]} & {\tiny[35.2, 55.2]} & {\tiny[54.1, 71.5]} & {\tiny[10.7, 20.7]} & {\tiny[38.1, 56.7]} & {\tiny[13.3, 30.0]} & {\tiny[5.9, 21.1]} \\[1pt]
\SimCocoG{} & 91 & 41.8 & 2.2 & 39.6 & 36.3 & 1.1 & 35.2 & 41.4 & 0.7 & 40.7 & 8.8 & 7.7 \\
 &  & {\tiny[31.9, 52.7]} & {\tiny[0.0, 5.5]} & {\tiny[29.7, 49.5]} & {\tiny[26.4, 46.2]} & {\tiny[0.0, 2.9]} & {\tiny[25.6, 45.1]} & {\tiny[32.2, 50.6]} & {\tiny[0.0, 2.2]} & {\tiny[31.5, 49.8]} & {\tiny[3.3, 15.4]} & {\tiny[2.2, 14.3]} \\[1pt]
\midrule
\multicolumn{13}{@{}l}{\emph{Later thoughts recomputed}} \\
\CodiG{} & 105 & 43.8 & 45.7 & $-$1.9 & 84.8 & 21.0 & 63.8 & 84.4 & 42.9 & 41.6 & -- & -- \\
 &  & {\tiny[34.3, 53.3]} & {\tiny[36.2, 55.2]} & {\tiny[$-$5.7, 1.9]} & {\tiny[77.1, 91.4]} & {\tiny[13.3, 29.5]} & {\tiny[53.3, 74.3]} & {\tiny[77.8, 90.5]} & {\tiny[33.7, 51.7]} & {\tiny[31.7, 52.1]} &  &  \\[1pt]
\SimCodiG{} & 103 & 63.1 & 59.5 & 3.6 & 64.1 & 18.8 & 45.3 & 84.5 & 86.4 & $-$1.9 & -- & -- \\
 &  & {\tiny[53.4, 71.8]} & {\tiny[51.8, 67.3]} & {\tiny[$-$5.8, 12.3]} & {\tiny[55.3, 72.8]} & {\tiny[12.0, 26.2]} & {\tiny[35.0, 55.3]} & {\tiny[78.0, 90.3]} & {\tiny[80.3, 91.6]} & {\tiny[$-$5.8, 1.9]} &  &  \\[1pt]
\CocoG{} & 90 & 75.6 & 23.0 & 52.6 & 85.6 & 12.2 & 73.3 & 84.8 & 17.8 & 67.0 & -- & -- \\
 &  & {\tiny[66.7, 83.3]} & {\tiny[16.3, 29.6]} & {\tiny[41.9, 62.6]} & {\tiny[77.8, 92.2]} & {\tiny[8.1, 16.3]} & {\tiny[64.4, 81.5]} & {\tiny[78.1, 90.7]} & {\tiny[11.9, 24.4]} & {\tiny[57.8, 75.9]} &  &  \\[1pt]
\SimCocoG{} & 91 & 40.7 & 2.9 & 37.7 & 82.4 & 0.7 & 81.7 & 83.2 & 2.9 & 80.2 & -- & -- \\
 &  & {\tiny[30.8, 50.5]} & {\tiny[0.0, 6.6]} & {\tiny[27.5, 48.4]} & {\tiny[73.6, 90.1]} & {\tiny[0.0, 2.2]} & {\tiny[72.9, 89.0]} & {\tiny[75.8, 89.4]} & {\tiny[0.4, 6.2]} & {\tiny[72.9, 87.2]} &  &  \\[1pt]
\bottomrule
\end{tabular}}%
\ifdim\wd0>\linewidth\resizebox{\linewidth}{!}{\usebox0}\else\usebox0\fi
\end{table}

\begin{table}[ht]
\caption{Replacing the vectors at $S$ in the Llama checkpoints (SVAMP, question hidden
from the answer): first-result answers lost, in points, with the
\N{setup.boot.level}\% interval beneath. \emph{No thoughts} and \emph{Unpatched} are
shares in percent. \CocoOne{} has no control index.}
\label{tab:necessity-llama}
\centering
\sbox0{\scriptsize%
\begin{tabular}{@{}lrrrrrrrrrrr@{}}
\toprule
 & No thoughts & Unpatched & \multicolumn{3}{c}{Zeros} & \multicolumn{3}{c}{Pool mean} & \multicolumn{3}{c}{Noise} \\
\cmidrule(lr){4-6}\cmidrule(lr){7-9}\cmidrule(lr){10-12}
 & (GD) & (SVAMP) & $S$ & Ctrl & Diff. & $S$ & Ctrl & Diff. & $S$ & Ctrl & Diff. \\
\midrule
\CodiZ{} & 71.6 & 62.3 & $-$5.4 & $-$6.9 & 1.5 & 13.1 & $-$3.8 & 16.9 & 14.4 & $-$1.5 & 15.9 \\
 & {\tiny[65.0, 78.1]} & {\tiny[53.8, 70.0]} & {\tiny[$-$10.8, $-$0.8]} & {\tiny[$-$12.3, $-$1.5]} & {\tiny[$-$2.3, 5.4]} & {\tiny[5.4, 20.8]} & {\tiny[$-$7.7, 0.0]} & {\tiny[10.0, 23.8]} & {\tiny[8.2, 20.3]} & {\tiny[$-$6.7, 3.3]} & {\tiny[10.3, 21.3]} \\[1pt]
\CodiC{} & 72.1 & 45.1 & 13.5 & 12.0 & 1.5 & 37.6 & $-$1.5 & 39.1 & 24.8 & 8.0 & 16.8 \\
 & {\tiny[65.3, 78.4]} & {\tiny[36.8, 53.4]} & {\tiny[4.5, 21.8]} & {\tiny[6.5, 18.3]} & {\tiny[$-$6.0, 8.8]} & {\tiny[29.3, 45.9]} & {\tiny[$-$5.0, 2.0]} & {\tiny[31.6, 46.9]} & {\tiny[17.8, 32.1]} & {\tiny[2.0, 14.0]} & {\tiny[11.5, 22.3]} \\[1pt]
\SimOne{} & 33.0 & 55.9 & 4.9 & 8.6 & $-$3.7 & 18.9 & 0.5 & 18.4 & 14.7 & 5.6 & 9.1 \\
 & {\tiny[26.5, 39.5]} & {\tiny[47.6, 64.3]} & {\tiny[$-$2.1, 11.9]} & {\tiny[1.9, 15.4]} & {\tiny[$-$8.2, 1.6]} & {\tiny[9.1, 28.7]} & {\tiny[$-$3.0, 3.5]} & {\tiny[8.9, 28.0]} & {\tiny[8.2, 21.5]} & {\tiny[0.2, 10.5]} & {\tiny[3.3, 15.2]} \\[1pt]
\SimThree{} & 60.7 & 63.1 & 47.1 & 38.2 & 8.9 & 38.9 & 3.2 & 35.7 & 59.9 & 61.4 & $-$1.5 \\
 & {\tiny[54.1, 67.3]} & {\tiny[55.4, 70.7]} & {\tiny[38.2, 55.4]} & {\tiny[29.9, 46.5]} & {\tiny[1.9, 15.9]} & {\tiny[30.6, 47.1]} & {\tiny[$-$1.3, 8.3]} & {\tiny[27.4, 43.9]} & {\tiny[52.4, 67.3]} & {\tiny[53.9, 69.0]} & {\tiny[$-$3.6, 0.2]} \\[1pt]
\SimEight{} & 69.8 & 32.1 & 9.9 & $-$8.6 & 18.5 & 31.5 & $-$0.6 & 32.1 & 13.2 & $-$13.0 & 26.1 \\
 & {\tiny[63.9, 75.6]} & {\tiny[24.7, 39.5]} & {\tiny[0.0, 19.8]} & {\tiny[$-$16.7, $-$0.6]} & {\tiny[9.9, 27.2]} & {\tiny[24.1, 38.9]} & {\tiny[$-$5.6, 4.3]} & {\tiny[24.7, 39.5]} & {\tiny[5.6, 20.6]} & {\tiny[$-$20.0, $-$6.4]} & {\tiny[19.3, 32.7]} \\[1pt]
\CocoOne{} & 86.8 & -- & -- & -- & -- & -- & -- & -- & -- & -- & -- \\
 & {\tiny[80.9, 92.1]} &  &  &  &  &  &  &  &  &  &  \\[1pt]
\bottomrule
\end{tabular}}%
\ifdim\wd0>\linewidth\resizebox{\linewidth}{!}{\usebox0}\else\usebox0\fi
\end{table}

\Cref{tab:necessity-pair} asks what in \CodiC{}'s pair $\xv{1},\xv{4}$ the answer needs,
on the \N{c154.train.cd1b.recipients} training problems of the pair test above, with
the question hidden from the thoughts and the answer and every other vector kept. Without
any change \pctci{c154.train.cd1b.none} of answers give the first result. Another
problem's vectors with the same first result keep it, and vectors with another first
result replace it: the answer gives the donor's first result in
\pct{c154.train.cd1b.diff.donorfirst} of those runs. Projecting the first result's token
row, or the lens's number rows, out of the fed-forward vectors $x$ or out of the states
$h$ costs about as little as projecting out random rows of the same size.

\begin{table}[ht]
\caption{What \CodiC{} needs in $\xv{1}$ and $\xv{4}$ (GSM8k-Aug training problems):
first-result answers lost against no change, in points, with the
\N{setup.boot.level}\% interval beneath.}
\label{tab:necessity-pair}
\centering
\sbox0{\scriptsize%
\begin{tabular}{@{}lr@{}}
\toprule
$\xv{1}$ and $\xv{4}$ replaced by & Lost (points) \\
\midrule
Zeros & 48.8 {\tiny[43.6, 54.0]} \\
Another problem, same first result & $-$6.1 {\tiny[$-$8.7, $-$3.5]} \\
Another problem, another first result & 69.1 {\tiny[64.7, 73.6]} \\
Another problem, no number read & 52.4 {\tiny[47.2, 58.0]} \\
Number's token row projected out of $x$ & $-$0.5 {\tiny[$-$1.3, 0.0]} \\
\quad random row of the same size & $-$0.2 {\tiny[$-$0.5, 0.0]} \\
Lens's number rows projected out of $x$ & $-$0.5 {\tiny[$-$1.3, 0.0]} \\
\quad random rows of the same size & $-$0.2 {\tiny[$-$0.5, 0.0]} \\
Number's token row projected out of $h$ & $-$0.8 {\tiny[$-$2.3, 0.8]} \\
\quad random row of the same size & $-$0.5 {\tiny[$-$1.6, 0.5]} \\
Lens's number rows projected out of $h$ & $-$1.8 {\tiny[$-$3.4, $-$0.5]} \\
\quad random rows of the same size & $-$0.3 {\tiny[$-$1.6, 0.9]} \\
\bottomrule
\end{tabular}}%
\ifdim\wd0>\linewidth\resizebox{\linewidth}{!}{\usebox0}\else\usebox0\fi
\end{table}

\section{The model's number: further results}\label{app:model-number}

\Cref{tab:model-number-same} gives, per checkpoint, the same-number donors of
\cref{sec:model-number} sorted by their own lens.
\Cref{tab:model-number-gpt2} gives the GPT-2 donors whose lens reads another number
than their annotated first result. Its upper block takes them from the transplants of
\cref{sec:carries}, whose target is built on the lens-read number, with the three seeds
of a recipe pooled; its lower block from the transplants whose donors were sorted by
their own lens. \Cref{tab:model-number-rank}
splits the latter donors of \SimCocoG{} by the lens rank of their annotated first result, and \cref{tab:model-number-entry} gives the swap at each Llama entry
position. \Cref{tab:model-number-unseen} gives, for the Llama checkpoints
on the two sets of unseen problems, the donors whose lens reads a number outside their
annotated chain and the same-number donors sorted by their own lens; the GPT-2 rows for the two sets are in the upper block of
\cref{tab:model-number-gpt2}.

We did not sort donors by a criterion that ignores the lens, such as their unpatched
answers. These tests therefore show that the lens predicts which donors move the
answer, not that it beats such a criterion.

\paragraph{Llama: same annotation, different lens reading.}
In each of the five CODI-style Llama checkpoints we paired \N{c148.recipients}
lens-selected recipients with same-number donors of two kinds, sorted by the donors'
own unpatched runs: \emph{agreeing} donors, whose lens reads the shared first result at
every index of $S$, and \emph{disagreeing} donors, whose lens reads something else at
some index (two-step GSM8k-Aug training problems, question visible; every recipient has
donors of both kinds, so common first results are over-represented). A transplant at
$S$ from an agreeing donor changes the answer in \pct{c148.reads.moved.min} to
\pct{c148.reads.moved.max} of pairs, and one from a disagreeing donor in
$+$\N{c148.delta.min} to $+$\N{c148.delta.max} points more
(\cref{fig:model-number}a, \cref{tab:model-number-same}); the two smallest differences
are $+$\N{c148.zene1b.delta} \ci{c148.zene1b.delta} in \CodiZ{} and
$+$\N{c148.simcot3b.delta} \ci{c148.simcot3b.delta} in \SimThree{}. Where a
disagreeing donor's lens reads another number at $S$, the answer is the recipient's
second step applied to that number in \pct{c148.number.l.min} to
\pct{c148.number.l.max} of pairs, which is \N{c148.movedshare.l.min} to
\pct{c148.movedshare.l.max} of the changed answers; the donor's own answer and the
target of another donor's lens-read number appear in at most
\pct{c148.number.donoranswer.max} and \pct{c148.number.chance.max}. Most pairs of
either kind keep the recipient's answer, so the result is about where the moved answers
go. The same-number control of \cref{sec:setup}, then, moves answers through donors
whose lens disagrees with their annotation.

\paragraph{Llama: same-number donors on unseen problems.}
The transplants of \cref{sec:carries} on DM include same-number donors of both kinds
(\cref{app:unseen}; \N{c018.dm.codi.sel.same.agree.n.min} to
\N{c018.dm.codi.sel.same.agree.n.max} pairs with agreeing donors per CODI-style
checkpoint). Agreeing donors change the answer in \pct{c018.dm.codi.sel.same.agree.min}
to \pct{c018.dm.codi.sel.same.agree.max} of pairs and disagreeing donors in
\pct{c018.dm.codi.sel.same.disagree.min} to \pct{c018.dm.codi.sel.same.disagree.max},
a difference of \N{c018.dm.codi.sel.same.split.min} to
\N{c018.dm.codi.sel.same.split.max} points whose lower interval ends are
\N{c018.dm.codi.sel.same.split.lo.min} to \N{c018.dm.codi.sel.same.split.lo.max}
(\cref{tab:model-number-unseen}). On AM a checkpoint has at most
\N{c018.am.codi.sel.same.agree.n.max} pairs with agreeing donors; its disagreeing
donors change \pct{c018.am.codi.sel.same.disagree.min} to
\pct{c018.am.codi.sel.same.disagree.max} of answers.

\paragraph{Llama: a lens-read number outside the annotated chain.}
On both sets we took as donors every correctly answered problem whose lens, at some
index of $S$, reads a number that its annotated chain never writes: not an operand, not
a step's result and not the answer. Each was paired with up to sixteen lens-selected
recipients outside its template group (question visible, transplant at $S$;
\N{c171.am.codi.donors.min} to \N{c171.am.codi.donors.max} donors per CODI-style
checkpoint on AM and \N{c171.dm.codi.donors.min} to \N{c171.dm.codi.donors.max} on
DM). The answer is the recipient's second step applied to that number in
\pct{c171.am.codi.lens.min} to \pct{c171.am.codi.lens.max} of pairs on AM and in
\pct{c171.dm.codi.lens.min} to \pct{c171.dm.codi.lens.max} on DM. It is the second
step applied to the donor's annotated first result in \pct{c171.am.codi.annot.min} to
\pct{c171.am.codi.annot.max} and in \pct{c171.dm.codi.annot.min} to
\pct{c171.dm.codi.annot.max}, and the target of another donor's number in at most
\pct{c171.dm.codi.chance.max}. On DM the lens-read number leads the annotated one by
\N{c171.dm.codi.lminusannot.min} to \N{c171.dm.codi.lminusannot.max} points, with an
interval above zero in four of the five checkpoints (\SimOne{}:
\N{c171.dm.simcot1b.lminusannot} \ci{c171.dm.simcot1b.lminusannot}); on AM the
smallest lower interval end is \N{c171.am.codi.lminusannot.lo.min} points. Of the answers
the transplant changes, \pct{c171.am.codi.moved.lens.min} to
\pct{c171.am.codi.moved.lens.max} on AM and \pct{c171.dm.codi.moved.lens.min} to
\pct{c171.dm.codi.moved.lens.max} on DM are that target, and the donor's own answer
appears in at most \pct{c171.dm.codi.donoranswer.max} of pairs. In \CocoOne{} the
target appears in \pct{c171.am.coconut1b.lens} and \pct{c171.dm.coconut1b.lens} of
pairs.

\paragraph{GPT-2: donors sorted by their own lens.}
\SimCocoG{} carries the first result in $\xv{1}$ (\cref{sec:carries}), with the
annotated first result as the donor's number. Split by the donor's own lens at
$\hv{1}$, adoption on the GSM8k-Aug held-out half is \pctci{c127.ho.reads.adopt} from
donors whose lens reads their annotated first result and \pctci{c127.ho.unread.adopt}
from the \N{c127.ho.unread.adopt.donors} whose lens does not; on MultiArith,
\pct{c127.ma.reads.adopt} and \pctci{c127.ma.unread.adopt}
(\N{c127.ma.unread.adopt.donors} donors). Where such a donor's lens
reads another number, the held-out answer applies the recipient's second step to that
number in \pctci{c127.ho.other.lens} of \N{c127.ho.other.lens.n} pairs and to the
annotated first result in \pct{c127.ho.other.chain}. On MultiArith the two are close,
\pct{c127.ma.other.lens} of \N{c127.ma.other.lens.n} pairs against
\pct{c127.ma.other.chain}, a difference of $+$\N{c127.ma.other.lensminuschain} points
\ci{c127.ma.other.lensminuschain}.

The lens rank of the annotated first result separates the two outcomes
(\cref{tab:model-number-rank}). Donors whose first result is outside the lens's top
five, and whose top-1 is another combination of the question's numbers, pass on the
lens-read number in \pctci{c130.ho.o.lens} of held-out pairs, \pct{c130.ma.o.lens} of
MultiArith pairs and \pct{c130.train.o.lens} of pairs with donors from GSM8k-Aug
training problems, and the annotated one in \pct{c130.ho.o.chain},
\pct{c130.ma.o.chain} and \pct{c130.train.o.chain}. For donors whose first result sits
at rank two to five the sets differ. The lens-read number is taken in
\pct{c130.ho.n.lens} of held-out pairs and \pct{c130.train.n.lens} with training
donors, against \pct{c130.ho.n.chain} and \pct{c130.train.n.chain} for the annotated
one; on MultiArith it is the annotated one that is taken, in \pct{c130.ma.n.chain} of
pairs against \pct{c130.ma.n.lens} (\N{c130.ma.n.chain.donors} donors). The top-1
readout thus names the number the answer takes when the annotated one is far down the
lens's ranking, and not always when it is just below the top.

\paragraph{GPT-2 on the two sets of unseen problems.}
On AM and DM the transplants of \cref{sec:carries} build the target on the donor's
lens-read number in all four public checkpoints, so their disagreeing donors show which
number is passed on (upper block of \cref{tab:model-number-gpt2}). On DM the answer is
the recipient's second step applied to the lens-read number in
\pct{gpt2.dm.sel.disagree.lens.min} to \pct{gpt2.dm.sel.disagree.lens.max} of pairs
and to the annotated first result in \pct{gpt2.dm.sel.disagree.annot.min} to
\pct{gpt2.dm.sel.disagree.annot.max}. On AM \SimCodiG{}, \CocoG{} and \SimCocoG{}
give \pct{c126.am.sel.disagree.lens} to \pct{c117.am.sel.disagree.lens} against at
most \pct{c015.am.sel.disagree.annot}; \CodiG{} has
\N{c002.am.sel.disagree.donors} such donors there. A same-number donor's lens
reads the recipient's first result on these sets, and the donor disagrees when its own
annotated first result is another number (\cref{app:unseen}). Such donors change
\pct{gpt2.dm.sel.same.disagree.moved.min} to
\pct{gpt2.dm.sel.same.disagree.moved.max} of answers on DM, against
\pct{gpt2.dm.sel.same.agree.moved.min} to \pct{gpt2.dm.sel.same.agree.moved.max} for
agreeing ones (\cref{app:carries}). The difference's interval excludes zero in the two
Coconut checkpoints and includes it in \CodiG{} and \SimCodiG{}, which have
\N{c002.dm.sel.same.disagree.moved.n} and \N{c117.dm.sel.same.disagree.moved.n} such
pairs. In these donors the top token is the recipient's own number, so what moves the
answer is content that the top token does not name; we did not identify it.

\paragraph{Coconut GPT-2: donors sorted by their own lens.}
The same split appears in \CocoG{} on the GSM8k-Aug development half: donors whose
lens reads their first result are adopted in \pct{c147.reads.adopt} of pairs, and the
others pass on their lens-read number in \pctci{c147.unread.lens} and their annotated
first result in \pct{c147.unread.chain}. Its three retrained seeds give
\pct{c158.unread.lens.min} to \pct{c158.unread.lens.max} for the lens-read number,
against \pct{c158.unread.chain.min} to \pct{c158.unread.chain.max} for the annotated
one and at most \pct{c158.unread.ctrl.max} after a control transplant of $\xv{3}$.

\paragraph{Single entry positions in Llama.}
In the four CODI-style Llama checkpoints of 1B and 3B we swapped a donor's keys and
values into one entry position, for donors whose lens reads at that position's input a
number outside their own annotated chain (GSM8k-Aug held-out half). With the question
and the other entry positions hidden, so that the answer can only report a number, the
answer gives the donor's
lens-read outside number in more pairs than without the swap at each of the
\N{c112.positions} entry positions, by \N{c112.all.d2out.min} to
\N{c112.all.d2out.max} points, from \N{c112.all.donors.min} to
\N{c112.all.donors.max} donors per position (\cref{tab:model-number-entry}). At the \N{c112.passing} positions with at least
\N{c112.mindonors} donors, one or more in each checkpoint, the lowest lower end is
\N{c112.d2out.lo.min} points, and a control position, run for
\N{c112.ctrl.positions} of them, gains at most \N{c112.ctrl.max}. The transfer is
bimodal by donor: at each of these positions \N{c112.donors.high.min} to
\N{c112.donors.high.max} donors transfer in at least four fifths of their pairs and
\N{c112.donors.low.min} to \N{c112.donors.low.max} in at most one fifth. The donors are
few and recur: \N{c112.outside.problems.shared} of their
\N{c112.outside.onestep.problems} problems serve in more than one checkpoint.

The lens's top-1 does not always name what such a swap passes on. At entry
position~$1$ of \SimThree{}, the lens of \N{c112.simcot3b.n1.unread.donors.chain} of
the \N{c112.simcot3b.n1.unread.first.donors} donors whose top-1 is not their first
result reads another number of their own chain. The swap still raises answers that
give the donor's first result by \N{c112.simcot3b.n1.unread.first} points
\ci{c112.simcot3b.n1.unread.first} over no swap: by
\N{c112.simcot3b.n1.unread.first.in5} where the lens ranks the first result in its top
five and by \N{c112.simcot3b.n1.unread.first.out5} where it does not.

\begin{figure}[ht]
\centering
\includegraphics[width=0.5\linewidth]{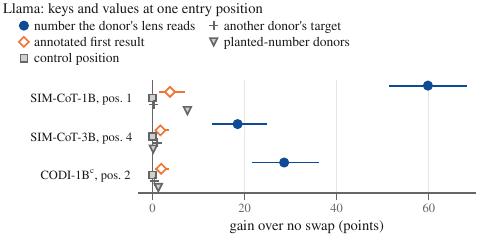}
\caption{Llama, MultiArith recipients and donors from GSM8k-Aug training problems,
question visible: a donor's keys and values
swapped in at one entry position (pos.), with the other entry positions hidden. Gain
over no swap, in points, in answers that apply the recipient's second step to the
number the donor's lens reads and to its annotated first result, and for three controls:
the same swap at a control position; the swapped answer scored on the target of another
donor of the same recipient; and planted-number donors, whose annotated first result is
the number another donor's lens reads while their own lens does not read it. Gray marks
are controls, shown without intervals; the other marks carry \N{setup.boot.level}\%
intervals.}
\label{fig:model-number-entry}
\end{figure}

With the question visible the answer computes with the number. For MultiArith
recipients and donors from GSM8k-Aug training problems, with the other entry positions
hidden (\cref{app:llama}), answers that apply the recipient's second step to the
lens-read outside number gain $+$\N{c114.simcot1b.n1.t2out} points
\ci{c114.simcot1b.n1.t2out} over no swap at entry position~$1$ of \SimOne{}
($+$\N{c114.simcot1b.n1q.t2out} with nothing hidden), $+$\N{c114.cd1b.n2.t2out}
\ci{c114.cd1b.n2.t2out} at position~$2$ of \CodiC{}, and
$+$\N{c114.simcot3b.n4.t2out} \ci{c114.simcot3b.n4.t2out} at position~$4$ of
\SimThree{} (\cref{fig:model-number-entry}). The same donors' annotated first result gains
\N{c114.annotated.min} to \N{c114.annotated.max} points, and the three controls of the
figure at most \N{c114.ctrl.max}, \N{c114.mismatch.max} and \N{c114.planted.max}. Here
too only some donors transfer: at the \SimThree{} position
\N{c114.simcot3b.n4.donors.never} of \N{c114.simcot3b.n4.kv.donors} never do.

A number outside the annotated chain is not a number the donor did not compute. At the
\N{c112.passing} positions of the question-hidden test, \kofn{c112.outside.onestep}
outside readings (\pctci{c112.outside.onestep}; a donor counted once per position) are
one arithmetic operation on two different numbers of the donor's own annotated chain,
against \pct{c112.outside.onestep.other} when tested against another such donor's
chain. Most of these readings, then, are values the donor could have computed in one
step by another route; the tests show which number the answer follows, not how the
donor arrived at it.

\begin{table}[ht]
\caption{Same-number donors by their own lens (CODI-style Llama checkpoints, GSM8k-Aug
training problems, question visible), in percent and points, with the
\N{setup.boot.level}\% interval beneath. \emph{Agreeing}, \emph{Disagreeing}: the share
of pairs whose answer changes. The last four columns are the pairs whose disagreeing
donor's lens reads another number at $S$: the share of answers that are the recipient's
second step applied to that number, the donor's own answer, and the target of another
donor's lens-read number.}
\label{tab:model-number-same}
\centering
\sbox0{\scriptsize%
\begin{tabular}{@{}lrrrrrrrrr@{}}
\toprule
 & Pairs (agr.) & Pairs (dis.) & Agreeing & Disagreeing & Difference & Pairs & Lens-read no. & Donor's answer & Another donor's \\
\midrule
\CodiZ{} & 496 & 490 & 1.0 & 4.5 & 3.5 & 130 & 7.7 & 0.0 & 0.0 \\
 &  &  & {\tiny[0.0, 3.1]} & {\tiny[1.7, 8.3]} & {\tiny[0.4, 7.3]} &  & {\tiny[1.1, 16.5]} & {\tiny[0.0, 0.0]} & {\tiny[0.0, 0.0]} \\[1pt]
\CodiC{} & 500 & 489 & 0.2 & 22.9 & 22.7 & 478 & 16.5 & 0.2 & 0.1 \\
 &  &  & {\tiny[0.0, 1.2]} & {\tiny[16.2, 30.4]} & {\tiny[16.0, 30.2]} &  & {\tiny[10.4, 23.1]} & {\tiny[0.0, 1.3]} & {\tiny[0.0, 0.4]} \\[1pt]
\SimOne{} & 497 & 493 & 0.2 & 9.7 & 9.5 & 311 & 8.4 & 1.0 & 0.0 \\
 &  &  & {\tiny[0.0, 1.2]} & {\tiny[5.2, 15.2]} & {\tiny[5.0, 15.2]} &  & {\tiny[3.4, 14.3]} & {\tiny[0.0, 3.5]} & {\tiny[0.0, 0.0]} \\[1pt]
\SimThree{} & 491 & 499 & 0.6 & 4.6 & 4.0 & 268 & 6.0 & 0.0 & 0.1 \\
 &  &  & {\tiny[0.0, 2.4]} & {\tiny[1.7, 8.7]} & {\tiny[0.9, 8.0]} &  & {\tiny[1.7, 11.8]} & {\tiny[0.0, 0.0]} & {\tiny[0.0, 0.5]} \\[1pt]
\SimEight{} & 497 & 485 & 0.4 & 23.7 & 23.3 & 372 & 22.0 & 0.3 & 0.1 \\
 &  &  & {\tiny[0.0, 1.6]} & {\tiny[16.2, 32.4]} & {\tiny[15.7, 32.0]} &  & {\tiny[13.9, 31.7]} & {\tiny[0.0, 1.6]} & {\tiny[0.0, 0.4]} \\[1pt]
\bottomrule
\end{tabular}}%
\ifdim\wd0>\linewidth\resizebox{\linewidth}{!}{\usebox0}\else\usebox0\fi
\end{table}

\begin{table}[ht]
\caption{Donors whose lens reads another number than their annotated first result
(GPT-2), in percent, with the \N{setup.boot.level}\% interval beside. \emph{Lens-read
no.}, \emph{Annotated no.}: answers that are the recipient's second step applied to the
donor's lens-read number, and to its annotated first result; the latter is scored on the
pairs where that target is a usable number different from the former. \emph{Control
index}: the lens-read number's target after a transplant at a control index. Data sets
as in \cref{tab:checkpoints}.}
\label{tab:model-number-gpt2}
\centering
\sbox0{\scriptsize%
\begin{tabular}{@{}lrrlrll@{}}
\toprule
 & Donors & Pairs & Lens-read no. & Pairs & Annotated no. & Control index \\
\midrule
\multicolumn{7}{@{}l}{\emph{Target built on the lens-read number (transplant at $S$ or of $\xv{1}$)}} \\
\CodiG{}, MA & 15 & 66 & 98.5 {\tiny[90.5, 100.0]} & 36 & 0.0 {\tiny[0.0, 0.0]} & -- \\
\quad seeds 1--3, MA & -- & 142 & 91.5 {\tiny[76.5, 100.0]} & 75 & 6.7 {\tiny[0.0, 23.4]} & -- \\
\CodiG{}, GH & 9 & 18 & 77.8 {\tiny[36.4, 100.0]} & 15 & 0.0 {\tiny[0.0, 0.0]} & -- \\
\CodiG{}, AM & 2 & 14 & 50.0 {\tiny[0.0, 100.0]} & 14 & 35.7 {\tiny[0.0, 100.0]} & -- \\
\CodiG{}, DM & 21 & 137 & 46.0 {\tiny[26.5, 65.4]} & 100 & 8.0 {\tiny[0.0, 19.3]} & -- \\
\SimCodiG{}, AM & 27 & 141 & 72.3 {\tiny[57.7, 86.4]} & 135 & 0.7 {\tiny[0.0, 4.1]} & -- \\
\SimCodiG{}, DM & 36 & 211 & 33.6 {\tiny[19.5, 51.4]} & 159 & 5.0 {\tiny[0.0, 12.6]} & -- \\
\CocoG{}, GH & 18 & 68 & 57.4 {\tiny[31.6, 82.5]} & 55 & 1.8 {\tiny[0.0, 10.3]} & -- \\
\quad seeds 1--3, GH & -- & 220 & 53.2 {\tiny[38.0, 68.0]} & 180 & 3.3 {\tiny[0.0, 9.1]} & -- \\
\CocoG{}, AM & 53 & 208 & 67.3 {\tiny[52.9, 80.4]} & 196 & 5.1 {\tiny[0.0, 13.6]} & -- \\
\CocoG{}, DM & 64 & 347 & 33.1 {\tiny[22.5, 45.5]} & 241 & 5.4 {\tiny[0.8, 11.8]} & -- \\
\SimCocoG{}, AM & 77 & 252 & 63.9 {\tiny[49.6, 78.2]} & 243 & 2.1 {\tiny[0.0, 7.7]} & -- \\
\SimCocoG{}, DM & 75 & 452 & 38.7 {\tiny[28.5, 50.1]} & 334 & 7.5 {\tiny[0.7, 17.2]} & -- \\
\midrule
\multicolumn{7}{@{}l}{\emph{Donors sorted by their own lens (transplant of $\xv{1}$)}} \\
\SimCocoG{}, GH & 18 & 49 & 57.1 {\tiny[29.4, 86.4]} & 49 & 6.1 {\tiny[0.0, 23.3]} & 0.0 {\tiny[0.0, 0.0]} \\
\SimCocoG{}, MA & 25 & 67 & 53.7 {\tiny[29.0, 80.8]} & 67 & 40.3 {\tiny[13.8, 66.7]} & 1.5 {\tiny[0.0, 8.2]} \\
\CocoG{}, GD & 28 & 113 & 55.8 {\tiny[39.0, 72.6]} & 95 & 5.3 {\tiny[0.0, 16.7]} & 0.0 {\tiny[0.0, 0.0]} \\
\quad seed 1, GD & 26 & 106 & 67.9 {\tiny[48.3, 84.6]} & 84 & 1.2 {\tiny[0.0, 6.2]} & 1.9 {\tiny[0.0, 8.3]} \\
\quad seed 2, GD & 30 & 85 & 52.9 {\tiny[33.0, 72.4]} & 76 & 3.9 {\tiny[0.0, 15.2]} & 0.0 {\tiny[0.0, 0.0]} \\
\quad seed 3, GD & 27 & 109 & 55.0 {\tiny[36.9, 72.9]} & 98 & 5.1 {\tiny[0.0, 16.9]} & 0.9 {\tiny[0.0, 4.9]} \\
\bottomrule
\end{tabular}}%
\ifdim\wd0>\linewidth\resizebox{\linewidth}{!}{\usebox0}\else\usebox0\fi
\end{table}

\begin{table}[ht]
\caption{Llama on the two sets of unseen problems (question visible, transplant at $S$,
lens-selected recipients), in percent and points, with the \N{setup.boot.level}\%
interval beneath. Left: donors whose lens reads at some index of $S$ a number outside
their annotated chain. \emph{Lens-read no.}, \emph{Annotated no.}: answers that are the
recipient's second step applied to that number, and to the donor's annotated first
result; \emph{Chance}: the target of another donor's number; \emph{Lens $-$ annot.}:
the difference of the first two on the pairs where both targets are usable. Right:
same-number donors by their own lens, with the number of pairs of each kind and the
share of pairs whose answer changes. A dash marks a checkpoint with no pair of that
kind.}
\label{tab:model-number-unseen}
\centering
\sbox0{\scriptsize%
\begin{tabular}{@{}lrrrrrrrrrrr@{}}
\toprule
 & \multicolumn{6}{c}{Donor's lens reads a number outside its annotated chain} & \multicolumn{5}{c}{Same-number donors, answer moved} \\
\cmidrule(lr){2-7}\cmidrule(l){8-12}
 & Donors & Pairs & Lens-read no. & Annotated no. & Chance & Lens $-$ annot. & Pairs (agr.) & Pairs (dis.) & Agreeing & Disagreeing & Difference \\
\midrule
\multicolumn{12}{@{}l}{\emph{ASDiv--MAWPS}} \\
\CodiZ{} & 56 & 896 & 53.2 & 2.9 & 0.2 & 50.4 & 6 & 38 & 0.0 & 26.3 & 26.3 \\
 &  &  & {\tiny[42.1, 64.7]} & {\tiny[0.4, 6.7]} & {\tiny[0.1, 0.4]} & {\tiny[38.0, 62.9]} &  &  & {\tiny[0.0, 0.0]} & {\tiny[4.5, 55.6]} & {\tiny[4.5, 54.8]} \\[1pt]
\CodiC{} & 57 & 912 & 60.9 & 2.9 & 0.2 & 57.7 & 14 & 59 & 0.0 & 33.9 & 33.9 \\
 &  &  & {\tiny[50.2, 72.2]} & {\tiny[0.0, 7.1]} & {\tiny[0.1, 0.4]} & {\tiny[45.5, 70.5]} &  &  & {\tiny[0.0, 0.0]} & {\tiny[12.5, 56.1]} & {\tiny[12.5, 55.7]} \\[1pt]
\SimOne{} & 44 & 704 & 75.1 & 2.0 & 0.1 & 73.2 & 6 & 42 & 0.0 & 33.3 & 33.3 \\
 &  &  & {\tiny[63.6, 86.1]} & {\tiny[0.0, 5.8]} & {\tiny[0.0, 0.2]} & {\tiny[60.7, 85.5]} &  &  & {\tiny[0.0, 0.0]} & {\tiny[8.7, 61.8]} & {\tiny[8.1, 60.9]} \\[1pt]
\SimThree{} & 65 & 1,039 & 49.4 & 1.8 & 0.1 & 47.4 & -- & 25 & -- & 16.0 & -- \\
 &  &  & {\tiny[37.8, 62.0]} & {\tiny[0.1, 4.5]} & {\tiny[0.1, 0.2]} & {\tiny[35.6, 60.6]} &  &  &  & {\tiny[0.0, 55.0]} &  \\[1pt]
\SimEight{} & 63 & 1,008 & 58.7 & 1.9 & 0.1 & 56.2 & 24 & 57 & 4.2 & 35.1 & 30.9 \\
 &  &  & {\tiny[46.9, 71.2]} & {\tiny[0.0, 5.4]} & {\tiny[0.0, 0.2]} & {\tiny[43.6, 70.0]} &  &  & {\tiny[0.0, 26.7]} & {\tiny[12.7, 63.3]} & {\tiny[0.7, 61.4]} \\[1pt]
\CocoOne{} & 35 & 560 & 1.2 & 0.6 & 0.2 & 0.8 & 58 & 46 & 5.2 & 8.7 & 3.5 \\
 &  &  & {\tiny[0.0, 3.3]} & {\tiny[0.0, 2.2]} & {\tiny[0.0, 0.6]} & {\tiny[$-$1.5, 3.4]} &  &  & {\tiny[0.0, 18.4]} & {\tiny[0.0, 29.0]} & {\tiny[$-$13.8, 25.5]} \\[1pt]
\midrule
\multicolumn{12}{@{}l}{\emph{DMath--MathQA}} \\
\CodiZ{} & 105 & 1,680 & 20.7 & 7.1 & 0.8 & 13.0 & 362 & 668 & 8.0 & 26.8 & 18.8 \\
 &  &  & {\tiny[14.4, 27.8]} & {\tiny[3.8, 10.6]} & {\tiny[0.5, 1.3]} & {\tiny[4.7, 22.0]} &  &  & {\tiny[1.7, 16.4]} & {\tiny[18.6, 38.1]} & {\tiny[8.5, 31.0]} \\[1pt]
\CodiC{} & 120 & 1,920 & 25.5 & 12.7 & 1.0 & 12.2 & 840 & 769 & 1.9 & 34.7 & 32.8 \\
 &  &  & {\tiny[17.9, 33.0]} & {\tiny[6.9, 19.3]} & {\tiny[0.6, 1.5]} & {\tiny[0.3, 23.2]} &  &  & {\tiny[0.0, 4.5]} & {\tiny[24.9, 46.0]} & {\tiny[23.3, 44.4]} \\[1pt]
\SimOne{} & 100 & 1,600 & 27.9 & 15.1 & 0.5 & 11.3 & 430 & 533 & 8.1 & 34.0 & 25.8 \\
 &  &  & {\tiny[19.6, 37.2]} & {\tiny[7.3, 23.5]} & {\tiny[0.2, 0.7]} & {\tiny[$-$4.3, 27.0]} &  &  & {\tiny[1.8, 12.6]} & {\tiny[21.4, 45.4]} & {\tiny[14.9, 37.8]} \\[1pt]
\SimThree{} & 123 & 1,968 & 20.0 & 3.0 & 0.4 & 15.8 & 342 & 869 & 0.3 & 11.2 & 10.9 \\
 &  &  & {\tiny[13.9, 26.8]} & {\tiny[1.3, 5.3]} & {\tiny[0.2, 0.8]} & {\tiny[9.4, 22.9]} &  &  & {\tiny[0.0, 2.4]} & {\tiny[5.6, 18.1]} & {\tiny[4.8, 17.8]} \\[1pt]
\SimEight{} & 133 & 2,128 & 30.5 & 11.4 & 0.7 & 18.9 & 1,230 & 1,427 & 2.7 & 38.9 & 36.2 \\
 &  &  & {\tiny[23.4, 38.6]} & {\tiny[5.9, 17.2]} & {\tiny[0.4, 1.2]} & {\tiny[9.2, 30.4]} &  &  & {\tiny[0.7, 7.1]} & {\tiny[30.9, 46.7]} & {\tiny[27.7, 43.7]} \\[1pt]
\CocoOne{} & 83 & 1,328 & 3.0 & 1.0 & 0.6 & 2.0 & 542 & 312 & 5.7 & 20.5 & 14.8 \\
 &  &  & {\tiny[0.9, 5.3]} & {\tiny[0.1, 2.2]} & {\tiny[0.2, 1.1]} & {\tiny[$-$0.2, 4.4]} &  &  & {\tiny[2.0, 10.8]} & {\tiny[9.4, 32.5]} & {\tiny[2.8, 26.6]} \\[1pt]
\bottomrule
\end{tabular}}%
\ifdim\wd0>\linewidth\resizebox{\linewidth}{!}{\usebox0}\else\usebox0\fi
\end{table}

\begin{table}[ht]
\caption{\SimCocoG{}: donors whose lens top-1 at index~$1$ is another combination of the
question's numbers, by the lens rank of their annotated first result, in percent, with
the \N{setup.boot.level}\% interval beside. Columns as in \cref{tab:model-number-gpt2}.}
\label{tab:model-number-rank}
\centering
\sbox0{\scriptsize%
\begin{tabular}{@{}lrrlrl@{}}
\toprule
Annotated first result & Donors & Pairs & Lens-read no. & Pairs & Annotated no. \\
\midrule
\multicolumn{6}{@{}l}{\emph{GSM8k-Aug, held-out half}} \\
outside the top five & 11 & 105 & 72.4 {\tiny[51.9, 90.9]} & 105 & 0.0 {\tiny[0.0, 0.0]} \\
at rank two to five & 7 & 72 & 48.6 {\tiny[20.0, 76.9]} & 72 & 6.9 {\tiny[0.0, 24.1]} \\
\midrule
\multicolumn{6}{@{}l}{\emph{MultiArith}} \\
outside the top five & 16 & 37 & 91.9 {\tiny[72.4, 100.0]} & 63 & 0.0 {\tiny[0.0, 0.0]} \\
at rank two to five & 9 & 30 & 6.7 {\tiny[0.0, 31.8]} & 40 & 77.5 {\tiny[44.4, 100.0]} \\
\midrule
\multicolumn{6}{@{}l}{\emph{GSM8k-Aug, training problems}} \\
outside the top five & 33 & 323 & 65.3 {\tiny[52.4, 77.5]} & 323 & 0.3 {\tiny[0.0, 1.8]} \\
at rank two to five & 29 & 309 & 43.0 {\tiny[27.0, 59.7]} & 309 & 10.0 {\tiny[3.5, 18.6]} \\
\bottomrule
\end{tabular}}%
\ifdim\wd0>\linewidth\resizebox{\linewidth}{!}{\usebox0}\else\usebox0\fi
\end{table}

\begin{table}[ht]
\caption{The swap of keys and values at one Llama entry position (GSM8k-Aug held-out
half; question and other entry positions hidden from the answer), in percent and points,
with the \N{setup.boot.level}\% interval beside. \emph{No swap}, \emph{Swap}: answers
that give the target; \emph{Gain}: their difference; \emph{Control gain}: the gain from
the same swap at a control position, where one was run. The last two columns count the
donors that transfer in at least four fifths and in at most one fifth of their pairs.}
\label{tab:model-number-entry}
\centering
\sbox0{\scriptsize%
\begin{tabular}{@{}lrrrllllrr@{}}
\toprule
Checkpoint & Pos. & Donors & Pairs & No swap & Swap & Gain & Control gain & Donors $\geq 4/5$ & Donors $\leq 1/5$ \\
\midrule
\multicolumn{10}{@{}l}{\emph{Target: the lens-read number outside the donor's chain}} \\
\SimOne{} & 1 & 16 & 447 & 0.0 {\tiny[0.0, 0.0]} & 57.7 {\tiny[36.2, 75.2]} & 57.7 {\tiny[36.2, 75.2]} & 0.0 {\tiny[0.0, 0.0]} & 6 & 6 \\
\SimOne{} & 3 & 11 & 343 & 0.9 {\tiny[0.0, 3.3]} & 54.8 {\tiny[32.5, 79.2]} & 53.9 {\tiny[31.8, 77.8]} & -- & 4 & 2 \\
\CodiZ{} & 2 & 12 & 343 & 0.3 {\tiny[0.0, 1.8]} & 60.6 {\tiny[35.5, 83.3]} & 60.3 {\tiny[35.5, 83.2]} & 0.6 {\tiny[$-$1.3, 4.1]} & 7 & 3 \\
\CodiZ{} & 5 & 14 & 327 & 0.0 {\tiny[0.0, 0.0]} & 49.5 {\tiny[24.2, 75.7]} & 49.5 {\tiny[24.2, 75.7]} & 0.0 {\tiny[0.0, 0.0]} & 6 & 6 \\
\CodiZ{} & 6 & 8 & 201 & 0.0 {\tiny[0.0, 0.0]} & 61.7 {\tiny[29.4, 91.6]} & 61.7 {\tiny[29.4, 91.6]} & 0.0 {\tiny[0.0, 0.0]} & 4 & 2 \\
\SimThree{} & 4 & 11 & 347 & 0.6 {\tiny[0.0, 2.2]} & 48.1 {\tiny[25.6, 71.0]} & 47.6 {\tiny[25.6, 70.0]} & -- & 2 & 4 \\
\SimThree{} & 6 & 16 & 473 & 0.8 {\tiny[0.0, 2.8]} & 44.8 {\tiny[24.3, 65.2]} & 44.0 {\tiny[23.7, 64.3]} & -- & 3 & 6 \\
\CodiC{} & 2 & 18 & 388 & 0.8 {\tiny[0.0, 3.0]} & 55.4 {\tiny[37.5, 72.7]} & 54.6 {\tiny[36.7, 72.0]} & 0.5 {\tiny[$-$1.0, 2.4]} & 6 & 3 \\
\CodiC{} & 5 & 22 & 520 & 1.0 {\tiny[0.0, 3.5]} & 49.8 {\tiny[33.6, 66.1]} & 48.8 {\tiny[33.1, 65.2]} & 1.7 {\tiny[0.2, 4.2]} & 5 & 6 \\
\midrule
\multicolumn{10}{@{}l}{\emph{Target: the donor's first result; donors whose lens top-1 is not it}} \\
\SimThree{} & 1 & 75 & 314 & 1.9 {\tiny[0.0, 5.5]} & 32.5 {\tiny[20.7, 46.2]} & 30.6 {\tiny[18.9, 43.9]} & -- & -- & -- \\
\bottomrule
\end{tabular}}%
\ifdim\wd0>\linewidth\resizebox{\linewidth}{!}{\usebox0}\else\usebox0\fi
\end{table}

\section{The lens's directions: further results}\label{app:directions}

\Cref{tab:directions} gives every arm of the lens-plane design of
\cref{sec:directions} in \CodiG{} and its three retrained seeds, on the lens-selected
pairs of MultiArith. The upper block changes the donor's vectors before the transplant:
whole, with the lens plane removed, with a random direction of the same size removed,
with the plane's component reflected, or with an unrelated pair's plane removed. Under
the reflection are its two controls, a random direction and an unrelated pair's lens
plane, each shifted as far as the reflection moves the vectors. The lower block keeps
the recipient's vectors and exchanges only their lens-plane component for the donor's,
or shifts them by a random direction of the same size; it also gives where the answers
go, and the share of pairs in which the lens reads the donor's number at all three
indices while the recipient's answer stands.
\Cref{tab:directions-embedding} gives the two tests on the lens-read token's embedding
in \CocoG{} and its seeds, and \cref{tab:directions-larger} the larger
shifts and the wider subspace in \CodiG{}. In the latter the
\emph{change of the fed-forward vectors} is the median of $\lVert x'-x\rVert/\lVert
x\rVert$ over pairs and indices, $x'$ being the vector after the removal.
\Cref{tab:directions-classmean} gives the four directions of the move along the
class-mean difference. \Cref{tab:directions-unseen} repeats the two
lens-plane tests on the two sets of unseen problems, in both recipes, and \cref{tab:directions-llama,tab:directions-llama-am}
give the tests of the lens's rows, the class means and the principal directions in
three Llama checkpoints.

In \CodiG{} the lens-plane exchange gives the target more often where the recipient's
second step is a division (\pct{c006.ma.authors.plane.adopt.div} against
\pct{c006.ma.authors.plane.adopt.nodiv}).

\paragraph{Further arms of the lens-plane tests.}
In \CodiG{} on MultiArith: removing an unrelated pair's lens plane at
the same size leaves \pct{c007.ma.authors.unrelated.adopt}, so the pair's own plane
costs $\N{c007.ma.authors.removed.minus.unrelated}$ points
\ci{c007.ma.authors.removed.minus.unrelated} more. The component is still used:
reflecting it leaves \pct{c007.ma.authors.reflected.adopt}. After the reflection, a random direction and an
unrelated pair's lens plane, each moved as far as the reflection moves the vectors,
leave \pct{c007.ma.authors.randrefl.adopt} and \pct{c007.ma.authors.unrelrefl.adopt},
so a good part of the reflection's cost comes with any shift of this size among
number-token directions. When only the lens-plane component is exchanged, the answer
changes in \pct{c006.ma.authors.plane.changed}: it gives the own-step target in
\pctci{c006.ma.authors.plane.adopt} and another number in
\pct{c006.ma.authors.plane.other}, and in \pct{c006.ma.authors.plane.readskept} of
pairs the lens reads the donor's number while the recipient's answer stands. A random
direction exchanged at the same size leaves \pct{c006.ma.authors.randshift.kept} of
answers unchanged. On MultiArith the exchange was
not run along an unrelated pair's plane, so the answers it moves to another number may
follow any edit of that size among number-token directions. In the larger-shift test (development half), a shift of three times the smallest
length that exchanges the two logits, along two other numbers' rows, brings the answer to its own target in \pct{c008.gd.unrelated.x3.own}.

\paragraph{Larger edits.}
Larger edits along the lens's directions do move the answer. In \CodiG{}, on the
development half of GSM8k-Aug, the smallest shift of the recipient's states along the two
numbers' rows that swaps their logits gives the target in \pct{c008.gd.shift.x1.adopt}
of pairs, but shifts two to six times as large give it in \pct{c008.gd.shift.adopt.min}
to \pct{c008.gd.shift.adopt.max}, against at most \pct{c008.gd.random.adopt.max} along a
random direction (\cref{tab:directions-larger}). These edits show that the answer can be
driven along the lens's directions, not that the model holds the number there in an
ordinary run.

\paragraph{The lens plane on the two sets of unseen problems.}
\Cref{tab:directions-unseen} gives the two lens-plane tests on the pairs of
\cref{app:carries}: \CodiG{} on AM and DM, \SimCodiG{} at its own $S$ on AM. Removing
the plane from the donor's vectors costs \N{c007.dm.authors.drop} to
\N{c007.am.authors.drop} points, \N{c007.dm.authors.drop.beyond} to
\N{c007.am.authors.drop.beyond} more than removing random directions of the same size.
The exchanged component gives the target in \pct{c006.am.simcot.plane.adopt} to
\pct{c006.am.authors.plane.adopt} of pairs, at most \pct{c006.dm.authors.plane.ratio}
of the whole vectors' rate, while the lens reads the donor's number in
\pct{c006.am.simcot.plane.reads} to \pct{c006.am.authors.plane.reads}.

\paragraph{Coconut GPT-2: the lens plane at $\xv{1}$.}
In the Coconut recipe the same two tests are run on $\xv{1}$: \CocoG{} on AM and DM,
\SimCocoG{} on AM. The exchanged component gives the target in
\pct{c170.dm.coco.plane.adopt} to \pct{c170.am.simcoco.plane.adopt} of pairs, which is
\pct{c170.dm.coco.plane.ratio} to \pct{c170.am.simcoco.plane.ratio} of the whole
vector's rate, and the recipient's own answer stands in \pct{c170.am.coco.plane.kept}
to \pct{c170.dm.coco.plane.kept}. Removing the plane from the donor's $\xv{1}$ costs
\N{c170.am.simcoco.drop} to \N{c170.am.coco.drop} points,
\N{c170.am.simcoco.drop.beyond} to \N{c170.am.coco.drop.beyond} more than removing
random directions of the same size (\cref{tab:directions-unseen}). On DM, in \CocoG{},
the exchange gives the target in \pctci{c170.dm.coco.plane.adopt} of pairs and the
removal costs \N{c170.dm.coco.drop} points \ci{c170.dm.coco.drop}. So here the lens
plane carries about half of what the whole vector carries, and the donor's number
depends on it in part.

The test cannot say that this is the lens's direction as such. Coconut feeds $\hv{k}$
forward unchanged, and GPT-2 uses one matrix as unembedding and as input embedding. The
lens plane is therefore also the plane spanned by the two number tokens' input
embeddings, and the exchange adds a scaled difference of those embeddings to the next
position's input. The lens-read token's embedding alone, scaled to the norm of
$\xv{1}$ and fed in its place, already gives the target in \pctci{c015.gsm.sel.embed}
of held-out pairs, against \pct{c015.gsm.sel.adopt} for the donor's own $\xv{1}$
(\cref{tab:directions-embedding}). A number written along
the lens's rows and an input that the next position reads as a token are the same edit
in this recipe. In CODI, where a learned projection lies between $\hv{k}$ and $\xv{k}$, the
two are different edits; we did not establish what makes the recipes differ in this
test. Removing only the donor's component along its lens-read token's embedding costs at
most \N{c015.four.gsm.sel.embedremoved.drop.max} points on the GSM8k-Aug held-out half
(\cref{tab:directions-embedding}); that removal takes out one direction, the plane's
removal takes out what separates the two numbers, and the two were run on different
sets.

\paragraph{Llama: rows, class means and principal directions.}
\Cref{tab:directions-llama,tab:directions-llama-am} give three tests in \CodiC{},
\SimOne{} and \SimThree{},
all at $S$ with the question hidden from the thoughts and from the answer and every
other vector kept as in the recipient's own run, so that the answer depends on the
vectors at $S$ (\cref{app:necessity}). The outcome is the first result that the answer
gives.

\emph{Rows projected out of the recipient's vectors} (DM,
\N{c172.dm.simcot1b.recipients} to \N{c172.dm.simcot3b.recipients} recipients).
Projecting the first result's unembedding row out of the fed-forward vectors $\xv{k}$
changes \pct{c172.dm.three.proj.change.min} to \pct{c172.dm.three.proj.change.max} of
answers, and projecting out the number rows among the lens's top ten tokens changes
\pct{c172.dm.three.projtop.change.min} to \pct{c172.dm.three.projtop.change.max}.
Neither differs from random rows of the same size by an amount whose interval excludes
zero, and zeros at $S$ change \pct{c172.dm.simcot3b.zeros.change} to
\pct{c172.dm.simcot1b.zeros.change} of answers. The projection is a small edit, since
these rows hold little of each vector: it shows that the answer does not depend on that
part of the fed-forward vectors, not that a larger edit along the rows would leave it.
Projected out of the hidden states
$\hv{k}$, before CODI's projection, the first result's row changes
\pct{c172.dm.three.hproj.change.min} to \pct{c172.dm.three.hproj.change.max} of
answers. That is \N{c172.dm.cd1b.hproj.delta} \ci{c172.dm.cd1b.hproj.delta} points
more than random rows that change $\xv{k}$ as much in \CodiC{},
\N{c172.dm.simcot1b.hproj.delta} \ci{c172.dm.simcot1b.hproj.delta} in \SimOne{} and
\N{c172.dm.simcot3b.hproj.delta} \ci{c172.dm.simcot3b.hproj.delta} in \SimThree{}: in
the two 1B checkpoints the answer depends on that row of the hidden state, by a few
points. Among the recipients that give their first result under these conditions, it
costs that result in \N{c172.dm.three.hproj.excess.min} to
\N{c172.dm.three.hproj.excess.max} points more of them than the random rows do. On AM
the same projections out of $\xv{k}$ change at most \pct{c172.am.simcot1b.projtop.change}
of answers (\cref{tab:directions-llama-am}).

\emph{Part of the donor's vectors swapped in} (DM, \N{c172.dm.simcot1b.pairs} to
\N{c172.dm.simcot3b.pairs} pairs). The class-mean subspace of a checkpoint is spanned
by the mean vectors, at each index of $S$, of the GSM8k-Aug training problems that
share a first result. The donor's component in it, put into the recipient's vectors,
gives the donor's first result in \pct{c172.dm.three.classmean.min} to
\pct{c172.dm.three.classmean.max} of pairs, which is \pct{c172.dm.three.share.min} to
\pct{c172.dm.three.share.max} of the rate of the donor's whole vectors. Its component
in as many principal directions of the same training vectors carries
\pct{c172.dm.simcot3b.principal.share} to \pct{c172.dm.cd1b.principal.share} of that
rate; a random subspace of that rank and the number tokens' rows carry next to nothing.
At full rank, then, the class means are not special: the number rides on the vectors'
main directions of variation, which hold little of $\xv{k}$ along the lens's rows.

\emph{The top class-mean directions.} At low rank the class means do better than the
principal directions. We compare the donor's component in the top eight or sixteen
class-mean directions with its component in as many principal directions, and in a
random span of that rank drawn without labels to hold as much of the training vectors'
variance, each rescaled to move the vectors as far as the class-mean component does. On
DM the class-mean directions give the donor's first result in
\N{c190.dm.three.j8.dp.min} to \N{c190.dm.three.j8.dp.max} points more pairs than the
principal directions at eight directions and \N{c190.dm.three.j16.dp.min} to
\N{c190.dm.three.j16.dp.max} at sixteen, and in \N{c190.dm.three.j8.de.min} to
\N{c190.dm.three.j8.de.max} and \N{c190.dm.three.j16.de.min} to
\N{c190.dm.three.j16.de.max} points more than the random span; the smallest lower
interval end of the four comparisons is \N{c190.dm.three.j16.dp.lo.min} points. On
GSM8k-Aug training problems the class-mean directions lead at eight directions in all
three checkpoints and at sixteen in the two SIM-CoT checkpoints
(\cref{tab:directions-llama-am}).

\emph{The line between two class means.} In \SimThree{} on DM we also set one
coordinate of the donor's hidden states at $S$: the one along the line through the
class means of the donor's and the recipient's first results. Moved from the
midpoint of the two class means to the point equally far past the donor's, the answers
that give the donor's first result rise by \N{c192.dm.simcot3b.rise} points
\ci{c192.dm.simcot3b.rise} more than under a move that changes $\xv{k}$ as much within
the rest of the class-mean subspace, and the answers that give the recipient's fall by
\N{c192.dm.simcot3b.fall} points \ci{c192.dm.simcot3b.fall} more
(\N{c192.dm.simcot3b.covered} of \N{c192.dm.simcot3b.pairs} pairs, those for which
such a control move exists). With the coordinate at the recipient's class mean the
answer gives the recipient's first result in \pct{c192.dm.simcot3b.at.recipient.recipient}
of pairs and the donor's in \pct{c192.dm.simcot3b.at.recipient.donor}; at the donor's
class mean, \pct{c192.dm.simcot3b.at.donor.recipient} and
\pct{c192.dm.simcot3b.at.donor.donor}. In \CodiC{} and \SimOne{} such a control move
exists for fewer pairs (\N{c192.dm.cd1b.covered} of \N{c192.dm.cd1b.pairs} and
\N{c192.dm.simcot1b.covered} of \N{c192.dm.simcot1b.pairs}), on which the rise is
\N{c192.dm.cd1b.rise} \ci{c192.dm.cd1b.rise} and \N{c192.dm.simcot1b.rise}
\ci{c192.dm.simcot1b.rise} points.

\paragraph{A wider subspace.}
In \CodiG{}, on the development half of GSM8k-Aug, the donor's component in the top $64$ principal directions of the number tokens'
unembedding rows, put into the recipient's states, gives the target in
\pct{c010.gd.unembed.k64.adopt} of \N{c010.gd.pairs} pairs, against
\pct{c010.gd.random.k64.adopt} for a random subspace of that dimension and
\pct{c010.gd.whole.adopt} for the donor's whole vectors. Setting that component of the
donor's states to the pool mean leaves \pct{c010.gd.unembed.k64.removed}, about as much
as a random subspace whose removal moves the fed-forward vectors as far
(\pct{c010.gd.random.k384.removed}).

\paragraph{The class-mean direction.}
The lens also supplies a description that carries the number at its own size: not its
unembedding rows, but the mean vector of the problems in which it reads a given number.
The \emph{class mean} $c_n$ of a number $n$ at an index is the mean of $\xv{k}$ over the
other correctly answered problems whose lens reads $n$ there. In \CodiG{}, on the
GSM8k-Aug held-out half with lens-selected recipients, the class means of the donor's
number at $S$ give the own-step target in \pctci{c009.gsm.classmean.adopt} of the
\N{c009.gsm.classmean.adopt.n} pairs with a class of at least two problems at every
index, against \pct{c009.gsm.whole.adopt} for the donor's own vectors.
On these pairs the difference between two problems'
vectors points along the difference of their
numbers' class means (mean cosine \N{c012.gsm.cos.own}~\ci{c012.gsm.cos.own}; partly by
construction, since the lens defines the classes), and moving along that
direction moves the answer. In retrained seed~1, moving the recipient's vectors by
\N{c013.seed1.gsm.s.min} to \N{c013.seed1.gsm.s.max} of the class-mean difference gives
the target in \pct{c013.seed1.gsm.ray.adopt} of \N{c013.seed1.gsm.runs} runs, against
\pct{c013.seed1.gsm.random.adopt} for a random direction at the same position along the
line between the two problems' vectors and the same distance from it (difference
\N{c013.seed1.gsm.ray.minus.random} points \ci{c013.seed1.gsm.ray.minus.random}). A
mismatched class-mean direction and the point on the line do about as well as the
random direction, and \CodiG{} gives \pct{c013.gsm.ray.adopt} against
\pct{c013.gsm.random.adopt} (\cref{tab:directions-classmean}). The
classes are built from both halves of GSM8k-Aug, and the test does not separate a move
toward the donor's class mean from a move away from the recipient's.

\begin{table}[ht]
\caption{The lens plane (CODI GPT-2, MultiArith), in percent, with the
\N{setup.boot.level}\% interval beneath. \emph{Target}: the own-step target on the
donor's first result.}
\label{tab:directions}
\centering
\sbox0{\scriptsize%
\begin{tabular}{@{}lrrrr@{}}
\toprule
 & \CodiG{} & Seed 1 & Seed 2 & Seed 3 \\
\midrule
Pairs & 1,316 & 1,476 & 1,468 & 1,396 \\
\midrule
\multicolumn{5}{@{}l}{\emph{Donor's vectors}} \\
whole: target & 94.3 {\tiny[91.6, 96.7]} & 91.7 {\tiny[88.4, 94.2]} & 94.8 {\tiny[92.3, 96.7]} & 95.2 {\tiny[92.8, 97.3]} \\
lens plane removed: target & 89.5 {\tiny[85.6, 92.8]} & 86.9 {\tiny[83.1, 90.1]} & 89.2 {\tiny[85.7, 92.4]} & 89.2 {\tiny[85.7, 92.4]} \\
\quad drop from whole & 4.8 {\tiny[2.6, 7.6]} & 4.8 {\tiny[2.9, 7.1]} & 5.6 {\tiny[3.4, 8.1]} & 6.0 {\tiny[3.9, 8.5]} \\
\quad same answer as whole & 93.5 {\tiny[90.6, 96.0]} & 93.4 {\tiny[90.8, 95.5]} & 93.3 {\tiny[90.6, 95.8]} & 93.5 {\tiny[90.9, 95.7]} \\
\quad lens reads the donor's number & 0.2 {\tiny[0.0, 0.8]} & 2.6 {\tiny[1.2, 4.2]} & 4.2 {\tiny[2.5, 6.3]} & 2.1 {\tiny[0.9, 3.6]} \\
random direction removed: target & 94.0 {\tiny[91.2, 96.4]} & 90.8 {\tiny[87.5, 93.5]} & 94.5 {\tiny[92.0, 96.5]} & 94.3 {\tiny[91.7, 96.6]} \\
lens-plane component reflected: target & 43.1 {\tiny[38.1, 48.5]} & 44.4 {\tiny[39.4, 49.6]} & 41.9 {\tiny[37.0, 46.7]} & 48.2 {\tiny[42.9, 53.6]} \\
\quad random shift of the reflection's size: target & 88.8 {\tiny[85.5, 92.0]} & 85.0 {\tiny[81.5, 88.4]} & 88.3 {\tiny[85.1, 91.2]} & 85.7 {\tiny[82.5, 89.1]} \\
\quad unrelated pair's plane, same size: target & 64.5 {\tiny[59.6, 69.8]} & 58.7 {\tiny[54.2, 63.2]} & 60.4 {\tiny[55.8, 64.8]} & 62.3 {\tiny[57.9, 67.1]} \\
unrelated pair's plane removed: target & 91.8 {\tiny[88.8, 94.4]} & -- & -- & -- \\
\midrule
\multicolumn{5}{@{}l}{\emph{Recipient's vectors}} \\
lens-plane component exchanged: target & 13.8 {\tiny[10.5, 17.6]} & 12.1 {\tiny[9.0, 15.3]} & 12.8 {\tiny[9.7, 16.5]} & 11.0 {\tiny[7.9, 14.5]} \\
\quad chance target & 0.9 {\tiny[0.4, 1.6]} & 0.9 {\tiny[0.5, 1.5]} & 0.7 {\tiny[0.3, 1.2]} & 0.8 {\tiny[0.3, 1.4]} \\
\quad own answer kept & 55.2 {\tiny[50.1, 60.2]} & 58.5 {\tiny[53.7, 63.5]} & 56.5 {\tiny[51.3, 61.3]} & 62.0 {\tiny[57.0, 67.1]} \\
\quad another number & 30.9 {\tiny[26.3, 35.9]} & 29.4 {\tiny[25.0, 33.9]} & 30.7 {\tiny[25.9, 35.6]} & 27.0 {\tiny[22.6, 31.6]} \\
\quad lens reads the donor's number & 86.2 {\tiny[82.6, 89.4]} & 89.7 {\tiny[86.2, 92.7]} & 93.2 {\tiny[90.3, 95.5]} & 87.2 {\tiny[83.6, 90.4]} \\
\quad \quad and own answer kept & 49.1 {\tiny[44.0, 53.9]} & 53.0 {\tiny[47.8, 58.0]} & 53.8 {\tiny[48.6, 58.8]} & 54.4 {\tiny[49.1, 59.6]} \\
\quad second step a division & 26.0 {\tiny[18.7, 33.8]} & 19.7 {\tiny[13.8, 25.8]} & 22.5 {\tiny[16.2, 29.3]} & 20.6 {\tiny[14.4, 27.3]} \\
\quad second step not a division & 6.4 {\tiny[3.7, 9.7]} & 7.6 {\tiny[4.8, 10.9]} & 6.8 {\tiny[4.1, 10.2]} & 4.4 {\tiny[2.1, 7.4]} \\
random shift of that size: target & 0.0 {\tiny[0.0, 0.0]} & 0.0 {\tiny[0.0, 0.0]} & 0.1 {\tiny[0.0, 0.4]} & 0.4 {\tiny[0.0, 1.2]} \\
\quad own answer kept & 96.0 {\tiny[93.9, 97.7]} & 93.6 {\tiny[90.9, 95.8]} & 95.2 {\tiny[92.9, 97.0]} & 92.3 {\tiny[89.7, 94.7]} \\
\bottomrule
\end{tabular}}%
\ifdim\wd0>\linewidth\resizebox{\linewidth}{!}{\usebox0}\else\usebox0\fi
\end{table}

\begin{table}[ht]
\caption{The lens plane on the two sets of unseen problems (GPT-2, lens-selected pairs
of \cref{app:carries}), in percent and points, with the \N{setup.boot.level}\% interval
beneath. \emph{Target}: the own-step target on the donor's lens-read number. The CODI
checkpoints are edited at every index of $S$ and the Coconut checkpoints at index~$1$.
\emph{Lens reads the donor's number}: at every edited index after the exchange (in
\SimCodiG{}, at three or more of its five).}
\label{tab:directions-unseen}
\centering
\sbox0{\scriptsize%
\begin{tabular}{@{}lrrrrrr@{}}
\toprule
 & \multicolumn{3}{c}{CODI recipe} & \multicolumn{3}{c}{Coconut recipe} \\
\cmidrule(lr){2-4}\cmidrule(l){5-7}
 & \CodiG{}, AM & \CodiG{}, DM & \SimCodiG{}, AM & \CocoG{}, AM & \CocoG{}, DM & \SimCocoG{}, AM \\
\midrule
Pairs & 368 & 898 & 328 & 400 & 1,406 & 384 \\
Recipients & 46 & 114 & 41 & 50 & 178 & 48 \\
\midrule
\multicolumn{7}{@{}l}{\emph{Donor's vectors}} \\
whole: target & 89.7 & 69.3 & 69.5 & 71.2 & 52.2 & 64.8 \\
 & {\tiny[81.9, 96.2]} & {\tiny[61.8, 77.4]} & {\tiny[56.7, 80.7]} & {\tiny[58.5, 82.0]} & {\tiny[44.1, 60.4]} & {\tiny[51.5, 76.8]} \\[1pt]
lens plane removed: target & 78.8 & 62.7 & 60.7 & 49.8 & 37.1 & 50.5 \\
 & {\tiny[68.9, 88.0]} & {\tiny[54.1, 70.9]} & {\tiny[48.2, 71.8]} & {\tiny[38.6, 61.4]} & {\tiny[29.9, 44.9]} & {\tiny[38.0, 62.4]} \\[1pt]
\quad drop from whole & 10.9 & 6.6 & 8.8 & 21.5 & 15.1 & 14.3 \\
 & {\tiny[4.5, 18.2]} & {\tiny[2.5, 11.0]} & {\tiny[3.7, 15.2]} & {\tiny[13.7, 30.8]} & {\tiny[11.5, 19.2]} & {\tiny[8.1, 21.4]} \\[1pt]
random directions removed, same size: target & 88.9 & 68.5 & 67.4 & 70.2 & 51.9 & 64.6 \\
 & {\tiny[81.0, 95.5]} & {\tiny[60.9, 76.5]} & {\tiny[54.7, 78.6]} & {\tiny[58.0, 81.1]} & {\tiny[43.7, 60.0]} & {\tiny[51.1, 76.5]} \\[1pt]
\quad lens-plane removal's drop beyond it & 10.1 & 5.8 & 6.7 & 20.5 & 14.8 & 14.1 \\
 & {\tiny[4.2, 16.4]} & {\tiny[2.0, 10.1]} & {\tiny[1.7, 12.9]} & {\tiny[12.8, 29.4]} & {\tiny[11.1, 19.0]} & {\tiny[7.8, 20.8]} \\[1pt]
\midrule
\multicolumn{7}{@{}l}{\emph{Recipient's vectors}} \\
lens-plane component exchanged: target & 6.0 & 4.9 & 0.3 & 38.0 & 26.8 & 38.8 \\
 & {\tiny[2.2, 11.0]} & {\tiny[2.1, 8.9]} & {\tiny[0.0, 1.7]} & {\tiny[26.2, 50.7]} & {\tiny[19.8, 34.8]} & {\tiny[26.8, 51.6]} \\[1pt]
\quad as a share of the whole vectors' rate & 6.7 & 7.1 & 0.4 & 53.3 & 51.4 & 59.8 \\
 & {\tiny[2.5, 12.4]} & {\tiny[3.0, 12.4]} & {\tiny[0.0, 2.5]} & {\tiny[39.1, 67.9]} & {\tiny[40.5, 61.9]} & {\tiny[45.5, 74.9]} \\[1pt]
\quad own answer kept & 60.1 & 67.8 & 70.7 & 17.8 & 29.2 & 28.4 \\
 & {\tiny[46.7, 74.1]} & {\tiny[60.3, 75.2]} & {\tiny[57.8, 82.7]} & {\tiny[10.9, 25.1]} & {\tiny[22.4, 36.6]} & {\tiny[18.3, 39.1]} \\[1pt]
\quad lens reads the donor's number & 85.1 & 77.7 & 75.0 & 97.0 & 97.7 & 98.2 \\
 & {\tiny[75.9, 93.1]} & {\tiny[70.4, 85.3]} & {\tiny[64.1, 85.3]} & {\tiny[92.9, 99.7]} & {\tiny[95.7, 99.1]} & {\tiny[95.5, 100.0]} \\[1pt]
\bottomrule
\end{tabular}}%
\ifdim\wd0>\linewidth\resizebox{\linewidth}{!}{\usebox0}\else\usebox0\fi
\end{table}

\begin{table}[ht]
\caption{The lens-read token's embedding in place of $\xv{1}$, and $\xv{1}$ without its
component along that embedding (Coconut GPT-2, GSM8k-Aug held-out half, lens-selected
pairs), in percent and points, with the \N{setup.boot.level}\% interval beside.}
\label{tab:directions-embedding}
\centering
\sbox0{\scriptsize%
\begin{tabular}{@{}lrrrr@{}}
\toprule
 & \CocoG{} & Seed 1 & Seed 2 & Seed 3 \\
\midrule
Pairs & 369 & 383 & 343 & 350 \\
donor's $\xv{1}$: target & 69.6 {\tiny[59.1, 79.2]} & 64.8 {\tiny[53.7, 74.9]} & 62.7 {\tiny[50.3, 74.1]} & 68.3 {\tiny[57.9, 78.1]} \\
embedding of the donor's lens-read token: target & 68.0 {\tiny[57.7, 77.4]} & 66.3 {\tiny[56.0, 76.4]} & 59.8 {\tiny[47.7, 71.5]} & 60.3 {\tiny[50.0, 70.1]} \\
donor's $\xv{1}$ without its component along that embedding: target & 69.6 {\tiny[59.4, 79.2]} & 63.2 {\tiny[51.6, 73.8]} & 60.9 {\tiny[48.6, 72.8]} & 68.9 {\tiny[58.5, 78.5]} \\
\quad drop from the whole vector & 0.0 {\tiny[$-$3.4, 3.3]} & 1.6 {\tiny[$-$1.8, 5.0]} & 1.7 {\tiny[$-$1.1, 5.6]} & $-$0.6 {\tiny[$-$4.1, 2.2]} \\
\bottomrule
\end{tabular}}%
\ifdim\wd0>\linewidth\resizebox{\linewidth}{!}{\usebox0}\else\usebox0\fi
\end{table}

\begin{table}[ht]
\caption{Larger shifts along the lens's directions and a wider subspace of number-token
directions (CODI GPT-2, development half of GSM8k-Aug, pairs whose lens reads a number
in both problems), in percent, with the \N{setup.boot.level}\% interval beside.
\emph{Target}: the own-step target on the donor's number.}
\label{tab:directions-larger}
\centering
\sbox0{\scriptsize%
\begin{tabular}{@{}lrr@{}}
\toprule
 & Lens direction & Random direction \\
\midrule
\multicolumn{3}{@{}l}{\emph{Recipient's states shifted along the two numbers' unembedding rows (431 pairs): target}} \\
smallest shift that exchanges the two logits & 3.7 {\tiny[1.0, 7.4]} & 0.0 {\tiny[0.0, 0.0]} \\
\quad 2 times that shift & 69.1 {\tiny[59.0, 78.3]} & 0.0 {\tiny[0.0, 0.0]} \\
\quad 3 times that shift & 78.2 {\tiny[69.3, 85.9]} & 0.0 {\tiny[0.0, 0.0]} \\
\quad 4 times that shift & 80.3 {\tiny[72.2, 87.7]} & 0.0 {\tiny[0.0, 0.0]} \\
\quad 6 times that shift & 77.5 {\tiny[69.3, 85.2]} & 0.2 {\tiny[0.0, 1.5]} \\
\quad length of 3 times, along two other numbers' rows: that shift's target & 14.8 {\tiny[9.5, 21.0]} & -- \\
\midrule
\multicolumn{3}{@{}l}{\emph{Top-$k$ principal directions of the number tokens' unembedding rows (303 pairs; donor's whole vectors 80.2)}} \\
 & Number-token subspace & Random subspace \\
donor's component put into the recipient's states: target &  &  \\
\quad $k=32$ & 8.3 {\tiny[3.2, 14.7]} & 0.0 {\tiny[0.0, 0.0]} \\
\quad $k=64$ & 25.4 {\tiny[16.8, 36.1]} & 0.0 {\tiny[0.0, 0.0]} \\
\quad $k=128$ & 41.9 {\tiny[32.1, 52.5]} & 0.0 {\tiny[0.0, 0.0]} \\
\quad $k=256$ & 65.3 {\tiny[55.5, 74.9]} & 1.3 {\tiny[0.0, 4.5]} \\
\quad $k=384$ & 75.2 {\tiny[65.3, 84.5]} & 21.1 {\tiny[13.7, 29.4]} \\
\quad $k=512$ & 78.9 {\tiny[69.6, 87.2]} & 61.7 {\tiny[51.4, 72.0]} \\
donor's component set to the pool mean: target &  &  \\
\quad $k=32$ & 62.4 {\tiny[50.6, 73.5]} & 79.5 {\tiny[70.2, 87.9]} \\
\quad $k=64$ & 50.2 {\tiny[39.5, 61.6]} & 80.2 {\tiny[70.9, 88.6]} \\
\quad $k=128$ & 35.3 {\tiny[25.5, 46.8]} & 80.2 {\tiny[70.4, 88.6]} \\
\quad $k=256$ & 15.8 {\tiny[9.0, 24.3]} & 74.9 {\tiny[65.4, 84.1]} \\
\quad $k=384$ & 6.6 {\tiny[2.3, 12.6]} & 51.5 {\tiny[40.3, 62.7]} \\
\quad $k=512$ & 4.3 {\tiny[1.0, 9.2]} & 19.8 {\tiny[12.4, 28.6]} \\
donor's component set to the pool mean: change of the fed-forward vectors &  &  \\
\quad $k=32$ & 0.45 & 0.05 \\
\quad $k=64$ & 0.59 & 0.08 \\
\quad $k=128$ & 0.71 & 0.15 \\
\quad $k=256$ & 0.87 & 0.35 \\
\quad $k=384$ & 0.96 & 0.60 \\
\quad $k=512$ & 1.01 & 0.85 \\
\bottomrule
\end{tabular}}%
\ifdim\wd0>\linewidth\resizebox{\linewidth}{!}{\usebox0}\else\usebox0\fi
\end{table}

\begin{table}[ht]
\caption{Rows, class means and principal directions at $S$ in three Llama checkpoints
on the DMath--MathQA set (question hidden from the thoughts and the answer, every other
vector kept), in percent and points, with the \N{setup.boot.level}\% interval beside.
Upper block: the share of recipients whose answer changes, and of those that give their
first result the share that lose it, when rows are projected out of their own vectors.
Lower block: the share of pairs whose answer gives the donor's first result when part
of the donor's vectors is swapped in.}
\label{tab:directions-llama}
\centering
\sbox0{\scriptsize%
\begin{tabular}{@{}lrrr@{}}
\toprule
 & \CodiC{} & \SimOne{} & \SimThree{} \\
\midrule
\multicolumn{4}{@{}l}{\emph{DMath--MathQA: rows projected out of the recipient's vectors at $S$}} \\
Recipients & 447 & 433 & 590 \\
zeros at $S$: answer changed & 83.2 {\tiny[78.1, 87.4]} & 83.6 {\tiny[78.6, 88.0]} & 67.1 {\tiny[62.3, 70.8]} \\
first result's row out of $x$: answer changed & 3.1 {\tiny[1.6, 5.1]} & 1.6 {\tiny[0.5, 2.7]} & 1.2 {\tiny[0.4, 2.2]} \\
\quad random rows, same size & 2.3 {\tiny[1.0, 3.9]} & 0.9 {\tiny[0.4, 1.6]} & 0.9 {\tiny[0.4, 1.5]} \\
\quad difference & 0.8 {\tiny[$-$0.3, 2.3]} & 0.7 {\tiny[$-$0.2, 1.5]} & 0.3 {\tiny[$-$0.5, 1.3]} \\
lens's number rows out of $x$: answer changed & 3.4 {\tiny[1.7, 5.4]} & 2.8 {\tiny[1.2, 4.2]} & 1.5 {\tiny[0.7, 2.5]} \\
\quad difference from random rows & 1.2 {\tiny[$-$0.3, 3.1]} & 0.9 {\tiny[$-$0.4, 2.3]} & $-$0.1 {\tiny[$-$1.2, 1.0]} \\
first result's row out of $h$: answer changed & 13.9 {\tiny[10.2, 17.0]} & 10.6 {\tiny[7.3, 13.5]} & 4.8 {\tiny[3.1, 6.7]} \\
\quad random rows, same change of $x$ & 8.0 {\tiny[5.6, 10.1]} & 6.6 {\tiny[4.2, 8.9]} & 3.1 {\tiny[1.8, 4.4]} \\
\quad difference & 5.9 {\tiny[3.5, 8.2]} & 4.0 {\tiny[1.7, 6.3]} & 1.6 {\tiny[$-$0.2, 3.8]} \\
lens's number rows out of $h$: answer changed & 14.1 {\tiny[10.5, 17.4]} & 11.3 {\tiny[7.8, 15.4]} & 6.3 {\tiny[4.0, 9.1]} \\
\quad difference from random rows & 3.1 {\tiny[0.6, 5.5]} & 1.5 {\tiny[$-$1.4, 4.4]} & 1.1 {\tiny[$-$1.4, 4.3]} \\
Recipients that give their first result & 227 & 211 & 312 \\
first result's row out of $h$: first result lost & 11.9 {\tiny[7.4, 16.7]} & 7.6 {\tiny[3.6, 12.0]} & 3.2 {\tiny[1.4, 5.4]} \\
\quad beyond random rows & 7.3 {\tiny[4.0, 10.9]} & 4.1 {\tiny[1.4, 7.4]} & 1.9 {\tiny[$-$0.5, 4.1]} \\
lens's number rows out of $h$: first result lost & 10.1 {\tiny[5.2, 14.7]} & 5.7 {\tiny[2.5, 9.1]} & 1.9 {\tiny[0.7, 3.6]} \\
\quad beyond random rows & 4.1 {\tiny[0.3, 7.1]} & 1.4 {\tiny[$-$0.9, 3.9]} & 0.2 {\tiny[$-$2.4, 2.3]} \\
\midrule
\multicolumn{4}{@{}l}{\emph{DMath--MathQA: part of the donor's vectors swapped in at $S$}} \\
Pairs & 2,904 & 2,712 & 3,600 \\
donor's whole vectors: donor's first result & 72.7 {\tiny[66.5, 78.2]} & 77.6 {\tiny[70.9, 82.8]} & 60.2 {\tiny[52.5, 65.5]} \\
donor's part in the class-mean subspace & 70.6 {\tiny[64.1, 76.5]} & 71.2 {\tiny[64.8, 76.5]} & 52.9 {\tiny[45.2, 58.0]} \\
\quad share of the whole vectors' rate & 97.2 {\tiny[94.3, 99.8]} & 91.7 {\tiny[87.5, 96.4]} & 87.9 {\tiny[82.3, 91.9]} \\
donor's part in principal directions of that rank & 72.2 {\tiny[65.9, 78.0]} & 76.5 {\tiny[69.7, 82.1]} & 59.1 {\tiny[51.9, 64.2]} \\
\quad share of the whole vectors' rate & 99.4 {\tiny[97.9, 101.1]} & 98.6 {\tiny[95.8, 101.0]} & 98.3 {\tiny[96.6, 100.4]} \\
donor's part in a random subspace of that rank & 0.0 {\tiny[0.0, 0.0]} & 0.1 {\tiny[0.0, 0.6]} & 0.0 {\tiny[0.0, 0.0]} \\
donor's part along the number tokens' rows & 0.2 {\tiny[0.0, 0.6]} & 0.1 {\tiny[0.0, 0.4]} & 0.1 {\tiny[0.0, 0.4]} \\
Donor's part in the top 8 directions: donor's first result &  &  &  \\
\quad class-mean directions & 27.6 {\tiny[22.2, 34.3]} & 27.2 {\tiny[22.2, 33.0]} & 12.9 {\tiny[10.0, 15.8]} \\
\quad principal directions, same displacement & 21.0 {\tiny[16.4, 27.1]} & 12.3 {\tiny[9.3, 16.2]} & 4.8 {\tiny[3.4, 6.3]} \\
\quad energy-matched random span, same displacement & 18.7 {\tiny[14.6, 24.0]} & 5.1 {\tiny[3.8, 6.8]} & 3.6 {\tiny[2.6, 5.1]} \\
\quad class-mean minus principal & 6.6 {\tiny[4.2, 9.4]} & 14.8 {\tiny[11.2, 18.6]} & 8.1 {\tiny[5.8, 10.4]} \\
\quad class-mean minus energy-matched & 8.9 {\tiny[6.7, 11.7]} & 22.1 {\tiny[17.9, 27.0]} & 9.3 {\tiny[6.8, 11.5]} \\
Donor's part in the top 16 directions: donor's first result &  &  &  \\
\quad class-mean directions & 56.5 {\tiny[50.0, 63.3]} & 49.2 {\tiny[42.8, 54.7]} & 33.9 {\tiny[27.2, 38.9]} \\
\quad principal directions, same displacement & 49.8 {\tiny[43.5, 56.9]} & 37.7 {\tiny[31.6, 44.4]} & 21.9 {\tiny[16.6, 25.8]} \\
\quad energy-matched random span, same displacement & 47.1 {\tiny[40.9, 53.4]} & 21.3 {\tiny[17.3, 26.0]} & 12.0 {\tiny[9.1, 14.4]} \\
\quad class-mean minus principal & 6.7 {\tiny[3.4, 9.9]} & 11.5 {\tiny[6.8, 15.4]} & 12.0 {\tiny[8.8, 14.7]} \\
\quad class-mean minus energy-matched & 9.4 {\tiny[6.1, 13.3]} & 27.9 {\tiny[23.2, 31.7]} & 21.9 {\tiny[17.3, 25.4]} \\
\bottomrule
\end{tabular}}%
\ifdim\wd0>\linewidth\resizebox{\linewidth}{!}{\usebox0}\else\usebox0\fi
\end{table}

\begin{table}[ht]
\caption{The tests of \cref{tab:directions-llama} on the ASDiv--MAWPS set and, for the
top class-mean directions, on GSM8k-Aug training problems. Here the intervals resample
recipients and donors separately.}
\label{tab:directions-llama-am}
\centering
\sbox0{\scriptsize%
\begin{tabular}{@{}lrrr@{}}
\toprule
 & \CodiC{} & \SimOne{} & \SimThree{} \\
\midrule
\multicolumn{4}{@{}l}{\emph{ASDiv--MAWPS: rows projected out of the recipient's vectors at $S$}} \\
Recipients & 169 & 160 & 177 \\
zeros at $S$: answer changed & 75.1 {\tiny[68.6, 81.7]} & 78.1 {\tiny[71.2, 84.4]} & 74.6 {\tiny[67.8, 80.8]} \\
first result's row out of $x$: answer changed & 0.0 {\tiny[0.0, 0.0]} & 1.9 {\tiny[0.0, 4.4]} & 0.0 {\tiny[0.0, 0.0]} \\
\quad random rows, same size & 0.6 {\tiny[0.0, 1.6]} & 1.0 {\tiny[0.2, 2.3]} & 0.2 {\tiny[0.0, 0.6]} \\
\quad difference & $-$0.6 {\tiny[$-$1.6, 0.0]} & 0.8 {\tiny[$-$0.8, 2.9]} & $-$0.2 {\tiny[$-$0.6, 0.0]} \\
lens's number rows out of $x$: answer changed & 0.6 {\tiny[0.0, 1.8]} & 5.0 {\tiny[1.9, 8.8]} & 0.6 {\tiny[0.0, 1.7]} \\
\quad difference from random rows & $-$0.6 {\tiny[$-$2.2, 0.4]} & 3.3 {\tiny[0.6, 6.5]} & 0.4 {\tiny[$-$0.6, 1.7]} \\
first result's row out of $h$: answer changed & 7.1 {\tiny[3.5, 11.2]} & 5.6 {\tiny[2.5, 9.4]} & 5.7 {\tiny[2.3, 9.0]} \\
\quad random rows, same change of $x$ & 3.9 {\tiny[2.0, 6.3]} & 5.0 {\tiny[2.7, 7.7]} & 2.3 {\tiny[0.6, 4.3]} \\
\quad difference & 3.2 {\tiny[$-$0.8, 7.5]} & 0.6 {\tiny[$-$2.9, 4.2]} & 3.4 {\tiny[0.0, 7.2]} \\
lens's number rows out of $h$: answer changed & 7.1 {\tiny[3.5, 11.2]} & 8.1 {\tiny[4.4, 12.5]} & 10.7 {\tiny[6.2, 15.3]} \\
\quad difference from random rows & $-$0.2 {\tiny[$-$3.9, 3.4]} & 1.0 {\tiny[$-$2.5, 4.8]} & 5.1 {\tiny[$-$0.2, 10.4]} \\
\midrule
\multicolumn{4}{@{}l}{\emph{ASDiv--MAWPS: part of the donor's vectors swapped in at $S$}} \\
Pairs & 776 & 744 & 784 \\
donor's whole vectors: donor's first result & 88.7 {\tiny[80.6, 95.0]} & 85.9 {\tiny[76.7, 93.1]} & 70.7 {\tiny[57.5, 82.8]} \\
donor's part in the class-mean subspace & 86.5 & 76.8 & 55.5 \\
\quad share of the whole vectors' rate & 97.5 {\tiny[92.2, 102.3]} & 89.4 {\tiny[80.6, 97.3]} & 78.5 {\tiny[65.6, 90.4]} \\
donor's part in principal directions of that rank & 90.0 & 83.3 & 69.4 \\
\quad share of the whole vectors' rate & 101.4 {\tiny[100.0, 103.7]} & 97.0 {\tiny[91.7, 101.4]} & 98.2 {\tiny[94.6, 101.4]} \\
donor's part in a random subspace of that rank & 0.0 & 0.0 & 0.0 \\
donor's part along the number tokens' rows & 0.1 & 1.2 & 0.0 \\
\midrule
\multicolumn{4}{@{}l}{\emph{GSM8k-Aug training problems: part of the donor's vectors swapped in at $S$}} \\
Pairs & 3,200 & 3,200 & 3,200 \\
donor's whole vectors: donor's first result & 80.5 {\tiny[76.7, 83.8]} & 83.3 {\tiny[79.8, 86.2]} & 51.0 {\tiny[46.7, 55.0]} \\
Donor's part in the top 8 directions: donor's first result &  &  &  \\
\quad class-mean directions & 44.8 {\tiny[40.6, 48.7]} & 42.6 {\tiny[38.6, 46.7]} & 12.4 {\tiny[10.1, 14.9]} \\
\quad principal directions, same displacement & 36.4 {\tiny[32.9, 40.1]} & 21.8 {\tiny[18.8, 24.9]} & 4.3 {\tiny[3.1, 5.8]} \\
\quad energy-matched random span, same displacement & 33.4 {\tiny[30.0, 36.7]} & 9.3 {\tiny[7.8, 11.0]} & 4.2 {\tiny[3.1, 5.3]} \\
\quad class-mean minus principal & 8.3 {\tiny[6.0, 10.7]} & 20.9 {\tiny[17.7, 24.1]} & 8.1 {\tiny[6.1, 10.3]} \\
\quad class-mean minus energy-matched & 11.3 {\tiny[9.4, 13.5]} & 33.3 {\tiny[29.9, 36.6]} & 8.2 {\tiny[6.3, 10.3]} \\
Donor's part in the top 16 directions: donor's first result &  &  &  \\
\quad class-mean directions & 75.0 {\tiny[71.1, 78.5]} & 72.2 {\tiny[68.1, 75.9]} & 35.3 {\tiny[31.4, 39.5]} \\
\quad principal directions, same displacement & 73.6 {\tiny[69.7, 77.2]} & 63.6 {\tiny[59.6, 67.9]} & 24.3 {\tiny[20.9, 27.7]} \\
\quad energy-matched random span, same displacement & 70.5 {\tiny[66.7, 73.9]} & 36.8 {\tiny[33.5, 40.1]} & 13.6 {\tiny[11.4, 15.9]} \\
\quad class-mean minus principal & 1.4 {\tiny[$-$0.1, 3.0]} & 8.6 {\tiny[5.3, 11.8]} & 11.0 {\tiny[8.4, 13.9]} \\
\quad class-mean minus energy-matched & 4.6 {\tiny[2.9, 6.2]} & 35.5 {\tiny[32.1, 38.8]} & 21.8 {\tiny[18.9, 24.9]} \\
\bottomrule
\end{tabular}}%
\ifdim\wd0>\linewidth\resizebox{\linewidth}{!}{\usebox0}\else\usebox0\fi
\end{table}

\begin{table}[ht]
\caption{Moving the recipient's vectors at $S$ by \N{c013.gsm.s.min} to
\N{c013.gsm.s.max} of the difference between the two numbers' class means (CODI GPT-2,
GSM8k-Aug held-out half, lens-selected recipients): own-step target, in percent and
points, with the \N{setup.boot.level}\% interval beside. The other directions end at
the same position along the line between the two problems' vectors and, for the random
and the mismatched one, at the same distance from it.}
\label{tab:directions-classmean}
\centering
\sbox0{\scriptsize%
\begin{tabular}{@{}lrr@{}}
\toprule
 & \CodiG{} & Seed 1 \\
\midrule
Runs & 690 & 759 \\
along the class-mean difference: target & 47.2 {\tiny[35.7, 58.9]} & 36.9 {\tiny[27.9, 46.0]} \\
random direction, same position and distance: target & 20.9 {\tiny[12.7, 30.2]} & 14.8 {\tiny[8.4, 22.0]} \\
mismatched class-mean direction: target & 19.3 {\tiny[10.6, 29.1]} & 14.8 {\tiny[9.0, 21.6]} \\
point on the line between the two problems: target & 20.6 {\tiny[12.5, 30.2]} & 15.7 {\tiny[9.5, 22.7]} \\
class-mean difference minus random direction & 26.4 {\tiny[18.5, 34.6]} & 22.1 {\tiny[15.1, 30.4]} \\
\bottomrule
\end{tabular}}%
\ifdim\wd0>\linewidth\resizebox{\linewidth}{!}{\usebox0}\else\usebox0\fi
\end{table}

\section{Thoughts read as empty: further results}\label{app:empty}

\Cref{tab:empty} gives the rates behind \cref{fig:empty}. A row is a checkpoint and data
set; the \emph{carrier} is the index whose fed-forward vector, swapped, makes the lens at
the next position read the donor's second step on the recipient's first result.
\emph{\hash{} at carrier} is the share of problems whose lens reads a format token at the
carrier. The lens columns give that reading, the same reading for another donor's step
(chance), and their difference. The answer columns give the share of answers that take the
step with the next vector recomputed and the later ones kept, with every later vector
recomputed, and the share that keep the recipient's own answer. \emph{Neighbor lens}
is the lens reading after a swap at the other of indices $2$ and $3$, and \emph{Others
max} the highest rate, in lens or answer, from any other swapped index. The last columns
give where the lens reads the answer in unpatched runs.

\paragraph{Further rates.}
In \CocoG{} on MultiArith, the second step's operand is at the lens's rank two at index 3
in \pct{c110.ma.index3.operand.rank2} of problems, and at index 2 the step's operator is
among its top five tokens in \pct{c110.ma.index2.operator.top5}. Of the
retrained seeds, seeds~2 and~3 read the second result at index 3 (seed~2 in only
\pct{c160.seed2.answer.at.read.min} to \pct{c160.seed2.answer.at.read.max} of problems)
and never at index 4. Those two seeds were also trained on another GPU type, in
restarted jobs, so seed and set-up are confounded in the comparison with seed~1
(\cref{app:checkpoints}). The lens rates of \cref{fig:empty} locate the carrier in each
checkpoint; for how often the step transfers, the public checkpoint's MultiArith rates
are the ones to rely on.

\SimCocoG{} reads the second result
at index 3, and $\xv{2}$ carries the step
(\pctci{c134.gd.own.lens} of \N{c134.gd.pairs} development-half pairs). There the lens does not read
the carrier as empty: its top token at index 2 is the second step's operand in
\pct{c134.gd.index2.operand} of problems and its operator in
\pct{c134.gd.index2.operator}, and one of the problem's results in
\pct{c134.gd.index2.result}.

\begin{table}[ht]
\caption{Thoughts read as empty (Coconut recipe), in percent and points, with the
\N{setup.boot.level}\% interval beneath.}
\label{tab:empty}
\centering
\sbox0{\scriptsize%
\begin{tabular}{@{}llrrrrrrrrrrrr@{}}
\toprule
 & Carrier & Pairs & \hash{} at carrier & \multicolumn{3}{c}{Lens after the carrier} & \multicolumn{3}{c}{Answer} & Neighbor & Others & \multicolumn{2}{c}{Lens reads the answer} \\
\cmidrule(lr){5-7}\cmidrule(lr){8-10}\cmidrule(lr){13-14}
 &  &  &  & Step & Chance & Lift & Step & All recomp. & Kept & lens & max & $\hv{3}$ & $\hv{4}$ \\
\midrule
\multicolumn{14}{@{}l}{\emph{MultiArith}} \\
\CocoG{} & $\xv{3}$ & 1,453 & 100.0 & 35.8 & 0.6 & 35.2 & 17.7 & 7.8 & 33.0 & 0.0 & 0.4 & 0.0 & 82.4 \\
 &  &  & {\tiny[100.0, 100.0]} & {\tiny[30.0, 41.7]} & {\tiny[0.1, 1.5]} & {\tiny[29.2, 41.0]} & {\tiny[13.6, 22.0]} & {\tiny[5.2, 11.0]} & {\tiny[28.3, 38.0]} & {\tiny[0.0, 0.0]} &  & {\tiny[0.0, 0.0]} & {\tiny[78.5, 86.0]} \\[1pt]
\quad seed 1 & $\xv{3}$ & 1,395 & 99.7 & 25.3 & 0.6 & 24.7 & 16.4 & 11.8 & 34.8 & 0.0 & 0.4 & 0.0 & 76.3 \\
 &  &  & {\tiny[99.2, 100.0]} & {\tiny[20.2, 30.6]} & {\tiny[0.1, 1.5]} & {\tiny[19.5, 30.0]} & {\tiny[12.1, 20.6]} & {\tiny[8.5, 15.4]} & {\tiny[29.9, 40.2]} & {\tiny[0.0, 0.0]} &  & {\tiny[0.0, 0.0]} & {\tiny[71.8, 80.4]} \\[1pt]
\quad seed 2 & $\xv{2}$ & 1,410 & 94.8 & 4.9 & 0.4 & 4.5 & 5.0 & 4.2 & 58.8 & 0.0 & 0.4 & 31.1 & 0.0 \\
 &  &  & {\tiny[92.3, 96.8]} & {\tiny[2.9, 7.4]} & {\tiny[0.0, 1.0]} & {\tiny[2.5, 7.1]} & {\tiny[2.8, 7.6]} & {\tiny[2.2, 6.6]} & {\tiny[53.5, 64.3]} & {\tiny[0.0, 0.0]} &  & {\tiny[26.9, 35.6]} & {\tiny[0.0, 0.0]} \\[1pt]
\quad seed 3 & $\xv{2}$ & 1,452 & 98.5 & 17.9 & 0.5 & 17.4 & 4.2 & 4.2 & 71.6 & 0.0 & 0.3 & 70.7 & 0.0 \\
 &  &  & {\tiny[97.3, 99.5]} & {\tiny[13.8, 22.5]} & {\tiny[0.0, 1.2]} & {\tiny[13.2, 22.1]} & {\tiny[2.5, 6.3]} & {\tiny[2.4, 6.6]} & {\tiny[66.7, 76.5]} & {\tiny[0.0, 0.0]} &  & {\tiny[66.3, 75.1]} & {\tiny[0.0, 0.0]} \\[1pt]
\midrule
\multicolumn{14}{@{}l}{\emph{GSM8k-Aug, development half}} \\
\CocoG{} & $\xv{3}$ & 499 & 100.0 & 29.3 & 0.8 & 28.5 & 16.8 & 8.0 & 41.1 & 0.0 & 0.2 & 0.0 & 83.9 \\
 &  &  & {\tiny[100.0, 100.0]} & {\tiny[20.0, 40.3]} & {\tiny[0.0, 2.7]} & {\tiny[19.1, 39.8]} & {\tiny[9.8, 25.4]} & {\tiny[3.8, 13.4]} & {\tiny[32.0, 50.6]} & {\tiny[0.0, 0.0]} &  & {\tiny[0.0, 0.0]} & {\tiny[77.6, 89.5]} \\[1pt]
\quad seed 1 & $\xv{3}$ & 530 & 99.4 & 25.1 & 0.6 & 24.5 & 15.8 & 10.8 & 37.4 & 0.0 & 0.2 & 0.0 & 81.2 \\
 &  &  & {\tiny[98.1, 100.0]} & {\tiny[17.0, 33.7]} & {\tiny[0.0, 2.0]} & {\tiny[15.9, 33.5]} & {\tiny[9.7, 23.1]} & {\tiny[5.6, 17.2]} & {\tiny[29.0, 46.1]} & {\tiny[0.0, 0.0]} &  & {\tiny[0.0, 0.0]} & {\tiny[74.7, 87.0]} \\[1pt]
\quad seed 2 & $\xv{2}$ & 553 & 88.2 & 7.6 & 0.2 & 7.4 & 4.3 & 2.0 & 65.3 & 0.0 & 0.4 & 42.5 & 0.0 \\
 &  &  & {\tiny[83.0, 93.5]} & {\tiny[3.8, 12.5]} & {\tiny[0.0, 1.1]} & {\tiny[3.5, 12.3]} & {\tiny[1.6, 8.1]} & {\tiny[0.4, 4.4]} & {\tiny[57.0, 73.2]} & {\tiny[0.0, 0.0]} &  & {\tiny[34.6, 50.3]} & {\tiny[0.0, 0.0]} \\[1pt]
\quad seed 3 & $\xv{2}$ & 533 & 95.4 & 13.7 & 0.0 & 13.7 & 3.4 & 2.6 & 69.6 & 0.0 & 0.6 & 73.7 & 0.0 \\
 &  &  & {\tiny[92.1, 98.7]} & {\tiny[7.9, 20.7]} & {\tiny[0.0, 0.0]} & {\tiny[7.9, 20.7]} & {\tiny[1.0, 6.6]} & {\tiny[0.6, 5.7]} & {\tiny[61.6, 77.6]} & {\tiny[0.0, 0.0]} &  & {\tiny[67.1, 80.3]} & {\tiny[0.0, 0.0]} \\[1pt]
\SimCocoG{} & $\xv{2}$ & 546 & 21.9 & 44.1 & 1.1 & 43.0 & 12.3 & 10.8 & 65.0 & -- & 1.8 & -- & -- \\
 &  &  & {\tiny[15.6, 28.7]} & {\tiny[34.2, 54.5]} & {\tiny[0.0, 2.9]} & {\tiny[32.9, 53.7]} & {\tiny[7.0, 19.0]} & {\tiny[6.2, 16.0]} & {\tiny[56.1, 73.1]} &  &  &  &  \\[1pt]
\bottomrule
\end{tabular}}%
\ifdim\wd0>\linewidth\resizebox{\linewidth}{!}{\usebox0}\else\usebox0\fi
\end{table}

\end{document}